\documentclass[acmtog,nonacm]{acmart}

\usepackage{etoolbox}
\makeatletter
\patchcmd{\@mkauthors@i}{\MakeUppercase}{\@firstofone}{}{}
\patchcmd{\@mkauthors@i}{\MakeUppercase}{\@firstofone}{}{}
\patchcmd{\@mkauthors@i}{\MakeTextUppercase}{\@firstofone}{}{}
\patchcmd{\@mkauthors@i}{\MakeTextUppercase}{\@firstofone}{}{}
\patchcmd{\@printtopmatter}{\ifdim\@tempdima>0.9\textheight}
  {\ifdim\@tempdima>\dimexpr\textheight-2.5\baselineskip\relax}{}{}
\makeatother

\setcopyright{none}
\usepackage{microtype}
\authorsaddresses{%
	\textsuperscript{\(\dagger\)}Corresponding authors.
	First-author email: \href{mailto:sydeloria@gmail.com}
	{\textcolor{ACMDarkBlue}{sydeloria@gmail.com}}.\\
	Work done during internship at DeepCybo.
}
\usepackage{tikz}
\usetikzlibrary{arrows.meta,positioning,calc}

\title[360°-JEPA]{360°-JEPA: Latent Prediction Is All You Need}
\author{%
	Yao Zhang\textsuperscript{1,2,8}\quad
	Shijie Lian\textsuperscript{3,2,8}\quad
	Bin Yu\textsuperscript{4,2,8}\quad
	Haishan Liu\textsuperscript{5,2,8}\quad
	Changti Wu\textsuperscript{6,2,8}\quad
	Hang Phung\textsuperscript{9}\\
	Zheng Hu\textsuperscript{2}\quad
	Ruoqi Yang\textsuperscript{2,8,10}\quad
	Tao Luo\textsuperscript{8,11}\quad
	Kai Hu\textsuperscript{8}\quad
	Yichao Du\textsuperscript{8}\quad
	Zhirui Zhang\textsuperscript{8}\quad
	Zhaoyang Zeng\textsuperscript{8}\\
	Jingdong Wang\textsuperscript{2,8}\quad
	Yu Wu\textsuperscript{1,$\dagger$}\quad
	Kai Chen\textsuperscript{2,7,8,$\dagger$}\\[4pt]
	{
		\textsuperscript{1}Wuhan University\quad
		\textsuperscript{2}Zhongguancun Academy
	}
	{
		\textsuperscript{3}Huazhong University of Science and Technology\\
		\textsuperscript{4}Harbin Institute of Technology
	}
	{
		\textsuperscript{5}Nanjing University\quad
		\textsuperscript{6}East China Normal University
	}\\
	{
		\textsuperscript{7}Zhongguancun Institute of Artificial Intelligence\quad
		\textsuperscript{8}DeepCybo\quad
		\textsuperscript{9}SCUT\quad
		\textsuperscript{10}BUAA\quad
		\textsuperscript{11}ZJU
	}\\[6pt]
	{
		\normalsize
		\textbf{Project Page: }
		\href{https://deepcybo-physai.github.io/360-JEPA}
		{\textcolor{ACMDarkBlue}{https://deepcybo-physai.github.io/360-JEPA}}
	}
}

\AddToHookNext{shipout/foreground}{%
	\put(\dimexpr1in+\oddsidemargin\relax,-24mm){%
		\makebox[\textwidth][c]{%
			\shortstack[c]{%
				\includegraphics[height=8.5mm]{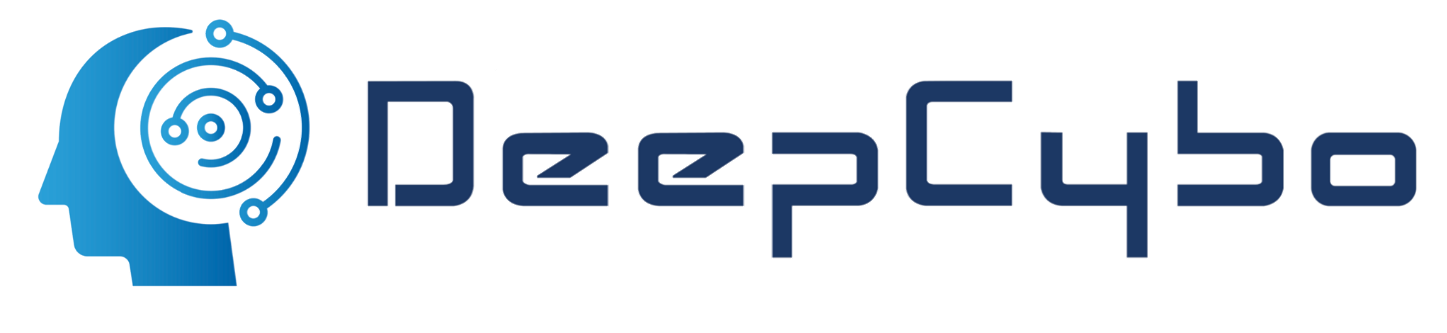}%
				\hspace{3mm}%
				\includegraphics[height=8.5mm]{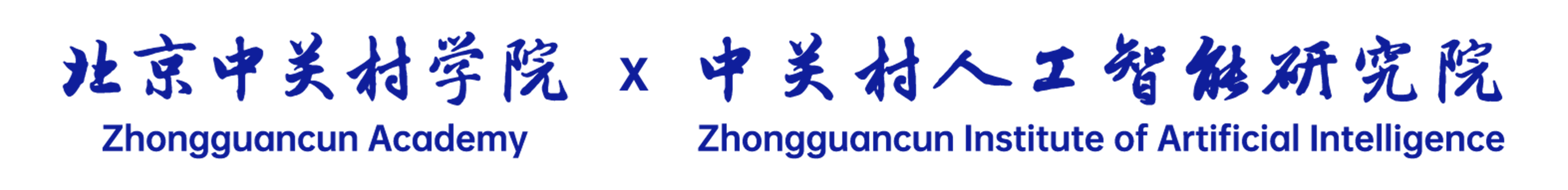}%
				\hspace{5mm}%
				\includegraphics[height=8.5mm]{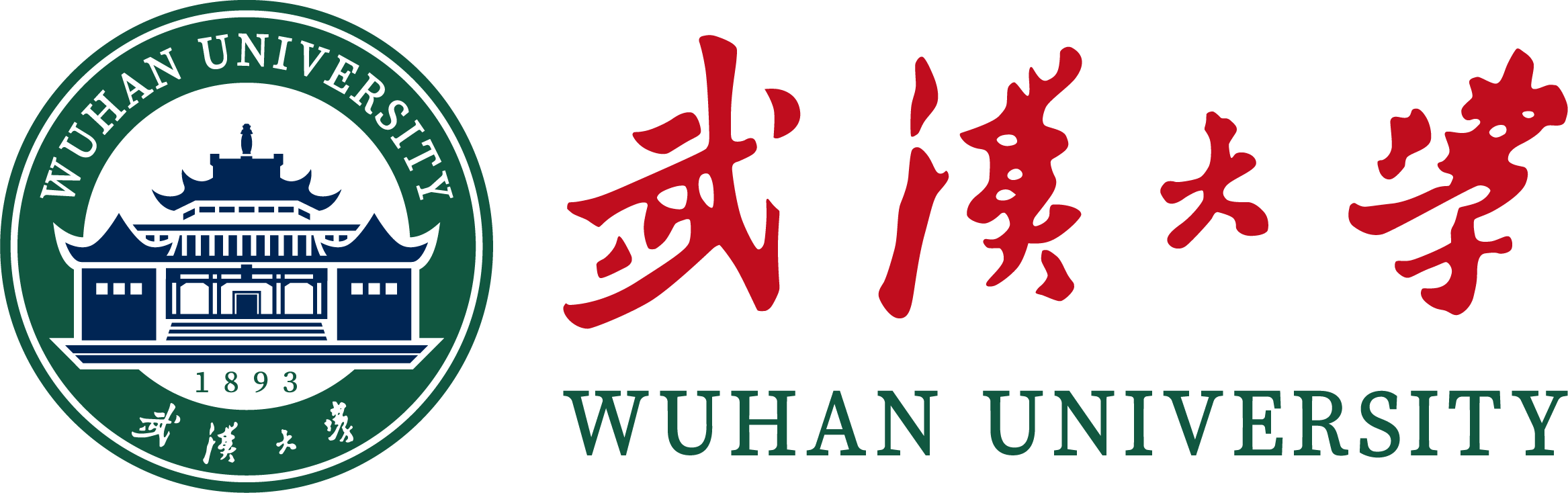}%
				\\[3mm]
				\includegraphics[height=8.5mm]{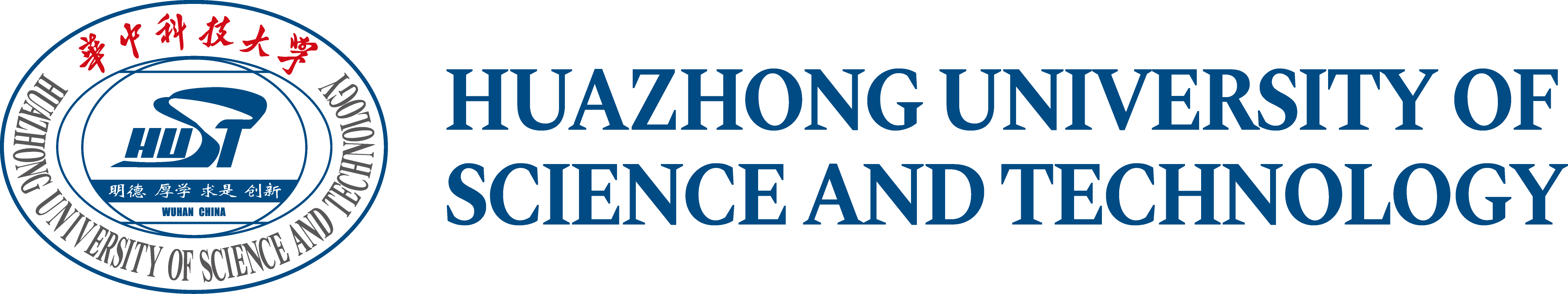}%
				\hspace{5mm}%
				\includegraphics[height=8.5mm]{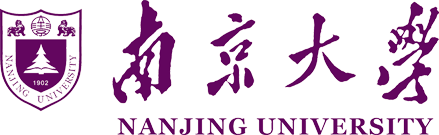}%
				\hspace{5mm}%
				\includegraphics[height=8.5mm]{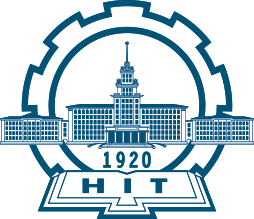}%
				\hspace{5mm}%
				\includegraphics[height=8.5mm]{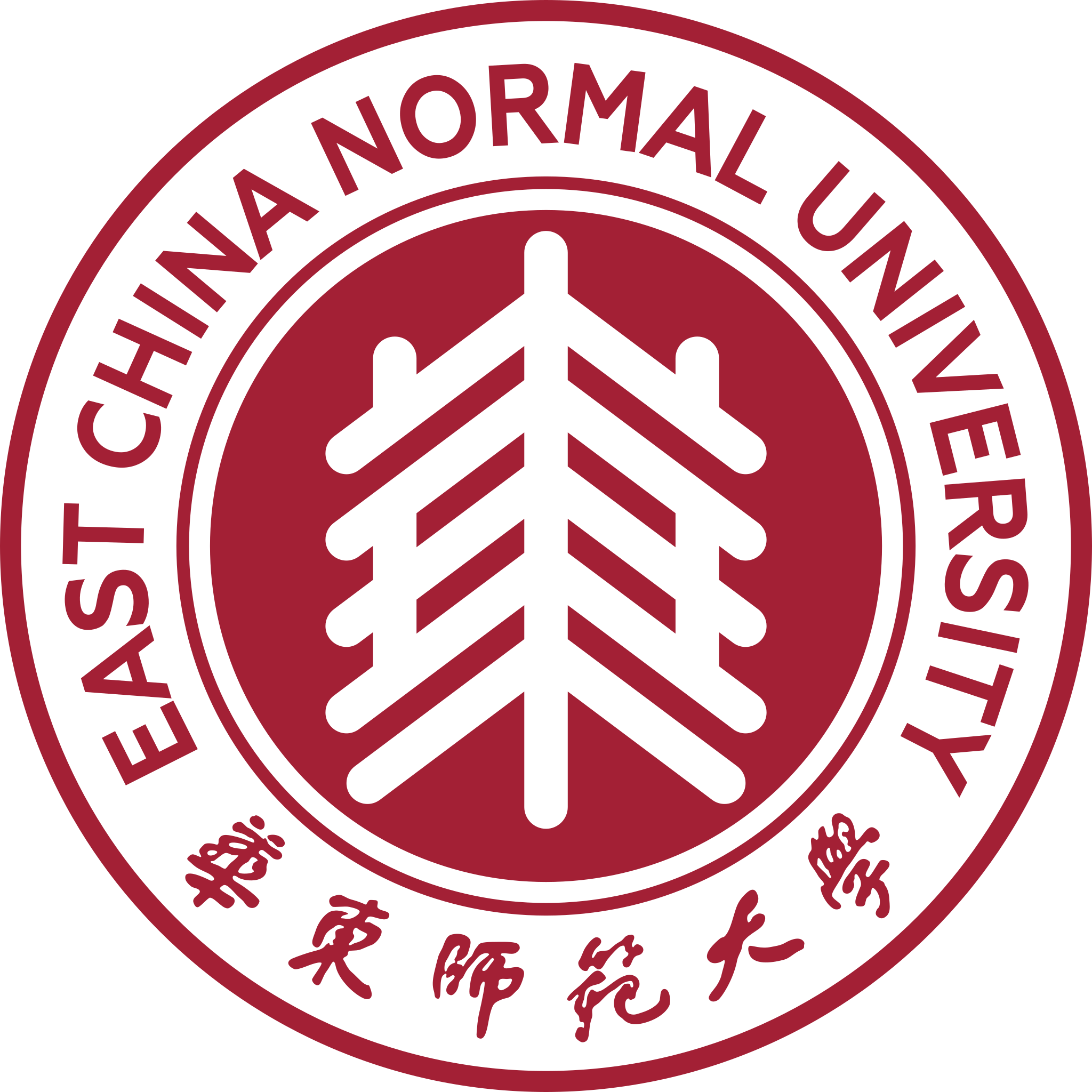}%
				\hspace{5mm}%
				\includegraphics[height=8.5mm]{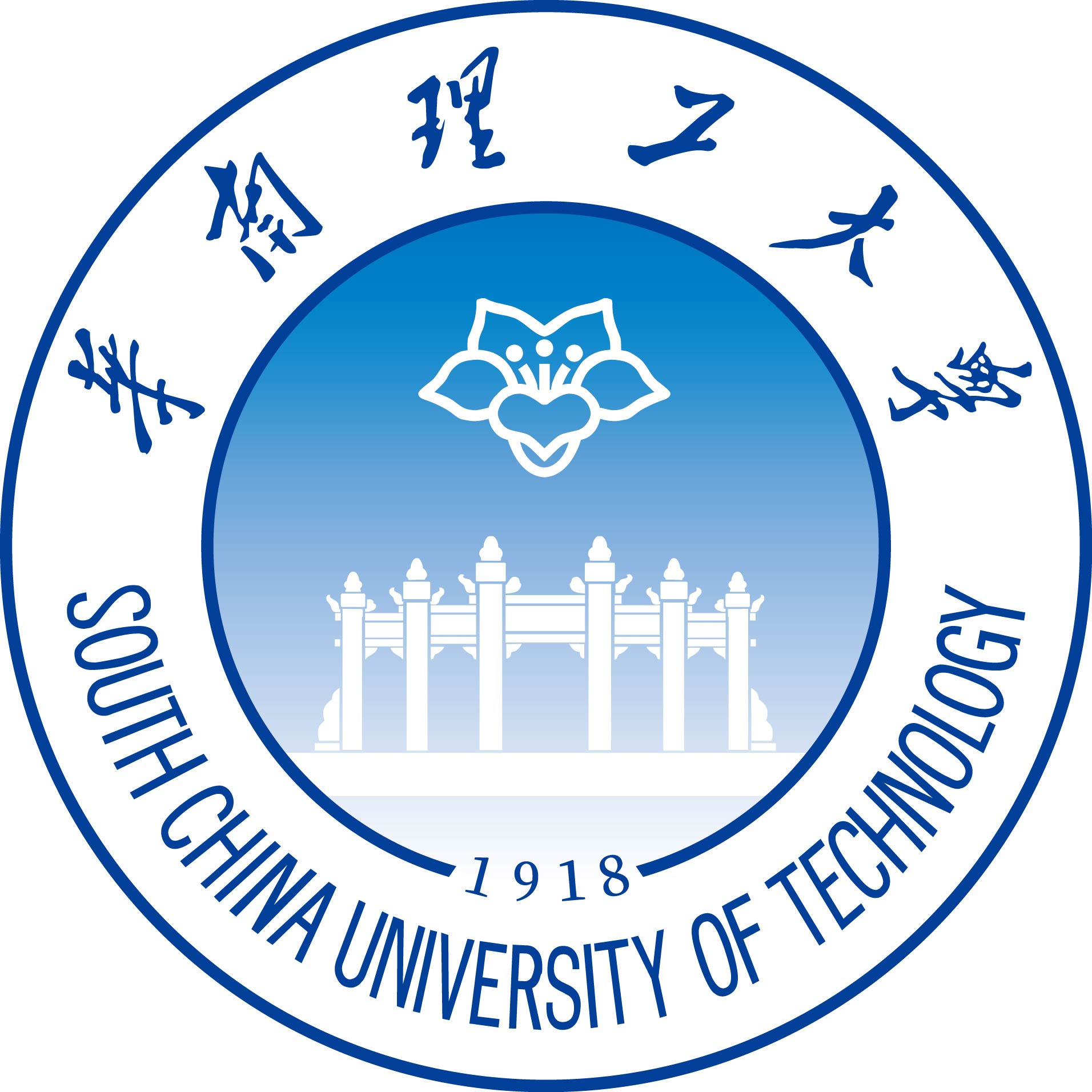}%
				\hspace{5mm}%
				\includegraphics[height=8.5mm]{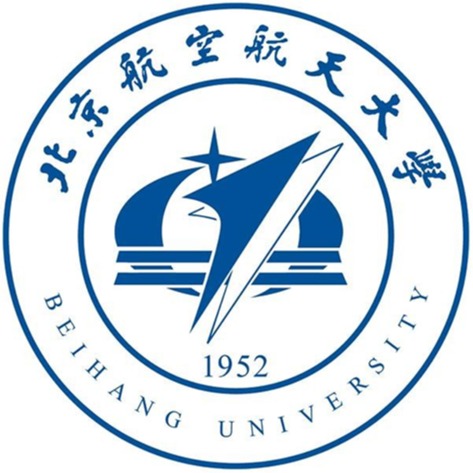}%
				\hspace{5mm}%
				\includegraphics[height=8.5mm]{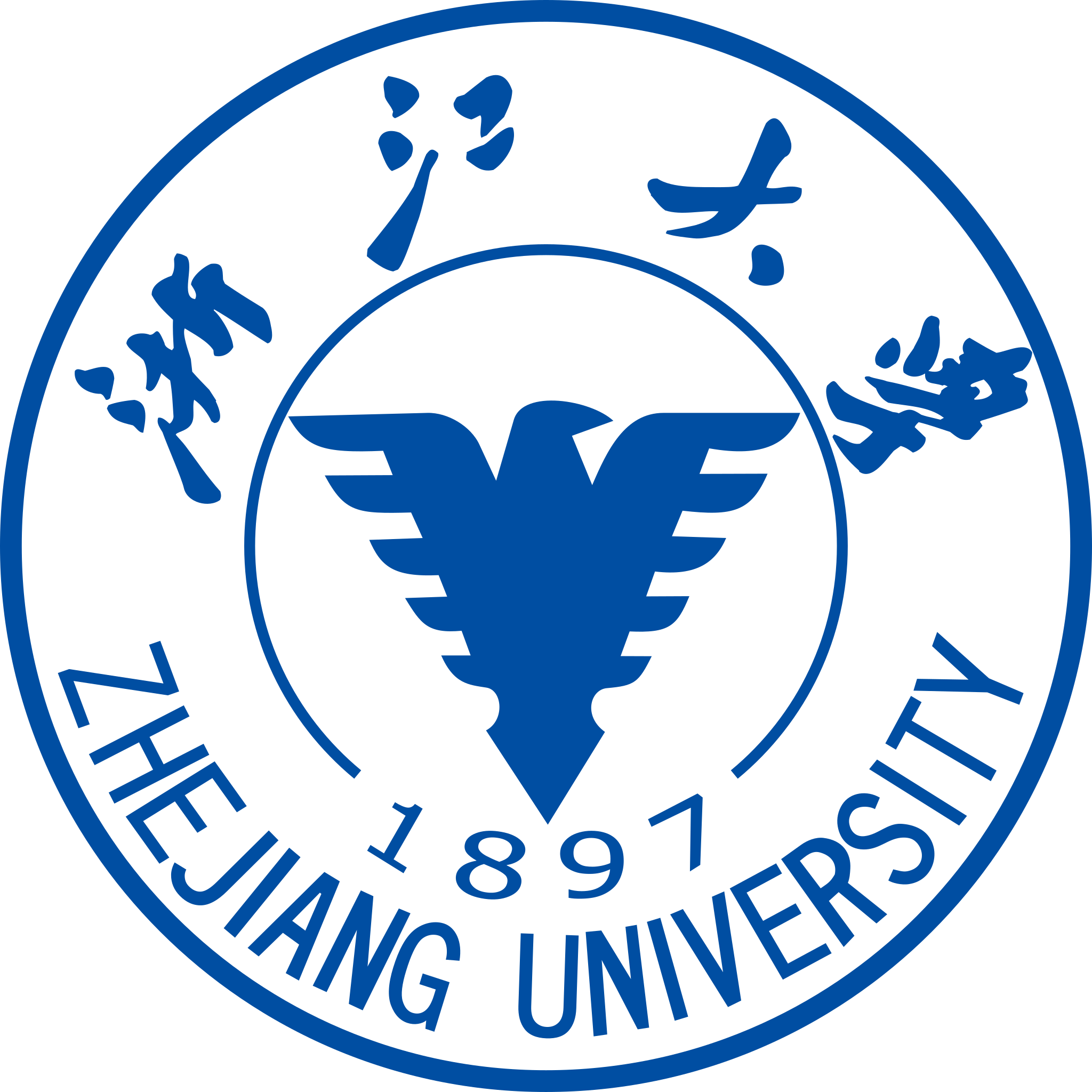}%
			}%
		}%
	}%
}
\extrafloats{200}
\begin{document}

\begin{abstract}
Can plain pretrained visual encoders master $360^\circ$ panoramic geometry through latent prediction alone? On a sphere, 3D camera rotation neither \mbox{occludes} surfaces nor depends on scene depth: every viewing direction retains its physical identity while undergoing nonlinear deformation on the 2D equirectangular grid. Exploiting this exact ray correspondence, \mbox{\textbf{360°-JEPA}} adapts unmodified visual encoders to unlabeled panoramas via a remarkably simple objective—predicting momentum-teacher representations along aligned physical rays, instantiated as either continuous embeddings or learned prototype distributions. One pass over 85k panoramas takes just $1.5$ GPU-hours, leaves deployment inference cost unchanged, and more than doubles polar semantic retention while boosting depth accuracy by over $10$ points on DINOv3-L. Disentangling target form from coordinate transport reveals that \emph{predicting already visible rays across rotated frames} drives most of the gain by directly suppressing projection-induced feature drift. Without task priors or architectural customization, the same recipe improves rotated segmentation across $15$ of $16$ diverse pretrained backbones—and even upgrades task-distilled panoramic encoders—while scaling monotonically across six DINOv3 capacities from 21M to 6.7B parameters to reach $54.98$ upright and $54.49$ rotated mIoU, virtually closing the orientation gap. Finally, we introduce \textbf{360RepBench}, evaluating frozen representations across 14 perception, geometric, and restoration tracks powered by our 30,000-pair \textbf{PanoEnhance-10K} dataset.
\end{abstract}


\begin{teaserfigure}
	\centering\includegraphics[width=\textwidth]{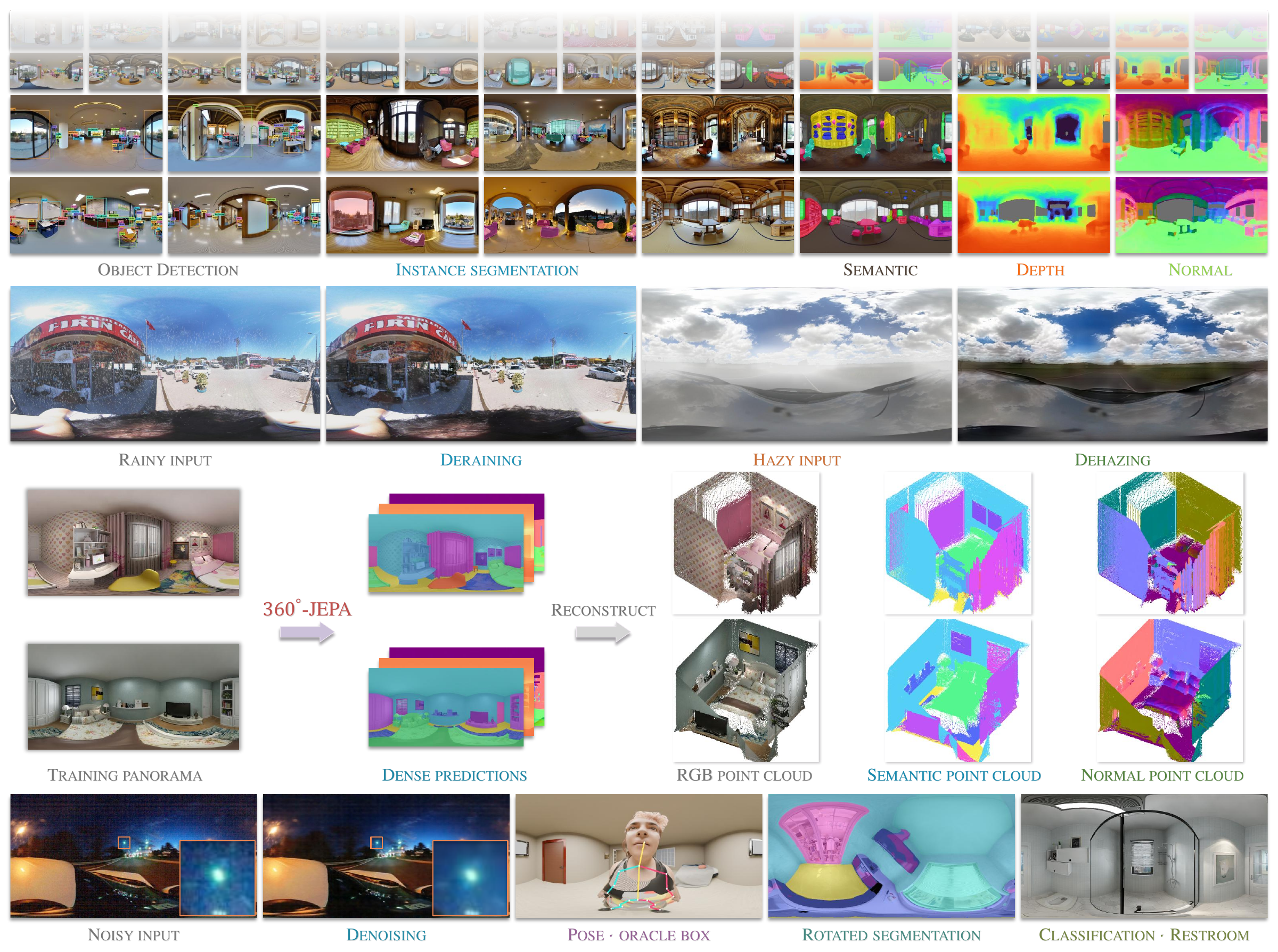}
	\caption{\textbf{360°-JEPA: Learning general-purpose panoramic representations through ray-aligned latent prediction.} By predicting latent representations at corresponding physical rays, 360°-JEPA adapts pretrained visual encoders to unlabeled panoramas without specialized spherical architectures or task-specific pseudo-labels, supporting diverse panoramic perception, geometric understanding, and image restoration tasks.}\label{fig:world}
	\Description{Overview teaser showing unlabeled panoramic adaptation via ray-aligned latent prediction and downstream results across semantic segmentation, metric depth, surface normals, human pose, scene recognition, denoising, and point-cloud visualizations.}
\end{teaserfigure}

\maketitle
\fancyhead{}
\fancyhead[R]{\small\thepage}

\section{Introduction}
Visual foundation models pretrained on perspective photographs learn representations that transfer across diverse recognition and geometric tasks \citep{vit,dinov2,dinov3,vjepa}. Omnidirectional perception raises a fundamental question: how can this capability be extended to the full sphere when planar image parameterization conflicts with spherical geometry? A panorama records all viewing directions $I:\mathbb{S}^2\to\mathbb{R}^3$ from a single optical center. In the continuous spherical domain, a 3D camera rotation $R\in\mathrm{SO}(3)$ neither reveals unseen surfaces nor removes existing rays; every viewing direction retains its physical identity and solid angle. When unwrapped onto a 2D equirectangular projection (ERP), however, that same rotation translates content across the longitudinal seam under yaw and stretches equatorial structures into distorted polar regions under tilt (Fig.~\ref{fig:world}). Consequently, planar encoders degrade substantially when camera orientation departs from an upright horizon.

Existing panoramic learning methods address this mismatch through two main strategies. The first builds spherical symmetry into the backbone via spherical convolutions or gauge-equivariant attention on icosahedral meshes \citep{sphere,equissl}. While geometrically principled, replacing the planar Vision Transformer (ViT) grid forfeits direct initialization from modern web-scale foundation models. The second retains a plain ViT on ERP inputs and distills multi-task pseudo-labels rendered across perspective tangent views from external semantic, depth, and normal specialists \citep{mtpano}. Although effective on canonical upright benchmarks, multi-task pseudo-labeling incurs high preprocessing and training costs, and inherits the upright orientation bias of its perspective teachers.

In this work, we show that to adapt a plain pretrained encoder into a general-purpose, rotation-resilient panoramic representation, \emph{latent prediction is all you need}—requiring neither specialized spherical operators, nor external task pseudo-labels, nor pixel reconstruction, nor auxiliary relational or regularizer heuristics. Full-sphere capture offers a uniquely clean geometric basis for self-supervision: unlike perspective video or multi-view imagery, where relating views depends on scene depth, camera translation, and disocclusions, any spherical rotation $R\in\mathrm{SO}(3)$ defines a known, closed-form bijection $u\mapsto Ru$ over physical rays. Projection distortion under orientation change can therefore serve directly as a dense predictive supervision~signal.

We formulate \mbox{\textbf{360°-JEPA}} around Joint-Embedding Predictive Architectures (JEPAs), which define prediction error in representation space rather than pixel space \citep{panoLeCun2022,ijepa,video,vjepa,panoChenVLJEPA2025}. A plain student ViT encodes a masked, rotated ERP panorama ($256\times512$), and a lightweight predictor estimates the dense representation of the complete panorama ($384\times768$) produced by an exponential-moving-average (EMA) teacher along corresponding physical rays. Within an identical predictive architecture, we instantiate two learned latent targets: \emph{continuous prediction} (\textbf{360°-JEPA-C}), which regresses normalized teacher feature vectors, and \emph{probabilistic prediction} (\textbf{360°-JEPA-P}), which matches categorical distributions over learned, annotation-free prototypes as in self-distillation \citep{dino,ibot}. Both the predictor and the higher-resolution teacher are used only during adaptation; deployment retains the unmodified student ViT at its exact original inference cost.

These observations motivate four questions. Can a plain visual encoder master panoramic geometry from latent prediction alone? Which rays and target parameterizations drive spherical representation quality? Does the same unlabeled recipe generalize across diverse architectures, task-distilled hosts, and multi-billion-parameter scales? And how can frozen panoramic encoders be benchmarked uniformly across perception, geometry, and restoration?
\begin{itemize}
\item \textbf{Latent Prediction Is All You Need for $360^\circ$ Vision.} We show that a remarkably simple objective—predicting momentum-teacher representations along aligned physical rays—suffices to adapt unmodified pretrained encoders to unlabeled panoramas, requiring no architectural customization, task priors, pixel reconstruction, or auxiliary regularizers. One pass over 85k panoramas adapts DINOv3-L in just $1.2$--$1.5$ GPU-hours ($<\!10\,\mathrm{GiB}$ VRAM) with zero inference overhead ($335.81$ GFLOPs), more than doubling polar semantic retention ($19.72\to46.78$ mIoU), lifting linear depth $\delta_1$ by $+10.94$ points, and extending seamlessly to full $180^\circ$ inversion stability under $\mathrm{SO}(3)$ Haar rotations.
\item \textbf{Geometric Mechanism of Spherical Predictive Learning.} Controlled factorials across support, coordinate frame, and target form reveal two orthogonal principles: (i) cross-frame prediction at \emph{already visible} rays drives tilt robustness—accounting for $+13.06$ of the $+13.65$-point rotated mIoU gain on V-JEPA~2.1-L and lifting bare-encoder feature cosine by $+0.27$ ($+16.0$ mIoU) on DINOv3-L in the most extreme ERP warp-Jacobian anisotropy quintile; and (ii) target parameterization (\textbf{360°-JEPA-P} vs.\ \textbf{360°-JEPA-C}) acts additively with frame transport to govern semantic versus 3D geometric linear readability.
\item \textbf{Cross-Architecture Generality, Host Continuation, and Scaling to 6.7B.} The identical one-pass recipe improves rotated segmentation across $15$ of $16$ diverse pretrained backbones (up to $+17.25$ mIoU), serves as a plug-and-play unlabeled continuation stage on task-distilled panoramic hosts—recovering $+25.5$--$+26.1$ polar mIoU points while pushing upright depth $\delta_1$ to $84.09\%$ and surface-normal error to $24.61^\circ$—and scales monotonically across six DINOv3 capacities from 21M to 6.7B parameters to $54.98$ upright and $54.49$ rotated mIoU ($<\!0.5$-point drop), tracking sub-billion segmentation scaling trends with positive three-seed cross-frame gains at every scale.
\item \textbf{360RepBench and PanoEnhance-10K.} We establish a 14-track frozen-representation benchmark spanning scene perception, longitude-periodic seam-wrapped instance understanding (lifting seam-crossing recall from $26.73\%$ to $67.26\%$), and parameter-free spherical diagnostics across $39$ checkpoints, together with \textbf{PanoEnhance-10K}, a 30,000-pair outdoor panoramic deraining, dehazing, and denoising~dataset.
\end{itemize}

\begin{figure*}[t]
	\centering
	\includegraphics[width=.8\textwidth]{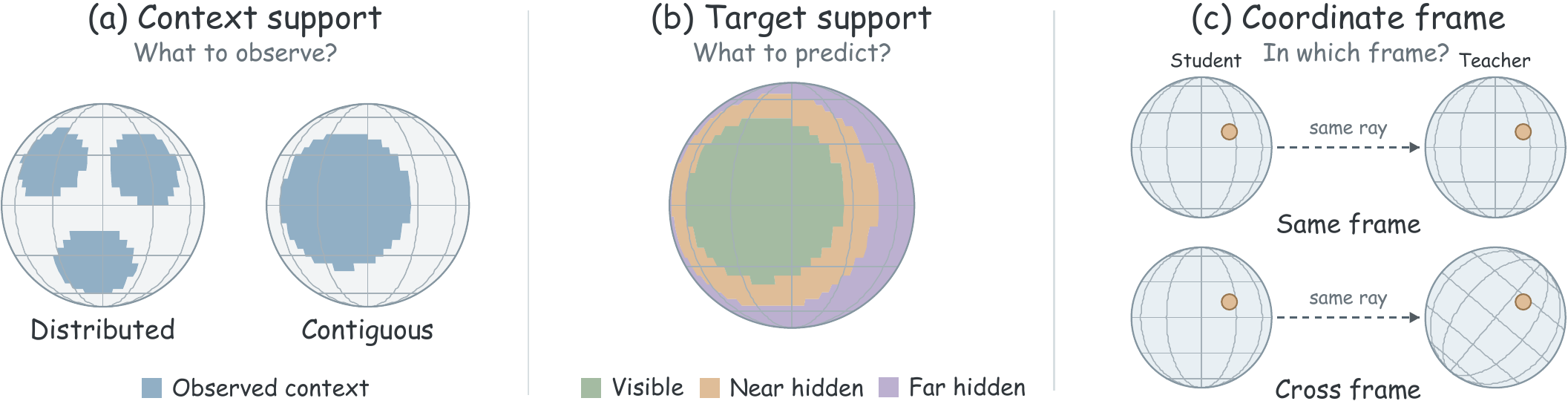}
	\caption{\textbf{Predictive task design on the sphere.}
		(a) \emph{Context support} $\Omega_C$ specifies which physical directions are observed, either as distributed blocks or contiguous caps.
		(b) \emph{Target support} $\Omega_T$ distinguishes visible, near-hidden, and far-hidden rays by angular distance from the context boundary.
		(c) \emph{Coordinate frame} specifies whether teacher targets share the student orientation ($R_T=R_S$) or cross orientations ($R_T\neq R_S$) under known physical-ray correspondence.}
	\Description{Three panels illustrate distributed and contiguous spherical contexts, visible and hidden prediction targets, and physical-ray correspondence under same-frame and cross-frame prediction.}
	\label{fig:designspace}
\end{figure*}

\section{Related Work}
\subsection{Panoramic Representation Learning}
Spherical CNNs define rotation-equivariant convolutions directly on spherical manifolds or spectral domains \citep{sphere}. On icosahedral meshes, EquiSSL combines gauge-equivariant spherical attention with rotation-aligned iBOT patch distillation and masked RGB reconstruction \citep{equissl}. Other designs reuse perspective encoders by changing how they sample the sphere. SphereNet adjusts convolutional sampling locations on the equirectangular grid \citep{spherenet}, while tangent images render local perspective views on which ordinary planar filters can operate \citep{tangent360}. Here the encoder processes the ERP grid directly.

For panoramic depth, BiFuse combines equirectangular and cubemap features \citep{bifuse}, OmniFusion merges tangent-view features using their 3D geometry \citep{omnifusion}, and 360MonoDepth aligns and blends disparities predicted in tangent views \citep{mono360}. HoHoNet uses a shared horizontal feature representation for indoor layout, depth, and semantic segmentation \citep{hohonet}. MTPano preserves a standard ViT on ERP panoramas and integrates dense semantic, depth, and surface-normal pseudo-labels extracted across perspective views by specialist teachers \citep{mtpano}. We address a complementary question: what can a plain pretrained ERP transformer learn from a single self-supervised latent prediction objective, without spherical attention modules or external task experts? Our experiments evaluate ray-aligned latent prediction against self-supervised and spherical SSL baselines under matched panoramic exposure, profile adaptation compute and memory overhead, and further demonstrate that released task-distilled panoramic encoders themselves improve when adapted with 360°-JEPA.

\subsection{Self-Supervised Visual Representation Learning}
SimCLR contrasts image-level embeddings of augmented views \citep{simclr}, while MoCo maintains a queue of keys produced by a momentum encoder \citep{moco}. SimSiam uses a predictor and stops gradients through its target branch to match views without negative pairs \citep{simsiam}. For dense transfer, DenseCL contrasts local descriptors across views \citep{densecl}, and PixPro enforces consistency between corresponding pixels using feature propagation \citep{pixpro}. Masked Autoencoders (MAE) reconstruct masked pixels through a lightweight decoder \citep{mae}. DINO aligns teacher and student prototype distributions across views, and iBOT extends online tokenization to masked patches \citep{dino,ibot}. DINOv2 and DINOv3 scale self-distillation to strong general-purpose dense representations, with DINOv3 introducing high-resolution Gram anchoring to stabilize dense features \citep{dinov2,dinov3}.

Joint-Embedding Predictive Architectures predict target representations from context representations rather than reconstructing raw signals \citep{panoLeCun2022}. A related choice of target appears in data2vec, where a masked student predicts contextualized teacher features from the full input \citep{data2vec}. I-JEPA predicts continuous embeddings of masked image blocks \citep{ijepa}, V-JEPA extends masked feature prediction to video \citep{video}, and V-JEPA 2.1 improves dense spatial features \citep{vjepa}, while VL-JEPA \citep{panoChenVLJEPA2025} and LeJEPA \citep{panoExtraLeJEPA} study contrastive objectives and isotropic Gaussian regularization. In the spirit of minimal backbone adaptation for plain ViTs \citep{vit,vitdet}, 360°-JEPA retains unmodified pretrained encoders and unifies continuous regression and prototype-distribution matching under asymmetric-resolution physical-ray correspondence.

\subsection{Geometric and Equivariant Representation Learning}
Group convolutions tie filter weights across transformations \citep{groupcnn}. On the sphere, convolutions can be implemented in the spherical harmonic domain \citep{sphere,esteves360}. The Unified Spherical Frontend instead uses calibrated rays to resample camera observations and apply spatial kernels on the unit sphere \citep{usf360}. Predictive self-supervision can also encode transformations in its targets: SIE splits invariant and equivariant subspaces via transformation-conditioned predictors \citep{panoExtraSIE}, and seq-JEPA predicts across observation-transformation sequences \citep{panoExtraSeqJEPA}. Spherical rotations preserve physical-ray identity while altering 2D image coordinates, providing an exact geometric correspondence for cross-frame prediction. Rather than imposing architectural equivariance, we study how cross-frame targets at visible and masked rays shape frozen plain ViT representations across latitudes and projection distortions.

\section{Panoramic Vision through the Lens of JEPA}\label{sec:lens}
\paragraph{Context and target on a common sphere.}
Let $I:\mathbb{S}^2\to\mathbb{R}^3$ denote the continuous omnidirectional observation at a fixed camera center. Unlike a perspective crop, where rotating the camera changes which surfaces lie inside the field of view, a full panorama separates the underlying spherical signal from its 2D image parameterization. A predictive task on $\mathbb{S}^2$ can therefore be specified in intrinsic directional coordinates along four geometric axes, independent of how the latent target is parameterized:
\begin{itemize}
	\item \textbf{Context support ($\Omega_C\subseteq\mathbb{S}^2$):} spatially distributed blocks or a contiguous spherical region revealed to the student (Fig.~\ref{fig:designspace}a).
	\item \textbf{Target support ($\Omega_T\subseteq\mathbb{S}^2$):} visible directions ($\Omega_T\cap\Omega_C$), hidden directions, or bands stratified by angular distance from $\partial\Omega_C$ (Fig.~\ref{fig:designspace}b).
	\item \textbf{Coordinate frame ($R_S,R_T\in\mathrm{SO}(3)$):} shared student-teacher orientation ($R_T=R_S$) or distinct orientations ($R_T\neq R_S$) linked by physical-ray correspondence (Fig.~\ref{fig:designspace}c).
	\item \textbf{Projection and sampling:} ERP or tangent perspective views, with potentially asymmetric student and teacher grid~densities.
\end{itemize}
Table~\ref{tab:taskspace} summarizes the task configurations studied in this work. Within this geometric framework, we compare continuous embeddings and learned prototype distributions inside the same predictive architecture, and include pixel-space RGB reconstruction as an external non-latent control.

\begin{table}[t]
	\caption{\textbf{Spherical prediction-task design space.} ``Same'' ($R_T=R_S$) and ``Cross'' ($R_T\neq R_S$) denote the teacher coordinate frame relative to the~student.}\label{tab:taskspace}
	\centering\footnotesize\setlength{\tabcolsep}{3pt}
	\begin{tabular}{llll}\toprule
		Task & Context $\Omega_C$ & Target $\Omega_T$ & Frame\\\midrule
		Vanilla & Masked ERP & Dense sphere & Same\\
		Spherical context & Sampled spherical caps & Sampled rays & Same\\
		Near / far & Contiguous hemisphere & Near/far + visible & Same\\
		Cross-projection & Perspective face views & ERP-aligned visible & Same\\
		\textbf{Cross-rotation (ours)} & \textbf{Masked ERP} & \textbf{Dense sphere} & \textbf{Cross}\\
		\bottomrule
	\end{tabular}
\end{table}

\paragraph{Predicting visible and unseen rays.}
When a target ray lies outside $\Omega_C$, its representation must be inferred from surrounding context. When a target ray lies inside $\Omega_C$, its local RGB signal is observed by the student, yet predicting the teacher's representation remains nontrivial for two reasons. First, the teacher observes all of $\mathbb{S}^2$, so its token at $u\in\Omega_C$ incorporates global context unavailable to the masked student. Second, when $R_T\neq R_S$, the local surface around $u$ undergoes nonlinear 2D warping between the student's rotated ERP grid and the teacher's canonical grid. Predicting unseen rays emphasizes contextual completion, whereas predicting visible rays across frames directly penalizes projection-induced feature drift.

\paragraph{Geometric supervision without architectural constraints.}
On $\mathbb{S}^2$, any rotation $R\in\mathrm{SO}(3)$ is a solid-angle-preserving bijection $u\mapsto Ru$. Up to discrete raster sampling and interpolation, ray correspondence between rotated panoramas is exact and requires no depth, motion, or correspondence estimation. We embed this exact geometric relation into JEPA target construction rather than specialized spherical layers, and evaluate empirically in Sec.~\ref{sec:predict} and Sec.~\ref{sec:understanding} which geometric choices drive representation quality.

\begin{figure*}[t]
	\centering
	\includegraphics[width=.97\textwidth]{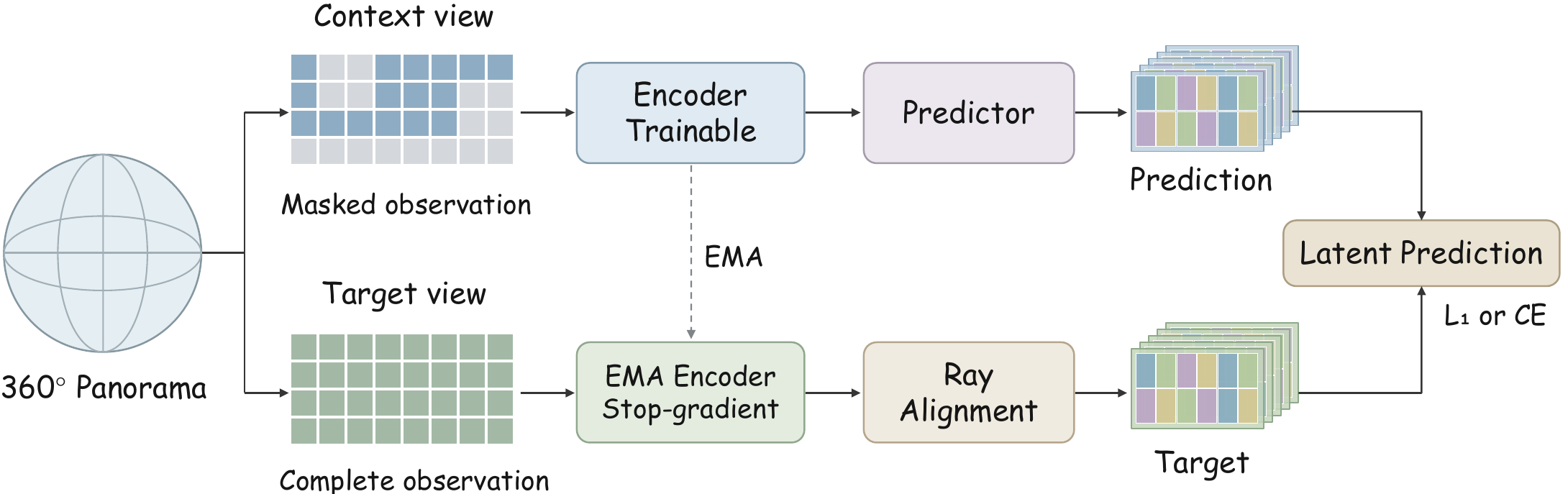}
	\caption{\textbf{Overview of 360°-JEPA.} The student encodes a masked, rotated panorama at $256\times512$ resolution ($R_S$) and predicts dense latent targets across its grid through a lightweight transformer predictor. The momentum teacher encodes the complete panorama at $384\times768$ resolution in frame $R_T$. Exact ray transport $R_T^{-1}R_S u_i$ maps each masked ($M$) and visible ($C$) student patch into the teacher grid for solid-angle-weighted matching over continuous embeddings (\textbf{360°-JEPA-C}) or learned prototype distributions (\textbf{360°-JEPA-P}). Only the frozen student encoder is retained downstream.}
	\Description{Two branches from a panorama lead through the student encoder and predictor or the momentum teacher and spherical alignment to a shared dense latent loss. A dashed arrow indicates the EMA update.}\label{fig:overview}
\end{figure*}

\section{360°-JEPA}
\mbox{\textbf{360°-JEPA}} pairs a plain pretrained ViT encoder with a masked-context predictor and a momentum teacher, defining every target by its physical ray, teacher coordinate frame, and latent parameterization (Fig.~\ref{fig:overview}).

\subsection{Panoramic Predictive Architecture}
Given an omnidirectional observation $I:\mathbb{S}^2\to\mathbb{R}^3$, we partition the student's ERP patch grid into visible context tokens $C$ and masked tokens $M$. The student encoder $f_\theta$ processes only $C$, and a transformer predictor $g_\phi$ takes these context embeddings along with positional tokens for all supervised locations $i\in C\cup M$ to output predictions $p_i$. In parallel, the teacher encoder $f_\xi$ processes the unmasked panorama; its outputs are detached and $\xi$ is updated as an exponential moving average of $\theta$. In our controlled DINOv3 comparisons, continuous and probabilistic instances share the exact initialization, masking pattern, optimizer, and predictor $g_\phi$, differing only in the prototype projection head and matching loss.

\subsection{Target Frames and Physical-Ray Correspondence}
Let $R_S,R_T\in\mathrm{SO}(3)$ map local student and teacher camera rays to the source panorama frame, producing observations $I_{R_S}(u)=I(R_S u)$ and $I_{R_T}(u)=I(R_T u)$. Student ray $u_i\in\mathbb{S}^2$ corresponds to the identical physical ray
\begin{equation}
	u_i^T = R_T^{-1} R_S u_i
\end{equation}
in the teacher frame. Writing longitude $\lambda\in[-\pi,\pi)$ and latitude $\phi\in[-\pi/2,\pi/2]$ for $u\in\mathbb{S}^2$, normalized ERP coordinates in $[0,1)\times[0,1]$ are
\begin{equation}
	\pi(u) = \left(\frac{\lambda}{2\pi}+\frac{1}{2},\; \frac{1}{2}-\frac{\phi}{\pi}\right),
\end{equation}
wrapping periodically in longitude at $\lambda=\pm\pi$. Given the teacher's channel-normalized spatial token grid $Z_T$, the aligned continuous target at student site $i$ is obtained by seam-wrapped bilinear interpolation followed by layer normalization:
\begin{equation}
	t_i = \mathrm{LN}\!\left(\mathrm{bilinear}\big(Z_T,\, \pi(R_T^{-1}R_S u_i)\big)\right).\label{eq:bilinear-target}
\end{equation}
The same ray mapping $\pi(R_T^{-1}R_S u_i)$ defines aligned teacher sites for both masked ($i\in M$) and visible ($i\in C$) patches across continuous and probabilistic variants:
\begin{itemize}
	\item \textbf{Same-frame prediction ($R_T = R_S$):} Student and teacher share the same orientation, either both upright ($R_T=R_S=I$) or sharing a common random rotation ($R_T=R_S=R$).
	\item \textbf{Cross-rotation prediction ($R_T = I,\; R_S = R$):} The teacher remains in a canonical upright frame while the student is rotated. By default, for gravity-oriented indoor and street scenes we draw a uniform axis on $\mathbb{S}^2$ and rotation angle $\theta\sim\mathcal{U}[0^\circ,90^\circ]$; for unconstrained 6-DoF settings requiring full upside-down invariance, we draw $R_S\sim\mathrm{Haar}(\mathrm{SO}(3))$ uniformly over the entire rotation group (Sec.~\ref{sec:spherical-main}).
\end{itemize}

\subsection{Asymmetric-Resolution Targets and ERP Chart Jacobian}\label{sec:warp-jacobian}
Away from the longitudinal seam and poles, mapping a teacher ray back to student ERP coordinates defines a smooth chart transition $\Phi_R = \pi \circ R_T^{-1}R_S \circ \pi^{-1}$ on $(0,1)^2$. Because $R_T^{-1}R_S\in\mathrm{SO}(3)$ preserves spherical solid angle $d\Omega = \cos\phi\,d\phi\,d\lambda$, a student site at latitude $\phi_S$ mapped to teacher latitude $\phi_T$ induces a $2\times2$ raster Jacobian $D\Phi_R(u_i)$ with area determinant $|\det D\Phi_R(u_i)| = \cos\phi_S / \cos\phi_T$. Letting $\sigma_1 \ge \sigma_2 > 0$ denote the singular values of $D\Phi_R(u_i)$, local ERP deformation decomposes into anisotropic shape stretching and raster area scaling:
\begin{equation}
	\kappa_{\mathrm{shape}}(u_i;R) = \log\!\left(\frac{\sigma_1}{\sigma_2}\right), \qquad \kappa_{\mathrm{area}}(u_i;R) = \big|\log(\sigma_1\sigma_2)\big|.
	\label{eq:jacobian-distortion}
\end{equation}
As $|\phi_S|\to\pi/2$ under camera tilt, $\cos\phi_S\to 0$ and $\kappa_{\mathrm{shape}}$ grows sharply: a single $16\times16$ student patch near the pole spans an elongated longitudinal wedge on $\mathbb{S}^2$ while mapping to a compact equatorial neighborhood in the upright teacher. Because $\pi(R_T^{-1}R_S u_i)$ indexes continuous directions rather than discrete patch indices, student and teacher grids need not match in resolution. By default, we pair a $256\times512$ student ERP ($16\times32$ token grid at patch size $16$) with a denser $384\times768$ teacher ERP ($24\times48$ grid) sampled directly from the source panorama, resolving finer canonical spatial structure ($+4.10\pm1.33$ depth $\delta_1$ over symmetric $256\times512$ teachers; Table~\ref{tab:teacherres}) while keeping student memory low and leaving deployment resolution unchanged.

\subsection{Spherical Predictive Objectives}
Under the normalized $\mathrm{SO}(3)$-invariant solid-angle measure $d\mu(\lambda,\phi)=\frac{1}{4\pi}\cos\phi\,d\phi\,d\lambda$ on $\mathbb{S}^2$, uniform ERP raster cells have spherical weight proportional to $w_i=\cos\phi_i$. Approximating spherical integration over $S\subseteq C\cup M$ by the quadrature average
\begin{equation}
	D(S) = \frac{\sum_{i\in S} w_i\,\ell_i}{\sum_{i\in S} w_i}, \qquad \mathcal{L} = D(M) + \lambda\, D(C),\label{eq:spherical-loss}
\end{equation}
our objective supervises both masked and visible patches (with default $\lambda=0.5$). We study two latent target parameterizations within the identical predictive architecture:

\paragraph{Continuous latent prediction (360°-JEPA-C)}
With feature dimension $d$, the predictor regresses detached normalized teacher vectors directly under an $\ell_1$ loss:
\begin{equation}
	\ell_i^{\mathrm{C}} = \frac{1}{d}\,\big\|p_i - \operatorname{sg}(t_i)\big\|_1.
\end{equation}

\paragraph{Probabilistic latent prediction (360°-JEPA-P)}
Predictor outputs and aligned teacher features are mapped by online prototype heads (using DINO/iBOT centering and temperature sharpening \citep{dino,ibot}, without semantic class labels) into distributions $q_i^S, q_i^T\in\Delta^{K-1}$ over $K=8{,}192$ learned prototypes:
\begin{equation}
	\ell_i^{\mathrm{P}} = -\sum_{k=1}^{K} \operatorname{sg}(q_{ik}^T)\log q_{ik}^S.
\end{equation}
In our controlled DINOv3 factorial, all conditions omit any global \texttt{[CLS]} token loss and supervise identical masked and visible patch sets. We denote the probabilistic and continuous instances simply by \textbf{P} and \textbf{C}.

\subsection{Cross-Orientation Consistency and Bare-Encoder Equivariance}
Let $(U_R h)(u)=h(Ru)$ denote spherical field transport under $R\in\mathrm{SO}(3)$ on $L^1(\mathbb{S}^2,\mu)$. Because $R$ is bijective and $\mu$ is $\mathrm{SO}(3)$-invariant, $U_R$ is an isometry: $\|U_R h\|_{L^1(\mu)}=\|h\|_{L^1(\mu)}$. For dense predictor fields $P_R, P_{R'}$ produced under any two camera orientations $R, R'\in\mathrm{SO}(3)$ and a common detached upright teacher field $T$, isometric transport and the triangle inequality yield
\begin{equation}
	\big\|U_R^{-1}P_R - U_{R'}^{-1}P_{R'}\big\|_{L^1(\mu)} \;\leq\; \big\|P_R - U_R T\big\|_{L^1(\mu)} + \big\|P_{R'} - U_{R'} T\big\|_{L^1(\mu)}.
\end{equation}
Driving predictions across orientations toward a single canonical teacher field $T$ therefore upper-bounds pairwise cross-orientation prediction disagreement over $\mathrm{SO}(3)$, with discrete ERP quadrature (Eq.~\ref{eq:spherical-loss}) and seam-wrapped interpolation (Eq.~\ref{eq:bilinear-target}) approximating this continuous objective. Crucially, however, bounding predictor outputs $P_R = g_\phi(f_\theta(\cdot))$ does \emph{not} algebraically guarantee equivariance in the bare encoder $f_\theta$ deployed after discarding $g_\phi$. We therefore test predictor-free frozen encoder equivariance directly across latitude bands and warp-Jacobian anisotropy quintiles $\kappa_{\mathrm{shape}}$ in Sec.~\ref{sec:understanding} and Sec.~\ref{sec:spherical-main}.

\section{Experiments}
We evaluate 360°-JEPA in four stages: (1) standardized benchmarking protocols across 14 omnidirectional tracks (Sec.~\ref{sec:repbench}); (2) controlled comparisons against self-supervised and spherical SSL methods under matched panoramic exposure alongside compute/memory accounting (Sec.~\ref{sec:main}); (3) factorial ablations isolating target parameterization, spherical task geometry, visible-ray transport, and bare-encoder equivariance (Sec.~\ref{sec:predict}); and (4) large-scale evaluation across \textbf{360RepBench}, $16$ diverse visual architectures, five cross-dataset transfer benchmarks, and six DINOv3 model capacities up to $6.7\mathrm{B}$ parameters (Secs.~\ref{sec:bench-results}--\ref{sec:model-scaling}).

\subsection{Experimental Setup}
\paragraph{Adaptation data and optimization.}
Our 85k adaptation manifest comprises 35,437 Holo360D \citep{panoExtraHolo}, 24,632 SUN360 \citep{panoExtraSUN}, 18,000 Structured3D \citep{panoExtraStructured}, and 6,931 Matterport3D \citep{panoExtraMatterport} panoramas, all verified to have distinct SHA-256 file hashes. Stanford2D3D \citep{stanford} serves as our primary benchmark; for Structured3D and Matterport3D transfer tests, held-out test building IDs are strictly excluded from the 85k adaptation manifest.

Base and Large ViT backbones have $86.83\mathrm{M}$ ($d=768$) and $304.68\mathrm{M}$ ($d=1{,}024$) parameters ($303.13\mathrm{M}$ for DINOv3-L/16). Our default ViT-L predictor has 12 layers, width 384, and 12 heads, with four-block quadrant masking leaving half ($256$) of the $512$ student patches visible. We train with AdamW, global batch size 32, encoder and predictor learning rates $2\times10^{-5}$ and $10^{-4}$, weight decay $0.04$, and constant teacher EMA momentum $0.996$. One pass over the 85k pool executes $2{,}656$ updates ($84{,}992$ image presentations). Matched comparisons share sample ordering and evaluation draws; we report training-seed means and sample standard deviations where replicated (seeds 42, 43, 44).

\subsubsection{360RepBench}\label{sec:repbench}
Upright semantic accuracy alone cannot tell us whether an encoder preserves physical-ray identity across camera rotations, separates seam-crossing instances, or retains enough fine radiometric structure to restore a degraded panorama. We introduce \textbf{360RepBench: A Unified Benchmark for Panoramic Visual Representations}, comprising 14 standardized tracks across four capability domains—ten downstream vision tasks and four geometry-aware spherical diagnostics (Table~\ref{tab:repbench-protocol} in Appendix~\ref{app:repbench}). Every track fixes the data split, frozen readout architecture, optimization budget, and selection rule across all evaluated perspective and panoramic checkpoints (complete implementation specifications appear in Appendix~\ref{app:repbench}).

\emph{Scene Perception} (Tracks~1--4) probes upright/rotated semantic segmentation, metric depth, surface normals, and room classification on Stanford2D3D. \emph{Image Restoration} (Tracks~5--7) evaluates deraining, dehazing, and camera denoising on \textbf{PanoEnhance-10K}, whose 10,000 clean outdoor street panoramas yield 30,000 pixel-aligned degraded--clean pairs split by capture sequence ($8{,}000/1{,}000/1{,}000$ viewpoints). \emph{Instance Understanding} (Tracks~8--10) evaluates seven-class object detection and instance segmentation via a longitude-periodic ViTDet Mask R-CNN readout—lifting seam-crossing recall from $26.73\%$ to $67.26\%$ (Appendix~\ref{app:repbench})—alongside human pose on OmniEgoPose~V5 indoor. \emph{Spherical Understanding} (Tracks~11--14) directly tests polar label survival, parameter-free dense ray matching under $\mathrm{SO}(3)$ Haar rotations, partial-view heading estimation, and $90^\circ$-tilted cross-camera room retrieval. For cross-dataset transfer (Sec.~\ref{sec:multidata}), held-out test splits contain $1{,}697$ Structured3D and $1{,}850$ Matterport3D panoramas alongside SynPASS, DensePASS, and Deep360 outdoor benchmarks.

\begin{table*}[t]\centering\footnotesize\setlength{\tabcolsep}{0pt}
\caption{\textbf{Annotation-free self-supervised panoramic representation comparison under matched 85k exposure.} All ViT-L adaptations run a single pass over the same 85k unlabeled panorama manifest ($2{,}656$ updates, $84{,}992$ presentations) at $256\times512$ student resolution with zero warm-up and zero external pseudo-labels. EquiSSL reports 100-epoch icosahedral pretraining ($162$-node bottleneck; 4-stage multiscale readout reaches $9.74$ U / $9.72$ R / $5.33^\circ$ Match in Appendix~\ref{app:equimulti}). Stars ($^*$) denote three-seed means (seeds 42, 43, and 44) on V-JEPA~2.1-L; DINOv3-L rows report mean $\pm$ sample SD across seeds 42, 43, and 44 on perception/pose tracks and single-seed spherical diagnostics (partial-FoV heading errors in Table~\ref{tab:main-sphere}, Appendix~\ref{app:benchmark-results}). Best scores in each backbone group and overall are in \textbf{bold}.}\label{tab:main-comparison}
\begin{tabular*}{\textwidth}{@{\extracolsep{\fill}}lrrrrrrrrr}\toprule
Frozen SSL encoder / objective & Upright $\uparrow$ & Rotated $\uparrow$ & Drop (\%) $\downarrow$ & Polar $\uparrow$ & Match ($^\circ$) $\downarrow$ & Room R@1 $\uparrow$ & Depth $\delta_1$ $\uparrow$ & Scene $\uparrow$ & PCK@.10 $\uparrow$\\\midrule
\multicolumn{10}{l}{\emph{Spherical gauge-equivariant SSL on icosahedral meshes (iBOT + masked RGB, 100 epochs)}}\\
EquiSSL (reproduced) & 7.70 & 7.34 & 4.59 & 5.85 & \textbf{7.97} & 15.45 & 34.60 & 43.70 & 52.61\\\midrule
\multicolumn{10}{l}{\emph{One-pass 85k SSL adaptation from V-JEPA 2.1-L ($2{,}656$ updates, $304.68\mathrm{M}$ params)}}\\
V-JEPA 2.1-L (unadapted) & 43.26 & 28.88 & 33.24 & 3.66 & 64.07 & 4.40 & 69.99 & 86.33 & 76.18\\
+ Masked RGB reconstruction (MAE) & 43.78 & 30.43 & 30.49 & 4.94 & 46.37 & 9.62 & 69.02 & 86.06 & 77.42\\
+ Same-frame iBOT & 46.06 & 33.34 & 27.62 & 4.60 & 45.06 & 4.34 & 71.08 & 87.94 & 76.67\\
+ Same-frame iBOT + masked RGB & 46.15 & 33.81 & 26.74 & 4.80 & 42.59 & 5.22 & 71.75 & 87.40 & 76.67\\
+ Pure Vanilla JEPA ($256\times512$, uniform) & 43.08 & 30.68 & 28.78 & 3.82 & 60.50 & 4.88 & 65.72 & 86.86 & 73.95\\
+ Upright same-frame JEPA$^*$ & 45.86 & 34.79 & 24.14 & 5.35 & 54.02 & 2.71 & 72.68 & 87.22 & \textbf{77.50}\\
+ Shared-rotation JEPA ($R_T=R_S$)$^*$ & 44.55 & 33.04 & 25.84 & 5.95 & 58.12 & 2.10 & 71.65 & 85.97 & 77.01\\
+ Cross-rotation iBOT (\textbf{360°-JEPA-P})$^*$ & 47.72 & 44.06 & 7.67 & 34.54 & 20.32 & 33.47 & 73.41 & \textbf{88.38} & 76.84\\
+ \textbf{360°-JEPA-C (ours)}$^*$ & \textbf{48.18} & \textbf{46.69} & \textbf{3.09} & \textbf{38.65} & \textbf{19.47} & \textbf{41.46} & \textbf{74.40} & 88.20 & 77.42\\\midrule
\multicolumn{10}{l}{\emph{One-pass 85k SSL adaptation from DINOv3-L ($2{,}656$ updates, $303.13\mathrm{M}$ params; three-seed mean $\pm$ SD)}}\\
DINOv3-L (unadapted) & 51.00 & 46.08 & 9.64 & 19.72 & 43.06 & 35.77 & 67.25 & 84.99 & \textbf{77.42}\\
+ Same-frame P (DINO/iBOT-style) & $52.02\pm0.51$ & $50.33\pm0.84$ & $3.25\pm1.04$ & 39.97 & 41.55 & 37.06 & $75.14\pm1.42$ & $\mathbf{87.04}\pm0.15$ & $76.76\pm0.14$\\
+ Same-frame C (I-JEPA-style) & $51.47\pm0.34$ & $48.85\pm0.43$ & $5.08\pm0.22$ & 35.42 & 43.75 & 34.96 & $77.62\pm0.80$ & $86.51\pm0.41$ & $75.52\pm0.38$\\
+ \textbf{360°-JEPA-P (ours)} & $\mathbf{52.38}\pm0.26$ & $\mathbf{51.54}\pm0.61$ & $\mathbf{1.60}\pm0.67$ & \textbf{46.78} & 29.76 & 44.44 & $76.33\pm0.99$ & $86.68\pm0.41$ & $77.01\pm0.62$\\
+ \textbf{360°-JEPA-C (ours)} & $51.60\pm0.19$ & $50.04\pm0.22$ & $3.02\pm0.63$ & 45.36 & \textbf{26.99} & \textbf{45.87} & $\mathbf{78.19}\pm0.10$ & $85.52\pm0.46$ & $75.35\pm0.52$\\\bottomrule
\end{tabular*}\end{table*}

\subsection{Effectiveness and Efficiency}\label{sec:main}
Table~\ref{tab:main-comparison} evaluates \textbf{360°-JEPA} against self-supervised and spherical SSL baselines without any external task labels or specialist teachers. On icosahedral meshes, we benchmark 100-epoch gauge-equivariant \textbf{EquiSSL} \citep{equissl} (spherical gauge attention with rotation-aligned iBOT and masked RGB reconstruction). On plain ViT-L encoders under matched one-pass panoramic exposure ($85\mathrm{k}$ inventory, $2{,}656$ updates, $84{,}992$ presentations), we compare pixel reconstruction (MAE), online patch self-distillation (iBOT and iBOT + MAE), symmetric Vanilla JEPA, asymmetric-teacher upright JEPA, shared-rotation augmentation ($R_T=R_S=R$), and cross-frame ray-aligned latent prediction (\textbf{360°-JEPA-P} and \textbf{360°-JEPA-C}) initialized from both V-JEPA~2.1-L and DINOv3-L.

Across every self-supervised baseline, cross-frame ray-aligned latent prediction delivers decisive gains. While gauge-equivariant EquiSSL achieves tight intrinsic ray matching ($7.97^\circ$), forfeiting web-scale ViT pretraining limits its dense semantic discrimination ($7.70$ upright mIoU). On plain ViT-L backbones, conventional planar SSL objectives—masked RGB reconstruction ($30.43$ rotated mIoU, $4.94$ polar), same-frame iBOT ($33.34$ rotated, $4.60$ polar), Vanilla JEPA ($30.68$ rotated, $3.82$ polar), and even shared-rotation augmentation ($33.04$ rotated, $5.95$ polar, $58.12^\circ$ match)—fail to heal polar projection distortion. Introducing physical-ray transport in \textbf{360°-JEPA} lifts V-JEPA~2.1-L rotated mIoU by $+17.81$ points over initialization ($28.88\to46.69$, cutting orientation drop from $33.24\%$ to $3.09\%$), jumps polar mIoU more than $10\times$ ($3.66\to38.65$), lowers dense ray-matching error from $64.07^\circ$ to $19.47^\circ$ ($1.41^\circ$ heading error), and boosts $90^\circ$-tilted cross-camera room retrieval from $4.40\%$ to $41.46\%$.

On DINOv3-L, same-frame latent adaptation leaves directional matching and tilted retrieval virtually unchanged relative to unadapted DINOv3-L ($41.55^\circ$ / $43.75^\circ$ vs.\ $43.06^\circ$ match; $37.06\%$ / $34.96\%$ vs.\ $35.77\%$ R@1). Switching to cross-frame \textbf{360°-JEPA-P} raises rotated mIoU to $51.54\pm0.61$ ($1.60\%$ drop) and more than doubles polar semantic retention ($19.72\to46.78$), while \textbf{360°-JEPA-C} lifts linear-probe depth $\delta_1$ by $+10.94$ points ($67.25\%\to78.19\%\pm0.10$), cuts ray-matching error to $26.99^\circ$ ($45.87\%$ tilted retrieval), and preserves periodic instance localization ($17.11\pm0.09$ / $17.38\pm0.16$ Box AP and $13.68\pm0.23$ / $13.77\pm0.14$ Mask AP vs.\ $17.31 / 13.61$ unadapted; Appendix~\ref{app:benchmark-results}). Extending 360°-JEPA to ten passes with stabilized teacher updates further lifts upright and rotated mIoU jointly to $53.17$ and $52.95$ (Appendix~\ref{sec:lr-ema-tenpass}), and capacity scaling reaches $54.98 / 54.49$ (Sec.~\ref{sec:model-scaling}).

\paragraph{Lightweight adaptation and zero inference overhead.}\label{sec:main-efficiency}
Because 360°-JEPA encodes only $256$ visible tokens at $256\times512$ resolution in the trainable student, evaluates the $384\times768$ teacher without gradients, and requires zero warm-up or offline pseudo-label rendering, one pass over 85k panoramas completes in $1.22$--$1.31$ GPU-hours on $4\times$ A100 ($8.34$--$9.06\,\mathrm{GiB}$ peak VRAM), $1.51$ GPU-hours on $8\times$ RTX PRO 6000, or $0.411$ GPU-hours ($24.6\,\mathrm{min}$, $10.09\,\mathrm{GiB}$ VRAM) on a single RTX PRO 6000 GPU (detailed hardware profiles appear in Appendix~\ref{sec:scaling}). After adaptation, discarding the lightweight predictor and teacher leaves the unmodified student ViT at its exact original deployment cost ($335.81$ GFLOPs, $50.53\,\mathrm{ms}$ median BF16 latency on~A100).

\subsection{Understanding Predictive Learning on the Sphere}\label{sec:predict}
We next disentangle the two core design factors of 360°-JEPA: \emph{latent target parameterization} and \emph{spherical task geometry}.

\paragraph{Target parameterization versus coordinate frame.}
Table~\ref{tab:factorial-core} presents the complete nine-metric replicated $2\times2$ factorial on DINOv3-L (seeds 42, 43, 44) crossing Probabilistic (\textbf{P}) versus Continuous (\textbf{C}) targets with Same-frame versus Cross-frame supervision under identical sample orders, masks, predictors, and $2{,}656$-step budgets.

\begin{table*}[t]\centering\footnotesize\setlength{\tabcolsep}{4.8pt}
\caption{\textbf{Complete $2\times2$ DINOv3-L adaptation factorial (mean $\pm$ sample SD across seeds 42, 43, and 44; fixed epoch-8 linear/ridge heads).} Probabilistic (\textbf{P}) and Continuous (\textbf{C}) latent targets share identical quadrant masks, width-384 predictors, sample orderings, and $2{,}656$-step budgets alongside the unadapted DINOv3-L initialization. Best scores are in \textbf{bold}.}\label{tab:factorial-core}
\begin{tabular}{lr|cc|cc}\toprule
 & Unadapted & \multicolumn{2}{c|}{Probabilistic target (\textbf{360°-JEPA-P})} & \multicolumn{2}{c}{Continuous target (\textbf{360°-JEPA-C})}\\
\cmidrule(lr){3-4}\cmidrule(lr){5-6}
Downstream metric & DINOv3-L & P-Same ($R_T\!=\!R_S$) & P-Cross ($R_T\!\neq\!R_S$) & C-Same ($R_T\!=\!R_S$) & C-Cross ($R_T\!\neq\!R_S$)\\\midrule
Upright mIoU (\%) $\uparrow$ & 51.00 & $52.02\pm0.51$ & $\mathbf{52.38}\pm0.26$ & $51.47\pm0.34$ & $51.60\pm0.19$\\
Rotated mIoU (\%) $\uparrow$ & 46.08 & $50.33\pm0.84$ & $\mathbf{51.54}\pm0.61$ & $48.85\pm0.43$ & $50.04\pm0.22$\\
Relative mIoU drop (\%) $\downarrow$ & 9.64 & $3.25\pm1.04$ & $\mathbf{1.60}\pm0.67$ & $5.08\pm0.22$ & $3.02\pm0.63$\\
Depth $\delta_1$ (\%) $\uparrow$ & 67.25 & $75.14\pm1.42$ & $76.33\pm0.99$ & $77.62\pm0.80$ & $\mathbf{78.19}\pm0.10$\\
Depth RMSE (m) $\downarrow$ & 0.3442 & $0.3078\pm0.0058$ & $0.3042\pm0.0045$ & $\mathbf{0.3032}\pm0.0030$ & $0.3037\pm0.0006$\\
Depth AbsRel $\downarrow$ & 0.2010 & $0.1752\pm0.0044$ & $0.1722\pm0.0029$ & $0.1718\pm0.0031$ & $\mathbf{0.1704}\pm0.0022$\\
Scene Top-1 (\%) $\uparrow$ & 84.99 & $\mathbf{87.04}\pm0.15$ & $86.68\pm0.41$ & $86.51\pm0.41$ & $85.52\pm0.46$\\
Pose PCK@0.05 (\%) $\uparrow$ & 49.38 & $49.05\pm0.62$ & $48.97\pm0.57$ & $47.64\pm0.66$ & $48.80\pm0.52$\\
Pose PCK@0.10 (\%) $\uparrow$ & \textbf{77.42} & $76.76\pm0.14$ & $77.01\pm0.62$ & $75.52\pm0.38$ & $75.35\pm0.52$\\\bottomrule
\end{tabular}\end{table*}

Two clear findings emerge. First, every latent prediction cell improves substantially over unadapted DINOv3-L on dense semantics, depth, and room recognition, and switching from same-frame to cross-frame ray transport raises rotated mIoU by $+1.21\pm1.02$ points with probabilistic targets and $+1.19\pm0.52$ points with continuous targets (within-seed paired differences), with negligible interaction ($-0.02\pm0.93$) while nearly halving relative orientation drop ($3.25\%\to1.60\%$ for \textbf{P} and $5.08\%\to3.02\%$ for \textbf{C}). Second, target parameterization governs task readout affinity: averaged across frames, continuous prediction shifts upright and rotated mIoU by $-0.66\pm0.28$ and $-1.49\pm0.55$ points relative to probabilistic prediction while lifting Stanford linear depth $\delta_1$ by $+2.16\pm0.79$ points (and improving all six surface-normal metrics; Appendix~\ref{app:benchmark-results}). Target form and geometric frame transport thus exert distinct, additive~effects.

\paragraph{Context support and target geometry.}
We also compare the five spherical task geometries in Table~\ref{tab:taskspace}: multi-cap spherical context, near- versus far-boundary hemisphere extrapolation, perspective-to-ERP cross-projection (which alters attention support, sampling density, and projection jointly), and dense cross-rotation. In an initial 17k-panorama V-JEPA~2.1-B screen ($532$ updates; Table~\ref{tab:geometry} in Appendix~\ref{sec:auxiliary}), cross-rotation immediately gains $+9.51$ rotated mIoU points over Vanilla JEPA while trailing by $8.41$ depth points, and near extrapolation outperforms far extrapolation on both metrics. At a full 100k-panorama budget ($3{,}125$ updates; Table~\ref{tab:geometry100k}), that short-horizon depth trade-off disappears: dense cross-rotation outperforms every alternative across all metrics, improving over Vanilla JEPA in upright mIoU ($+1.98$), rotated mIoU ($+11.12$), and depth $\delta_1$ ($+4.58$), while near extrapolation remains stronger than far extrapolation ($40.20$ vs.\ $37.56$ upright).

\begin{table}[t]\centering\footnotesize\setlength{\tabcolsep}{4.2pt}
\caption{\textbf{Spherical prediction task geometries after one pass over 100k panoramas (V-JEPA~2.1-B, $3{,}125$ updates, single-run endpoints).}}\label{tab:geometry100k}
\begin{tabular}{lrrr}\toprule
Prediction task & Upright $\uparrow$ & Rotated $\uparrow$ & Depth $\delta_1$ $\uparrow$\\\midrule
Vanilla JEPA & 40.86 & 27.21 & 66.97\\
Spherical context (caps) & 40.86 & 27.33 & 66.07\\
Near extrapolation & 40.20 & 25.07 & 68.12\\
Far extrapolation & 37.56 & 23.11 & 67.43\\
Cross-projection (cube $\to$ ERP) & 32.62 & 20.62 & 54.33\\
\textbf{Dense cross-rotation (ours)} & \textbf{42.84} & \textbf{38.33} & \textbf{71.55}\\\bottomrule
\end{tabular}\end{table}

\subsubsection{Predicting the Visible versus the Unseen}\label{sec:understanding}
\paragraph{Separating target transport from rotation augmentation.}
Across V-JEPA 2.1-L seeds 42, 43, and 44, rotating both student and teacher together ($R_T=R_S=R$) yields $44.55$ upright and $33.04$ rotated mIoU, whereas transporting targets from an upright teacher ($R_T=I, R_S=R$) reaches $48.18$ and $46.69$—giving paired rotated gains of $+12.50$, $+13.86$, and $+14.59$ points ($+13.65\pm1.07$ mean $\pm$ SD; Table~\ref{tab:visibleL}). Decomposing by rotation axis shows that $\pm90^\circ$ yaw adds $+3.49$ points, whereas $90^\circ$ tilts about the two horizontal axes—which warp equatorial content into polar latitudes—add $+33.95$ and $+34.57$~points.

\paragraph{Visible-ray transport accounts for most tilt robustness.}
To identify which supervised locations drive this gain, we independently switch masked ($M$) and visible ($C$) targets between the rotated student frame (\texttt{Same}) and the transported upright teacher frame (\texttt{Cross}). In a two-factor ViT-B study, transporting visible targets while keeping masked targets in the student frame adds $+7.09$ and $+6.83$ mIoU points on the two horizontal tilt axes; once visible targets are transported, also transporting masked targets changes those scores by just $-0.05$ and $-0.10$ (and on a separate ViT-L control, masked-only supervision yields $42.97$ rotated mIoU and $70.51\%$ depth $\delta_1$ versus $46.40$ and $76.90\%$ for joint all-site supervision).

\begin{table*}[t]
	\caption{\textbf{Target-frame and supervision-scope ablations on V-JEPA 2.1-L (means over seeds 42, 43, 44).} \emph{Top:} $2\times2$ factorial independently setting masked ($M$) and visible ($C$) targets to the rotated student frame (\texttt{Same}) or transported upright teacher frame (\texttt{Cross}). \emph{Bottom:} Supervision-scope ablation varying active loss terms.}\label{tab:visibleL}
	\centering\footnotesize\setlength{\tabcolsep}{6pt}
	\begin{tabular}{lllrrr}\toprule
		Setting & Masked target & Visible target & Upright $\uparrow$ & Rotated $\uparrow$ & Depth $\delta_1$ $\uparrow$\\\midrule
		\multicolumn{6}{l}{\emph{Matched target-frame factorial (seeds 42, 43, 44)}}\\
		Shared rotation & Same & Same & 44.55 & 33.04 & 71.65\\
		Masked cross-rotation & Cross & Same & 46.81 & 42.03 & 75.10\\
		Visible cross-rotation & Same & Cross & 47.90 & 46.10 & \textbf{76.06}\\
		\textbf{Dense cross-rotation (ours)} & Cross & Cross & \textbf{48.18} & \textbf{46.69} & 74.40\\\midrule
		\multicolumn{6}{l}{\emph{Supervision scope (seeds 42, 43, 44)}}\\
		Masked-only prediction & Cross & -- & 46.90 & 43.02 & 70.53\\
		Visible-only prediction & -- & Cross & 46.88 & 46.11 & \textbf{75.08}\\
		\textbf{Dense prediction (ours)} & Cross & Cross & \textbf{48.18} & \textbf{46.69} & 74.40\\
		\bottomrule\end{tabular}
\end{table*}

The replicated three-seed ViT-L factorial in Table~\ref{tab:visibleL} confirms this effect at scale. Over shared rotation ($33.04$ rotated mIoU), transporting visible targets alone adds $+13.06\pm0.80$ rotated mIoU points ($46.10$), exceeding masked-only transport ($+8.99\pm0.96$, reaching $42.03$). Once visible targets cross frames, also transporting masked targets adds only $+0.59\pm0.38$ points (reaching $46.69$, for total paired gains of $+3.63\pm0.17$ upright, $+13.65\pm1.07$ rotated, and $+2.74\pm2.86$ depth points). In the scope block, visible-only cross-rotation already reaches $46.11$ rotated mIoU and $75.08\%$ depth $\delta_1$, while combining masked and visible supervision yields the highest upright mIoU ($48.18$). Furthermore, Table~\ref{tab:scopeobjective} shows that adding visible-site supervision consistently improves upright mIoU, rotated mIoU, and depth $\delta_1$ for both iBOT-style prototype targets and continuous JEPA targets across Base and Large backbones.

\begin{table}[t]
	\caption{\textbf{Supervision scope across iBOT and JEPA objectives on V-JEPA~2.1 Base and Large.} U and R denote upright and rotated Area~5~mIoU.}\label{tab:scopeobjective}
	\centering\footnotesize\setlength{\tabcolsep}{3.2pt}
	\begin{tabular*}{\columnwidth}{@{\extracolsep{\fill}}llrrr@{}}\toprule
		Backbone & Objective & U $\uparrow$ & R $\uparrow$ & $\delta_1$ $\uparrow$\\\midrule
		ViT-B & Masked iBOT & 42.48 & 36.32 & 67.74\\
		ViT-B & \textbf{Dense iBOT} & \textbf{43.95} & 38.38 & 70.89\\
		ViT-B & Masked JEPA & 41.96 & 36.38 & 66.12\\
		ViT-B & \textbf{Dense JEPA} & 43.59 & \textbf{39.14} & \textbf{71.71}\\\midrule
		ViT-L & Masked iBOT & 45.91 & 42.20 & 69.20\\
		ViT-L & \textbf{Dense iBOT} & \textbf{47.95} & 44.15 & 71.59\\
		ViT-L & Masked JEPA & 46.69 & 42.73 & 72.30\\
		ViT-L & \textbf{Dense JEPA} & 47.85 & \textbf{46.13} & \textbf{76.82}\\
		\bottomrule
	\end{tabular*}
\end{table}

\begin{figure*}[t]
	\centering\includegraphics[width=.8\textwidth]{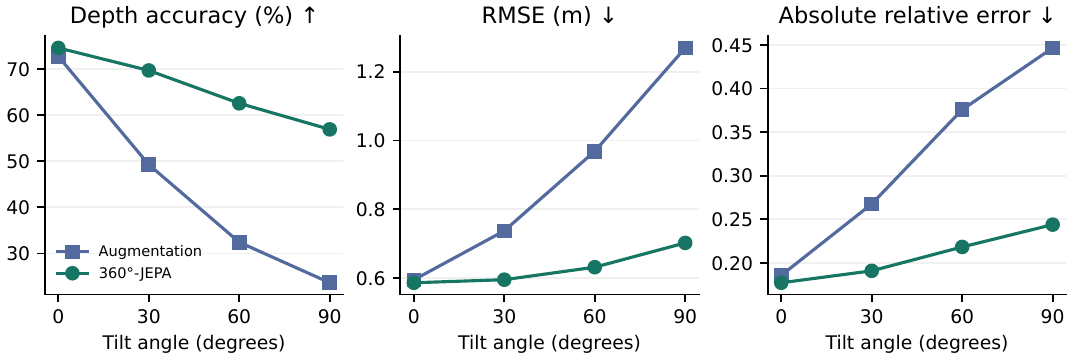}
	\caption{\textbf{Metric depth stability across camera tilt angles.} Predictions are queried along identical valid world rays across $373$ Area~5 panoramas and averaged over three adaptation seeds at $0^\circ, 30^\circ, 60^\circ, 90^\circ$ for threshold accuracy ($\delta_1$), RMSE (m), and AbsRel.}\Description{Three aligned plots show depth accuracy falling and two errors rising with tilt for both models. The two curves separate most at ninety degrees.}\label{fig:depth}
\end{figure*}

\paragraph{Object categories, tilted depth, and direct encoder equivariance.}
Under $x$-axis tilt, room-layout classes (ceiling, wall, floor) gain $+55.09$ IoU points and the ten remaining object classes gain $+26.55$ points ($95\%$ room-bootstrap interval $[24.26,28.54]$ across $5{,}000$ resamples of the $73$ test rooms). Re-querying metric depth along identical valid rays across tilt angles (Fig.~\ref{fig:depth}), three-seed upright $\delta_1$ differs by $1.84$ points, whereas at $60^\circ$ and $90^\circ$ cross-rotation improves $\delta_1$ by $+30.15$ and $+33.29$ points while curbing growth in metric RMSE and AbsRel.

To verify that the frozen encoder $f_\theta$ itself—after discarding the predictor—learns rotation-aligned features rather than a constant field, Table~\ref{tab:latL-main} compares rotated tokens against transported upright tokens across $48$ held-out panoramas across student latitude bands and subtracts cosine similarity to tokens on the opposite meridian (companion ViT-B results appear in Table~\ref{tab:lat} in Appendix~\ref{sec:further-studies}). In the severely distorted polar band ($60^\circ$--$90^\circ$ latitude), same-frame and shared-rotation SSL leave token cosine depressed ($0.682$--$0.706$ on V-JEPA~2.1-L; $0.704$--$0.732$ on DINOv3-L), whereas cross-frame \textbf{360°-JEPA} lifts polar token cosine to $0.926$ on V-JEPA~2.1-L and $0.827$ / $0.882$ on DINOv3-L (\textbf{P} / \textbf{C}) while simultaneously widening the opposite-meridian discrimination margin ($0.302\to0.423$ and $0.392$).

\begin{table}[t]\centering\footnotesize\setlength{\tabcolsep}{2.8pt}
\caption{\textbf{Predictor-free frozen ViT-L token cosine agreement by student latitude ($48$ held-out panoramas, bounded $[0^\circ,90^\circ]$ rotations).} \emph{Margin} subtracts opposite-meridian cosine across the panorama.}\label{tab:latL-main}
\begin{tabular*}{\columnwidth}{@{\extracolsep{\fill}}lrrrr}\toprule
Frozen SSL encoder & $0$--$30^\circ$ & $30$--$60^\circ$ & $60$--$90^\circ$ & Margin\\\midrule
V-JEPA 2.1-L (unadapted) & 0.729 & 0.726 & 0.657 & 0.184\\
\quad + Upright same-frame JEPA & 0.782 & 0.775 & 0.682 & 0.218\\
\quad + Shared-rotation JEPA & 0.797 & 0.787 & 0.706 & 0.217\\
\quad + Cross-rotation iBOT (\textbf{P}) & 0.866 & 0.848 & 0.768 & \textbf{0.402}\\
\quad + \textbf{360°-JEPA-C (ours)} & \textbf{0.956} & \textbf{0.952} & \textbf{0.926} & 0.264\\\midrule
DINOv3-L (unadapted) & 0.761 & 0.738 & 0.608 & 0.302\\
\quad + Same-frame P & 0.832 & 0.801 & 0.704 & 0.370\\
\quad + \textbf{360°-JEPA-P (ours)} & 0.896 & 0.884 & 0.827 & \textbf{0.423}\\
\quad + Same-frame C & 0.866 & 0.843 & 0.732 & 0.321\\
\quad + \textbf{360°-JEPA-C (ours)} & \textbf{0.927} & \textbf{0.921} & \textbf{0.882} & 0.392\\\bottomrule
\end{tabular*}\end{table}

\begin{figure*}[t]
	\centering\includegraphics[width=.98\textwidth]{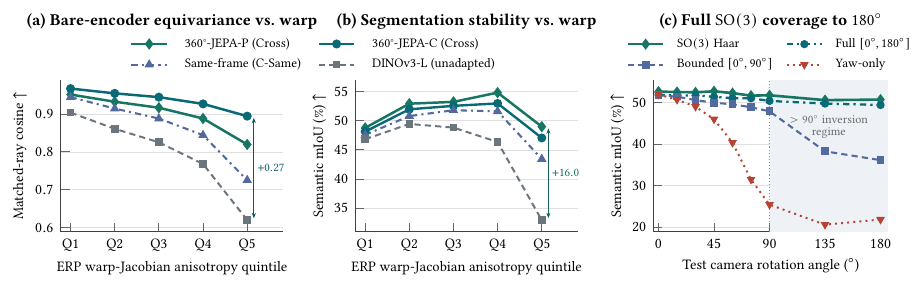}
	\caption{\textbf{Resilience to ERP warp-Jacobian anisotropy and full $\mathrm{SO}(3)$ orientation coverage on DINOv3-L.} \emph{(a--b)} Across $758{,}358$ matched Area~5 rays stratified into five equal-count quintiles ($Q_1$--$Q_5$) by local chart shape distortion $\kappa_{\mathrm{shape}}=\log(\sigma_1/\sigma_2)$, cross-frame latent prediction preserves bare-encoder feature agreement and eliminates the severe $Q_5$ polar collapse seen in unadapted and same-frame encoders. \emph{(c)} Expanding training rotations from yaw-only or bounded $[0^\circ,90^\circ]$ tilts to $[0^\circ,180^\circ]$ or uniform $\mathrm{SO}(3)$ Haar sampling maintains flat segmentation accuracy all the way through $180^\circ$ camera inversion.}
	\Description{Three line plots: bare-encoder matched-ray cosine across five warp-Jacobian anisotropy quintiles, semantic mIoU across the same five quintiles showing a 16-point gain in Q5, and semantic mIoU from 0 to 180 degrees camera rotation comparing yaw-only, bounded 90-degree, 180-degree, and SO(3) Haar training distributions.}\label{fig:jacobian-so3}
\end{figure*}

Stratifying $758{,}358$ matched test rays across Area~5 ($151{,}672$ rays per bin, excluding a $5^\circ$ polar cap) into five equal-count quintiles by ERP warp-Jacobian shape anisotropy $\kappa_{\mathrm{shape}}=\log(\sigma_1/\sigma_2)$ (Eq.~\ref{eq:jacobian-distortion}) further isolates bare-encoder resilience to severe chart deformation (Fig.~\ref{fig:jacobian-so3}a--b; Table~\ref{tab:jacobian-quintiles}). Between the lowest ($Q_1$) and highest ($Q_5$) distortion quintiles, unadapted DINOv3-L collapses in both feature cosine ($0.904\to0.621$) and segmentation accuracy ($46.82\to32.94$ mIoU; depth AbsRel degrades from $0.269$ to $0.395$), and same-frame adaptation still drops sharply in $Q_5$ ($0.945\to0.726$ cosine and $47.57\to43.43$ mIoU for C-Same; $0.927\to0.672$ cosine for P-Same). In contrast, cross-frame \textbf{360°-JEPA-C} maintains $0.967\to0.894$ cosine ($+0.274$ over unadapted DINOv3-L in $Q_5$), $47.05$ mIoU, and $0.186$ depth AbsRel, while \textbf{360°-JEPA-P} holds $48.77\to48.98$ mIoU ($+16.04$ points over initialization in $Q_5$), eliminating accuracy loss under extreme polar stretching. Transferring a frozen Stanford segmentation head zero-shot across $0^\circ, 30^\circ, 60^\circ, 90^\circ$ tilts likewise retains $36.96, 35.79, 34.76, 32.68$ mIoU on $883$ Matterport3D panoramas and $45.24, 44.83, 44.21, 43.18$ on $1{,}776$ Structured3D panoramas.

\subsection{360RepBench Results and Generality}\label{sec:bench-results}
\paragraph{Unified evaluation across 39 checkpoints on 360RepBench.}
Table~\ref{tab:bench-scene} compiles our comprehensive 39-checkpoint \textbf{360RepBench} leaderboard spanning Scene Perception (Tracks~1--4), Longitude-Periodic Instance Understanding (Tracks~8--10), and Geometry-Aware Spherical Diagnostics (Tracks~11--14) across five model families: autoregressive visual encoders (NEPA \citep{nepa}, AIM \citep{aim}, AIMv2 \citep{aimv2}), masked pixel/latent predictive encoders (Web-MAE \citep{webssl}, STELLAR \citep{stellar}, DSeq-JEPA \citep{dseqjepa}, LeVLJEPA \citep{levljepa}), contrastive/self-distilled/multimodal planar foundation models (ResNeXt-101 \citep{resnext}, ALPS \citep{alps}, KoPE \citep{kope}, Pixio \citep{pixio}, SigLIP2 NaFlex \citep{siglip2}, Web-DINO \citep{webssl}, PE-Spatial \citep{pespatial}, SAM~3.1 \citep{sam3}, C-RADIOv4 \citep{cradiov4}), spherical SSL and 3D/panoramic geometry specialists (EquiSSL \citep{equissl}, Depth Anything~3 \citep{da3}, VGGT-$\Omega$ \citep{vggtomega}, OOOPS \citep{ooops}, PanoSAMic \citep{panosamic}, PaGeR six-face encoders \citep{pager}, PanDA-L \citep{panda360}, PanoVGGT \citep{panovggt}, DAP \citep{dap}), and our one-pass \textbf{360°-JEPA} adaptations applied across three pretrained host backbones (V-JEPA~2.1-L \citep{vjepa}, DINOv3-L \citep{dinov3}, and task-distilled panoramic hosts MTPano-140k and MTPano-408k \citep{mtpano}).

\begin{table*}[tp]\centering\footnotesize\setlength{\tabcolsep}{5pt}
\caption{\textbf{360RepBench flagship leaderboard across 39 frozen checkpoints on Scene Perception (Tracks~1--4), Longitude-Periodic Instance Understanding (Tracks~8--10), and Spherical Diagnostics (Tracks~11--14).} Each row evaluates a single frozen checkpoint under identical splits, readouts, and selection rules (threshold-level AP50/AP75 and 6-metric surface-normal breakdowns in Appendix~\ref{app:benchmark-results}). In the bottom block, \textbf{360°-JEPA} adapts each host backbone in a single unlabeled pass over 85k panoramas ($2{,}656$ updates; conservative encoder LR $2\times10^{-6}$ on task-distilled MTPano hosts, Appendix~\ref{sec:mtpano-continuation}). Best scores across general-purpose/adapted ViTs are in \textbf{bold}; single-task 3D/normal specialist peaks (PanoVGGT depth, PaGeR normals, EquiSSL ray match) are~\underline{underlined}.}\label{tab:bench-scene}
\begin{tabular*}{\textwidth}{@{\extracolsep{\fill}}lrrrrr|rrr|rrrr@{}}\toprule
 & \multicolumn{5}{c|}{Scene Perception (Tracks 1--4)} & \multicolumn{3}{c|}{Instance (Tracks 8--10)} & \multicolumn{4}{c}{Spherical Geometry (Tracks 11--14)}\\
Frozen checkpoint & U $\uparrow$ & R $\uparrow$ & $\delta_1$ $\uparrow$ & Norm $\downarrow$ & Scene $\uparrow$ & Box $\uparrow$ & Mask $\uparrow$ & Pose $\uparrow$ & Polar $\uparrow$ & Match $\downarrow$ & Head $\downarrow$ & R@1 $\uparrow$\\\midrule
\multicolumn{13}{l}{\emph{Autoregressive and next-token visual foundation models}}\\
NEPA-L & 7.01 & 6.04 & 37.13 & 73.95 & 62.20 & 1.07 & 0.91 & 63.77 & 4.81 & 55.33 & 2.89 & 8.88\\
AIM-600M & 29.49 & 18.42 & 47.98 & 34.58 & 71.31 & 7.41 & 5.47 & 67.00 & 7.31 & 77.54 & 57.36 & 12.26\\
AIMv2-L & 31.20 & 18.42 & 49.83 & 39.60 & 82.84 & 2.66 & 2.07 & 69.23 & 4.97 & 81.60 & 14.30 & 2.85\\\midrule
\multicolumn{13}{l}{\emph{Masked pixel and latent predictive planar SSL encoders}}\\
Web-MAE & 32.13 & 19.58 & 54.95 & 32.76 & 81.77 & 10.43 & 8.17 & 67.99 & 5.36 & 52.40 & \textbf{1.34} & 13.89\\
STELLAR-L & 30.17 & 18.38 & 57.13 & 34.24 & 82.04 & 9.72 & 7.39 & 72.95 & 5.80 & 63.48 & 1.38 & 9.35\\
DSeq-JEPA-B & 30.98 & 18.86 & 50.40 & 34.02 & 83.65 & 9.07 & 7.32 & 69.73 & 7.12 & 72.59 & 8.48 & 10.09\\
LeVLJEPA-B & 34.88 & 22.43 & 54.68 & 34.72 & 82.84 & 9.57 & 7.33 & 74.94 & 6.17 & 49.36 & 1.55 & 12.60\\\midrule
\multicolumn{13}{l}{\emph{Contrastive, self-distilled, and multimodal planar foundation encoders}}\\
ResNeXt-101 ($64\times4$d) & 24.81 & 17.16 & 46.85 & 49.06 & 83.11 & 6.55 & 4.32 & 71.96 & 7.03 & 45.38 & 3.53 & 15.92\\
ALPS-B & 37.87 & 24.29 & 44.79 & 34.00 & 85.52 & 9.04 & 6.88 & 70.97 & 6.19 & 69.80 & 1.96 & 5.49\\
KoPE-L & 39.71 & 26.57 & 60.58 & 33.68 & 86.86 & 9.82 & 7.73 & 72.46 & 8.17 & 44.96 & 1.42 & 9.15\\
Pixio-B & 40.42 & 23.76 & 65.72 & 29.93 & 84.18 & 11.07 & 8.56 & 75.43 & 3.77 & 82.87 & 11.05 & 1.56\\
Pixio-L & 44.30 & 28.45 & 77.51 & 29.36 & 84.45 & 12.50 & 10.05 & 75.93 & 3.79 & 78.52 & 9.54 & 0.41\\
SigLIP2 NaFlex & 40.39 & 30.62 & 59.61 & 34.33 & 85.25 & 16.82 & 12.94 & 74.94 & 7.80 & 70.25 & 4.46 & 24.59\\
Web-DINO & 44.44 & 31.32 & 65.97 & 28.70 & 86.60 & 11.28 & 8.35 & 74.69 & 5.74 & 64.42 & 2.60 & 8.06\\
PE-Spatial-L & 44.61 & 35.24 & 52.84 & 38.43 & 81.23 & 14.27 & 10.99 & 72.46 & 8.77 & 30.12 & 1.82 & 36.04\\
SAM 3.1 & 48.98 & 38.74 & 66.91 & 33.82 & 85.79 & 17.55 & 12.99 & 78.16 & 10.28 & 56.16 & 1.77 & 11.65\\
C-RADIOv4-SO400M & 51.54 & 44.75 & 74.65 & 28.75 & 87.13 & \textbf{21.09} & \textbf{16.47} & 76.18 & 17.55 & 33.35 & 1.96 & 32.45\\\midrule
\multicolumn{13}{l}{\emph{Spherical SSL and 3D / panoramic geometry specialists}}\\
EquiSSL (icosahedral SSL) & 7.70 & 7.34 & 34.60 & 70.68 & 43.70 & 0.11 & 0.08 & 52.61 & 5.85 & \underline{7.97} & 54.85 & 15.45\\
Depth Anything 3 Base & 30.41 & 17.47 & 64.96 & 28.38 & 72.39 & 14.21 & 10.88 & 73.70 & 2.04 & 84.78 & 78.52 & 3.73\\
Depth Anything 3 Large 1.1 & 31.75 & 17.55 & 44.48 & 27.79 & 78.55 & 15.08 & 12.10 & 72.21 & 2.46 & 84.25 & 88.31 & 3.32\\
VGGT-$\Omega$ 416 & 46.07 & 32.74 & 68.71 & 29.35 & 85.25 & 17.70 & 13.76 & 74.94 & 5.29 & 47.38 & 2.34 & 5.08\\
OOOPS & 33.05 & 21.62 & 53.84 & 34.19 & 83.38 & 10.31 & 7.86 & 76.43 & 4.48 & 70.57 & 3.11 & 6.44\\
PanoSAMic & 44.39 & 26.94 & 42.31 & 39.15 & 83.65 & 12.06 & 9.71 & 74.44 & 5.04 & 76.61 & 8.55 & 2.98\\
PaGeR (6-face panoramic) & 27.16 & 18.12 & 13.63 & 23.91 & 66.49 & 16.58 & 12.79 & 75.43 & 4.18 & 83.98 & 84.94 & 1.56\\
PaGeR depth & 27.73 & 19.25 & 34.16 & 24.88 & 56.57 & 16.72 & 12.72 & 75.68 & 6.63 & 84.20 & 87.60 & 1.15\\
PaGeR normals & 26.20 & 17.37 & 3.25 & \underline{23.70} & 64.88 & 15.74 & 12.12 & 70.47 & 7.14 & 85.52 & 88.78 & 3.05\\
PanDA-L & 46.80 & 35.43 & 83.86 & 27.88 & 84.18 & 15.95 & 12.25 & 76.43 & 5.76 & 68.51 & 12.54 & 3.79\\
PanoVGGT & 40.38 & 25.95 & \underline{87.11} & 25.07 & 84.72 & 15.41 & 12.09 & 77.92 & 2.99 & 77.65 & 80.12 & 2.10\\
DAP & 46.14 & 32.51 & 76.71 & 27.39 & 83.91 & 18.61 & 14.94 & 78.41 & 2.63 & 73.48 & 3.95 & 4.95\\\midrule
\multicolumn{13}{l}{\emph{Pretrained host backbones and one-pass unlabeled \textbf{360°-JEPA} adaptation (ours, paired before $\to$ after)}}\\
V-JEPA 2.1-L (host) & 43.26 & 28.88 & 69.99 & 28.44 & 86.33 & 15.90 & 12.89 & 76.18 & 3.66 & 64.07 & 2.05 & 4.40\\
\quad + Shared-rotation JEPA ($R_T\!=\!R_S$) & 44.08 & 33.63 & 70.85 & 25.65 & 85.52 & 15.15 & 11.95 & 78.16 & 5.95 & 58.12 & 5.56 & 2.10\\
\quad + \textbf{360°-JEPA-C (ours)} & 47.85 & 46.13 & 76.82 & 28.99 & \textbf{88.20} & 16.02 & 12.51 & 77.42 & 38.65 & \textbf{19.47} & 1.41 & 41.46\\\cmidrule(lr){1-13}
DINOv3-L (host) & 51.00 & 46.08 & 67.25 & 28.66 & 84.99 & 17.31 & 13.61 & 77.42 & 19.72 & 43.06 & 4.32 & 35.77\\
\quad + \textbf{360°-JEPA-P (ours)} & 52.12 & 50.95 & 75.86 & 27.73 & 86.33 & 17.01 & 13.50 & 76.92 & \textbf{46.78} & 29.76 & 2.93 & 44.44\\
\quad + \textbf{360°-JEPA-C (ours)} & 51.80 & 50.07 & 78.09 & 26.83 & 85.79 & 17.29 & 13.71 & 75.19 & 45.36 & 26.99 & 3.17 & \textbf{45.87}\\\cmidrule(lr){1-13}
MTPano-140k (task-distilled host) & 52.68 & 46.05 & 80.29 & 25.00 & 87.13 & 19.10 & 15.23 & \textbf{79.40} & 15.00 & 42.01 & 3.38 & 26.56\\
\quad + \textbf{360°-JEPA-C (ours)} & \textbf{53.19} & \textbf{51.82} & \textbf{84.09} & 24.76 & 86.86 & 18.80 & 15.20 & 79.16 & 40.51 & 28.57 & 3.34 & 40.18\\
MTPano-408k (task-distilled host) & 52.86 & 44.83 & 80.64 & 25.32 & 86.33 & 19.31 & 15.37 & 78.41 & 13.25 & 46.10 & 2.89 & 22.36\\
\quad + \textbf{360°-JEPA-C (ours)} & 53.08 & 50.92 & 81.05 & \textbf{24.61} & 85.79 & 18.93 & 15.65 & 78.66 & 39.34 & 29.34 & 2.92 & 38.89\\\bottomrule
\end{tabular*}\end{table*}

Viewing all 12 perception, instance, and spherical tracks side by side exposes sharp structural trade-offs across existing visual paradigms. Planar foundation encoders (such as C-RADIOv4-SO400M, which leads periodic Box and Mask AP at $21.09 / 16.47$, and DINOv3-L) transfer well upright yet suffer severe polar collapse ($17.55$ and $19.72$ polar mIoU). Conversely, narrow 3D and panoramic geometry specialists excel on their single target modality—such as PanoVGGT on linear depth ($87.11\%$) or six-face PaGeR normals on surface orientation ($23.70^\circ$)—while collapsing on semantic segmentation ($17.37$--$25.95$ rotated mIoU) and spherical correspondence ($77.65^\circ$--$85.52^\circ$ matching error, $\le3.05\%$ tilted retrieval). Across all three host backbones in the bottom block, one unlabeled pass of \textbf{360°-JEPA} consistently unlocks omnidirectional equivariance while strengthening dense 3D perception:
\begin{itemize}
\item \textbf{Annotation-free planar hosts (V-JEPA~2.1-L and DINOv3-L):} Without any task pseudo-labels, adapting DINOv3-L with \textbf{360°-JEPA-P} and \textbf{360°-JEPA-C} achieves the strongest overall spherical equivariance in the benchmark—reaching $46.78$ polar mIoU ($+27.06$ over DINOv3-L and $>3\times$ unadapted task-distilled hosts) and $45.87\%$ tilted cross-camera room retrieval—while continuous prediction lowers surface-normal error from $28.66^\circ$ to $26.83^\circ$ across all six normal metrics (Appendix~\ref{app:benchmark-results}) and V-JEPA~2.1-L + \textbf{360°-JEPA-C} reaches $88.20\%$ scene Top-1, $19.47^\circ$ ray matching, and $1.41^\circ$ heading error.
\item \textbf{Task-distilled panoramic hosts (MTPano-140k and MTPano-408k):} Applying one conservative unlabeled pass of \textbf{360°-JEPA-C} ($\mathrm{LR}=2\times10^{-6}$, $2.37$ GPU-hours; Appendix~\ref{sec:mtpano-continuation}) simultaneously heals perspective-teacher orientation bias—recovering $+25.51$ and $+26.09$ polar mIoU points, $+5.77$ and $+6.09$ rotated mIoU, and $+13.62\%$ and $+16.53\%$ tilted retrieval—\emph{and} regularizes perspective-stitching inconsistencies on canonical upright geometry, achieving the highest upright mIoU ($53.19$), rotated mIoU ($51.82$), general-purpose ViT depth $\delta_1$ ($84.09\%$, RMSE $0.2617\,\mathrm{m}$), and ViT surface-normal accuracy ($24.61^\circ$) alongside improved periodic Mask AP ($15.37\to15.65$) and pose PCK ($78.41\to78.66$) on MTPano-408k.
\end{itemize}

\paragraph{Image restoration as a dense information-bottleneck probe.}
To test how much fine spatial and radiometric detail survives inside frozen $16\times32$ (stride-16) token grids without high-frequency pixel bypasses, Tracks~5--7 fit a \emph{feature-only} coordinate decoder on \textbf{PanoEnhance-10K} (Table~\ref{tab:bench-restoration}). Because stride-16 patchification discards sub-patch detail, feature-only reconstructions naturally fall below high-SNR noisy inputs on camera noise ($21.63$ vs.\ $29.62\,\mathrm{dB}$), making the protocol a strict diagnostic of latent detail retention rather than a standalone denoiser. Across all three degradations, annotation-free \textbf{360°-JEPA-C} and \textbf{360°-JEPA-P} adapted from DINOv3-L achieve the highest WS-PSNR ($21.32$, $20.18$, and $21.63\,\mathrm{dB}$), while \textbf{360°-JEPA-C} continuation on MTPano-408k improves dehazing and denoising WS-PSNR ($19.99\to20.15$ and $21.50\to21.54\,\mathrm{dB}$) and attains the highest denoising WS-SSIM ($0.6714$). Enabling standard RGB pixel skip connections raises PSNR to $32.40 / 24.63 / 33.48\,\mathrm{dB}$ on rain, fog, and noise (Appendix~\ref{sec:panoenhance}).

\begin{table*}[t]\centering\footnotesize\setlength{\tabcolsep}{5pt}
\caption{\textbf{Feature-only image restoration leaderboard on PanoEnhance-10K (Tracks~5--7, $1{,}000$ test panoramas per track, without RGB skip connections).} Columns report solid-angle-weighted WS-PSNR (dB) and luminance WS-SSIM isolating low-level structure retained in frozen $16\times32$ latent grids (unweighted PSNR/SSIM and RGB-assisted residual readouts in Tables~\ref{tab:panoenhance-features} and~\ref{tab:panoenhance-rgb}). Best frozen-encoder scores are in \textbf{bold}.}\label{tab:bench-restoration}
\begin{tabular}{lrr|rr|rr}\toprule
 & \multicolumn{2}{c|}{Track 5: Deraining} & \multicolumn{2}{c|}{Track 6: Dehazing} & \multicolumn{2}{c}{Track 7: Denoising}\\
Frozen encoder & WS-PSNR $\uparrow$ & WS-SSIM $\uparrow$ & WS-PSNR $\uparrow$ & WS-SSIM $\uparrow$ & WS-PSNR $\uparrow$ & WS-SSIM $\uparrow$\\\midrule
Degraded input (pixel reference) & 20.97 & 0.8079 & 11.12 & 0.7027 & 29.62 & 0.8243\\\midrule
EquiSSL (icosahedral SSL) & 18.81 & 0.6363 & 14.98 & 0.6026 & 19.66 & 0.6472\\\cmidrule(lr){1-7}
DINOv3-L (host) & 20.97 & 0.6628 & 19.98 & 0.6530 & 21.21 & 0.6668\\
\quad + \textbf{360°-JEPA-P (ours)} & 21.27 & 0.6651 & 20.12 & 0.6553 & \textbf{21.63} & 0.6705\\
\quad + \textbf{360°-JEPA-C (ours)} & \textbf{21.32} & 0.6656 & \textbf{20.18} & \textbf{0.6558} & \textbf{21.63} & 0.6704\\\cmidrule(lr){1-7}
MTPano-140k (task-distilled host) & 21.22 & 0.6648 & 20.06 & 0.6536 & 21.55 & 0.6704\\
\quad + \textbf{360°-JEPA-C (ours)} & 21.11 & 0.6653 & 20.06 & 0.6541 & 21.48 & 0.6709\\
MTPano-408k (task-distilled host) & 21.28 & \textbf{0.6669} & 19.99 & 0.6534 & 21.50 & 0.6708\\
\quad + \textbf{360°-JEPA-C (ours)} & 21.14 & 0.6660 & 20.15 & 0.6553 & 21.54 & \textbf{0.6714}\\\bottomrule
\end{tabular}\end{table*}

\begin{figure*}[tp]
\centering\includegraphics[width=\textwidth]{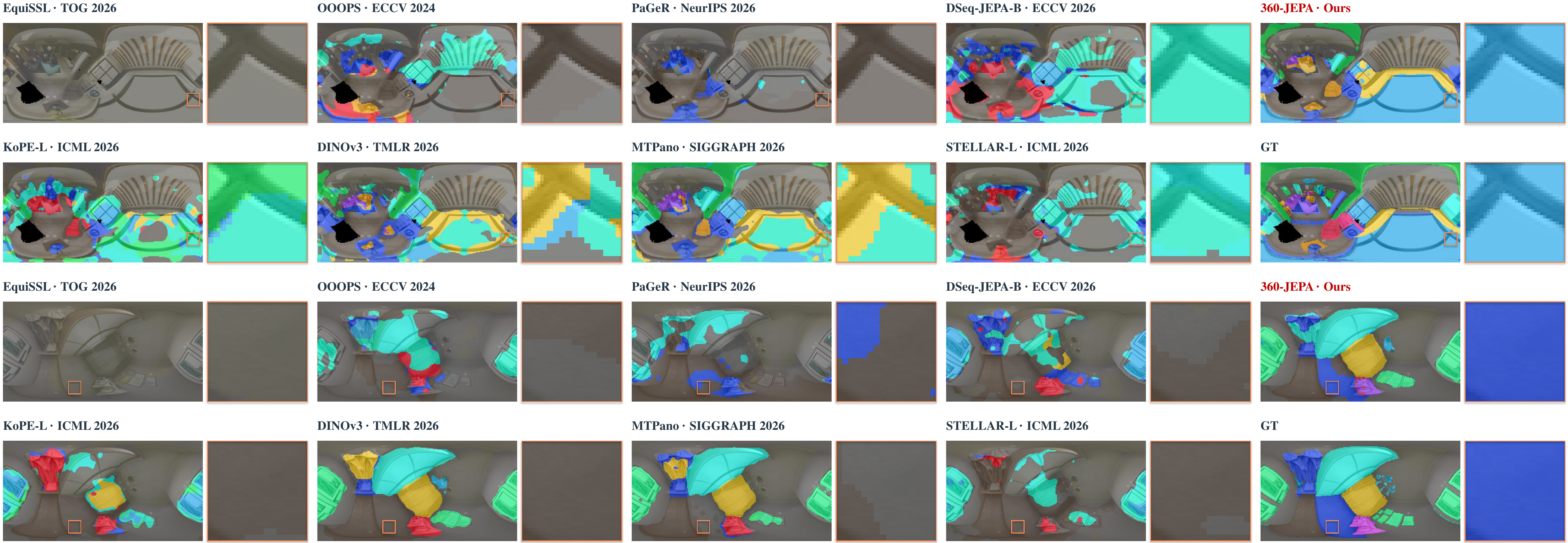}
\caption{\textbf{Panoramic semantic segmentation under camera tilt.} Qualitative comparison across visual encoders under non-upright orientations. Enlarged regions highlight semantic consistency under severe polar projection distortions.}\Description{Two tilted panoramas with aligned prediction and ground-truth crops across ten encoders.}\label{fig:semantic-comparison}
\end{figure*}

\begin{figure*}[tp]
\centering\includegraphics[width=\textwidth]{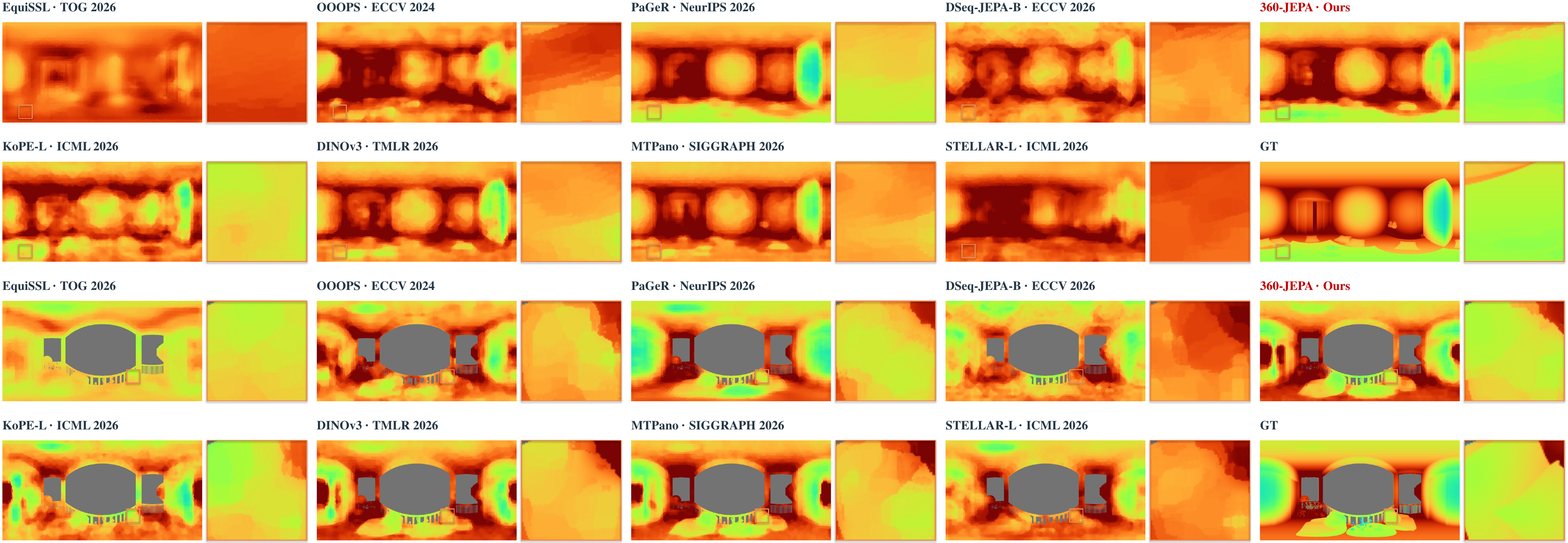}
\caption{\textbf{Panoramic depth estimation.} Qualitative comparison of panoramic depth predictions across different visual encoders. Enlarged regions highlight local depth variations and geometric structures.}\Description{Two indoor panoramas, each with model predictions and a reference. Boxed regions are enlarged beside the maps.}\label{fig:dense-depth}
\end{figure*}

\begin{figure*}[tp]
\centering\includegraphics[width=\textwidth]{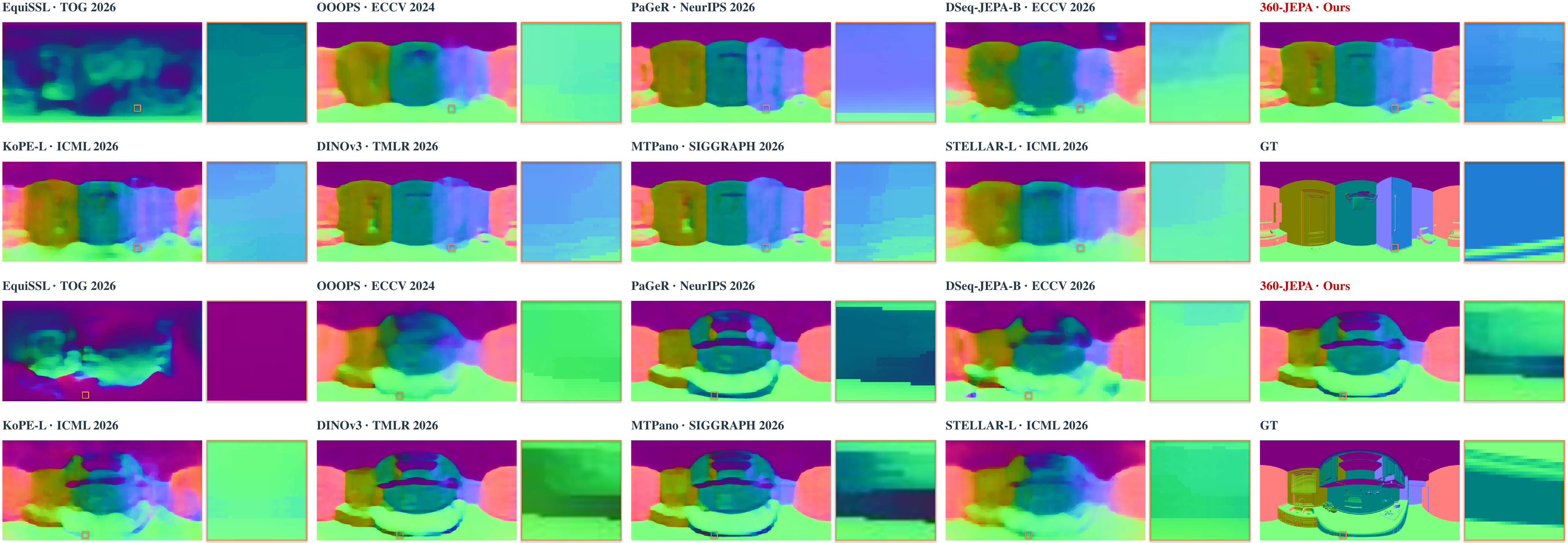}
\caption{\textbf{Panoramic surface-normal estimation.} Qualitative comparison of surface-normal predictions across different visual encoders. Enlarged regions highlight fine-grained surface orientations and geometric boundaries.}\Description{Two indoor panoramas, each with model predictions and a reference. Boxed regions are enlarged beside the maps.}\label{fig:dense-normal}
\end{figure*}

\begin{figure*}[tp]
\centering\includegraphics[width=\textwidth]{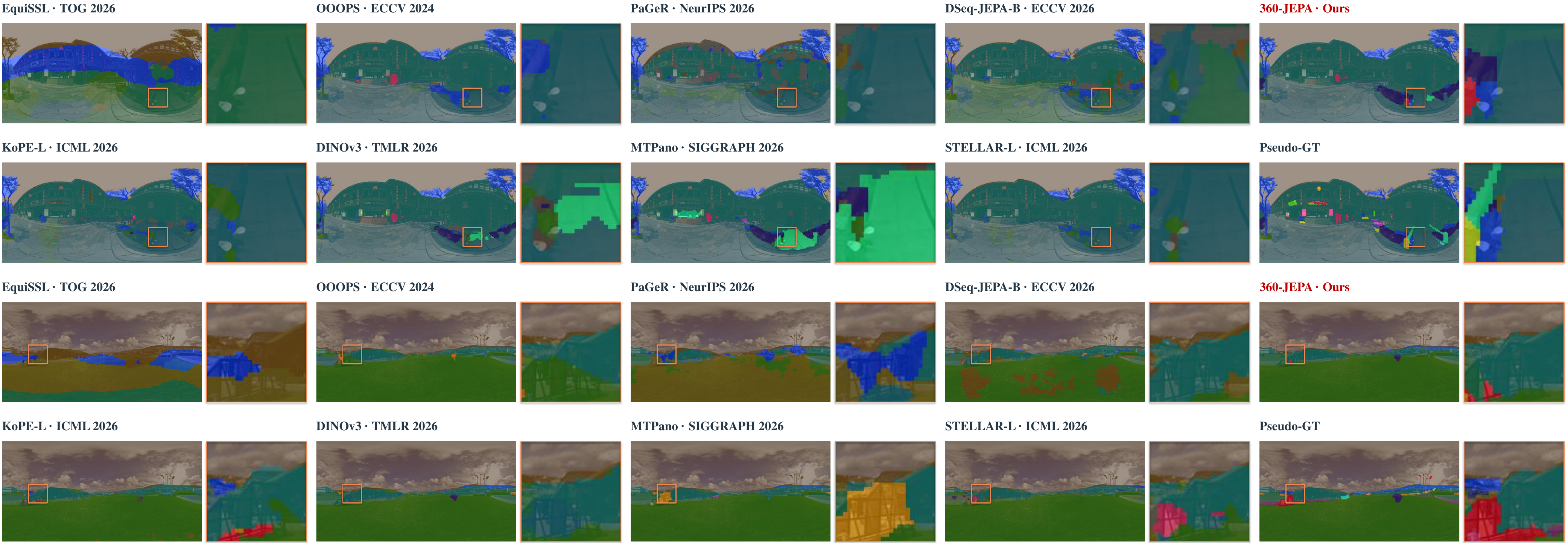}
\caption{\textbf{Panoramic semantic segmentation.} Qualitative comparison of panoramic semantic predictions across different visual encoders. Enlarged regions highlight local semantic consistency and object boundaries.}\Description{Two indoor panoramas comparing semantic segmentation predictions and enlarged detail crops across ten frozen visual encoders and ground truth.}\label{fig:dense-semantic}
\end{figure*}

\begin{figure*}[tp]
\centering\includegraphics[width=\textwidth]{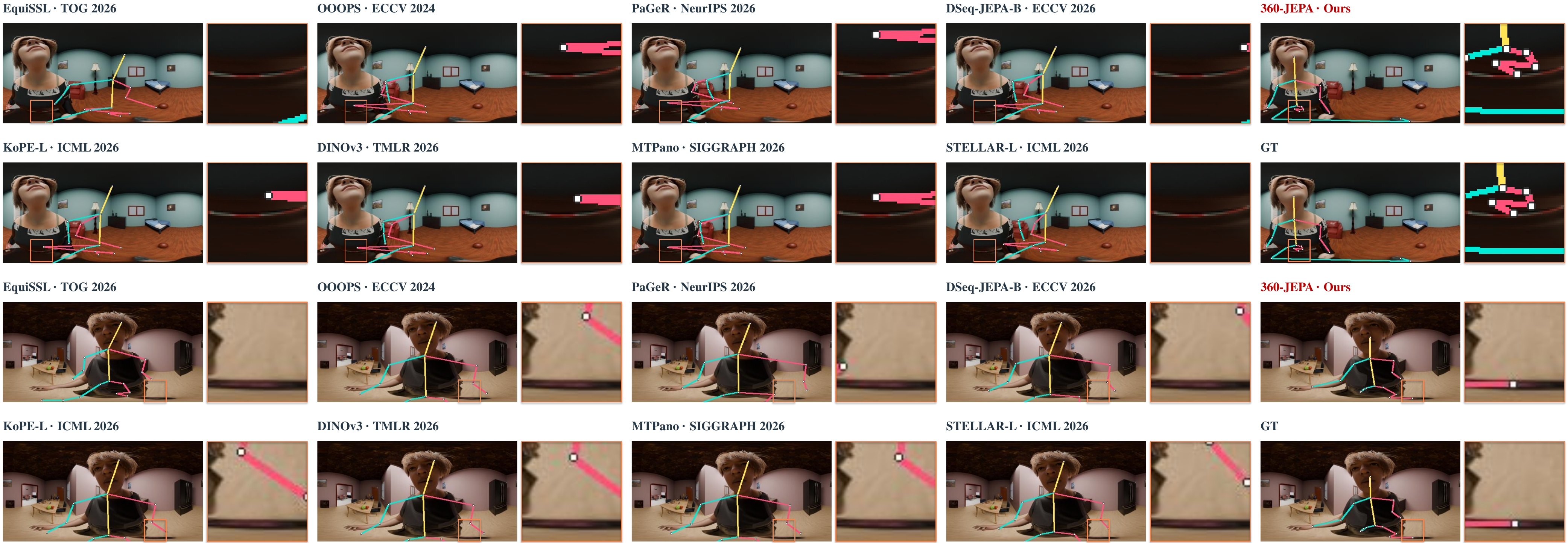}
\caption{\textbf{Panoramic human pose estimation.} Qualitative comparison of human pose predictions from frozen visual representations using ground-truth person boxes. Enlarged regions highlight local keypoint localization.}\Description{Model predictions and the reference skeleton for each panorama, with matched zooms.}\label{fig:pose-comparison}
\par\medskip
\includegraphics[width=\textwidth]{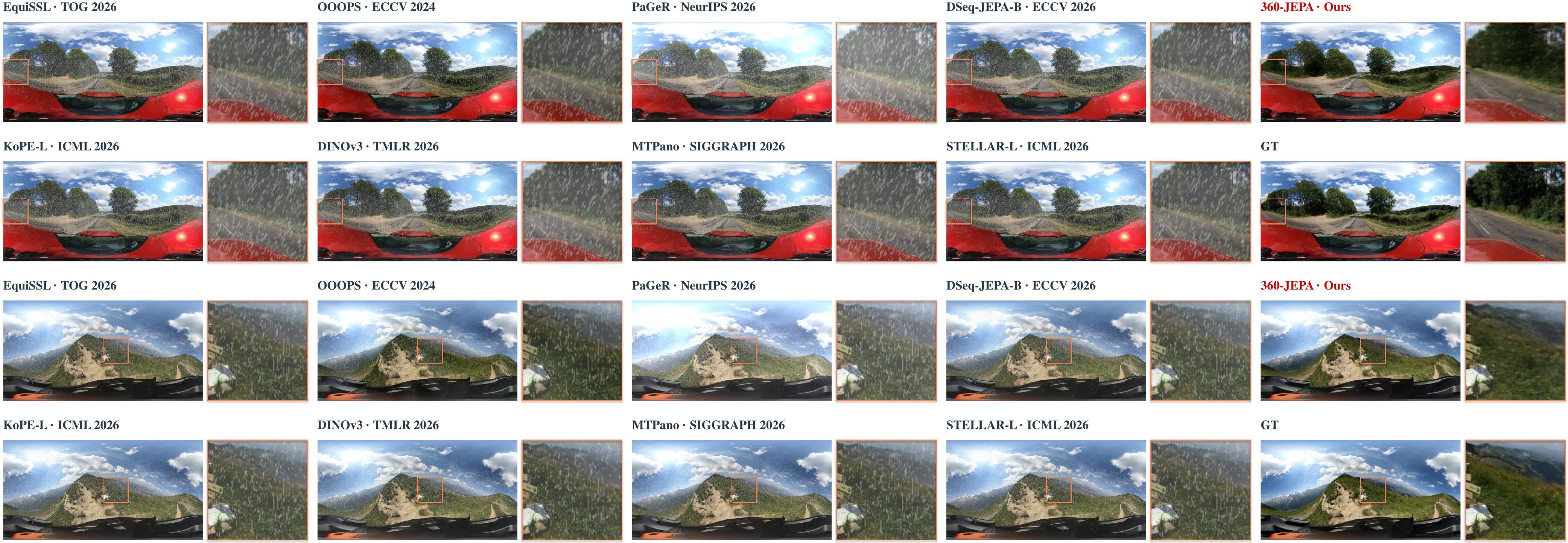}
\caption{\textbf{Panoramic image deraining on PanoEnhance-10K.} Qualitative comparison across visual encoders using RGB-assisted readouts. Enlarged regions highlight rain-streak removal and local detail preservation (dehazing and denoising comparisons appear in Figs.~\ref{fig:restore-fog}--\ref{fig:restore-noise}).}\Description{Two scenes with a panorama and a matched detail crop for each output and reference.}\label{fig:restore-rain}
\end{figure*}

\begin{figure*}[tp]
\centering\includegraphics[width=\textwidth]{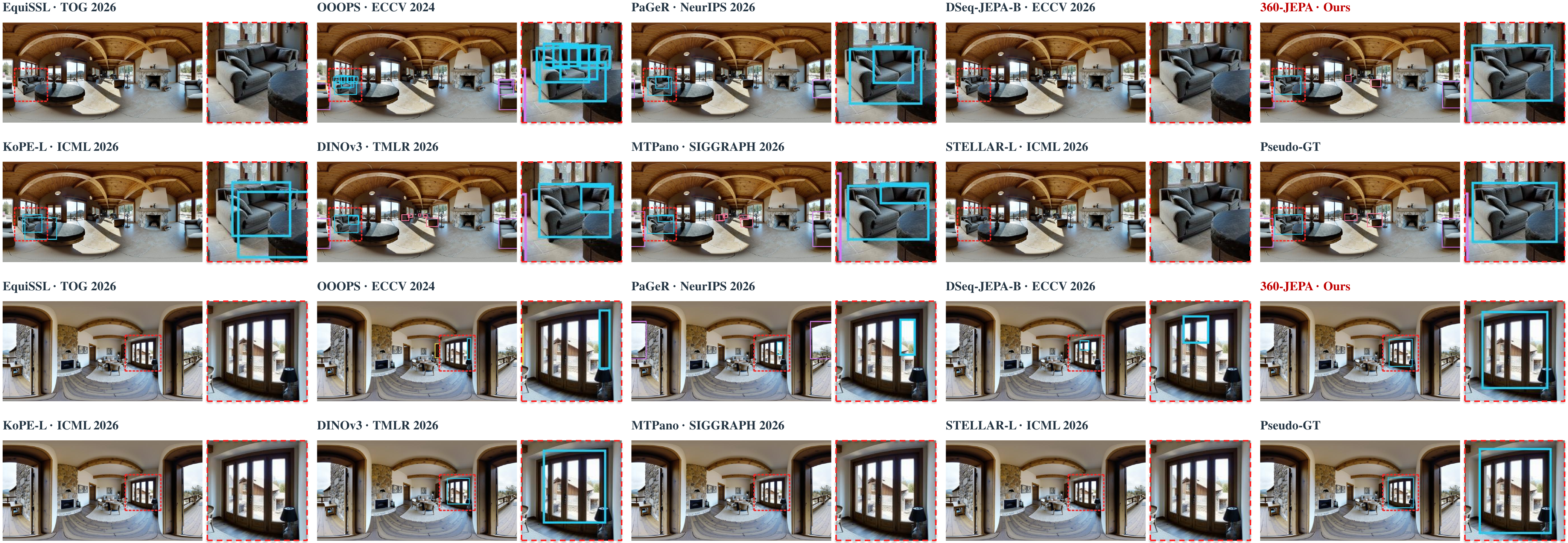}
\caption{\textbf{Panoramic object detection on Stanford2D3D.} Qualitative comparison across frozen visual encoders using the longitude-periodic ViTDet readout against periodic mask-derived reference boxes (Pseudo-GT). Enlarged regions highlight bounding-box localization across furniture clutter and ERP boundaries.}\Description{Two indoor panoramas comparing object detection bounding boxes and enlarged crops across ten visual encoders and periodic ground truth.}\label{fig:object-detection}
\par\medskip
\includegraphics[width=\textwidth]{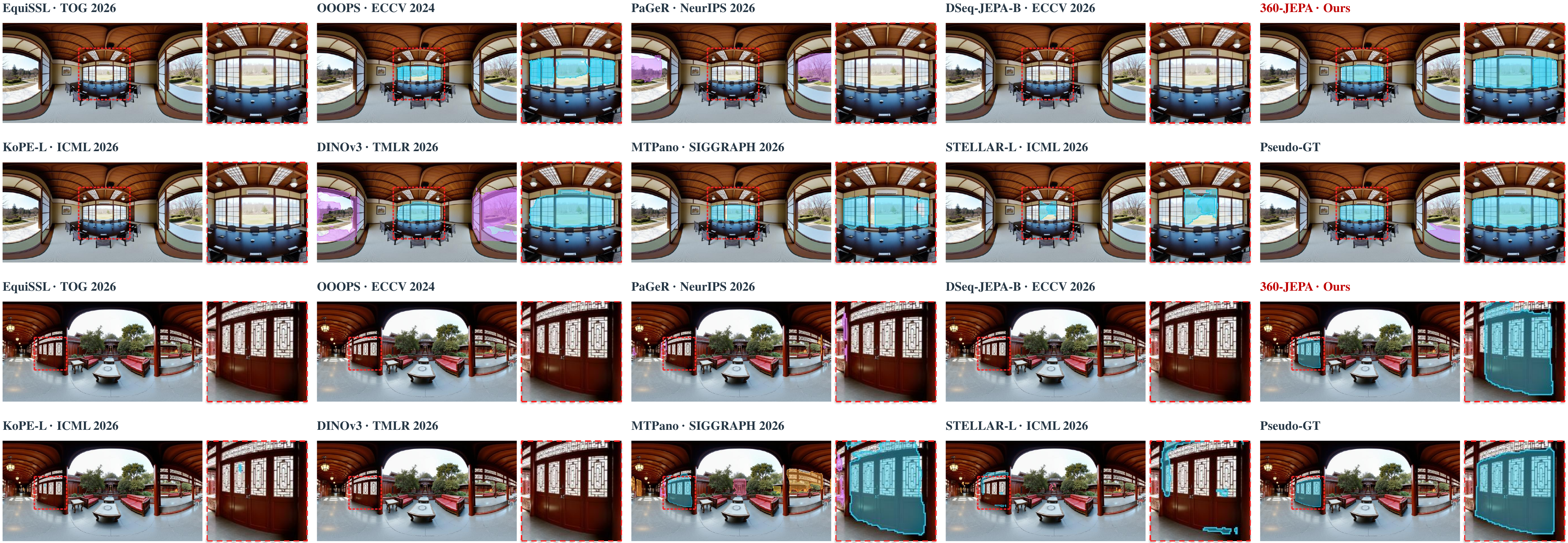}
\caption{\textbf{Panoramic instance segmentation on Stanford2D3D.} Qualitative comparison across frozen visual encoders using the longitude-periodic Mask R-CNN readout. Enlarged regions highlight instance mask delineation and boundary fidelity across wide-angle indoor scenes.}\Description{Two indoor panoramas comparing instance segmentation masks and enlarged crops across ten visual encoders and periodic ground truth.}\label{fig:instance-segmentation}
\end{figure*}

Qualitative comparisons across ten representative encoders (evaluating pure annotation-free \textbf{360°-JEPA} adapted directly from DINOv3-L) highlight these geometric and perceptual behaviors. Figure~\ref{fig:semantic-comparison} demonstrates semantic stability under severe non-upright camera tilt, while Figs.~\ref{fig:dense-depth}, \ref{fig:dense-normal}, and~\ref{fig:dense-semantic} compare panoramic depth, surface-normal, and upright semantic readouts. Figures~\ref{fig:pose-comparison}, \ref{fig:restore-rain}, \ref{fig:object-detection}, and~\ref{fig:instance-segmentation} illustrate human pose localization, panoramic deraining, and longitude-periodic object detection and instance segmentation (companion dehazing and denoising galleries follow in Figs.~\ref{fig:restore-fog}--\ref{fig:restore-noise} alongside Table~\ref{tab:panoenhance-rgb} in Appendix~\ref{sec:panoenhance}).

\begin{figure*}[tp]
\centering
\includegraphics[width=\textwidth]{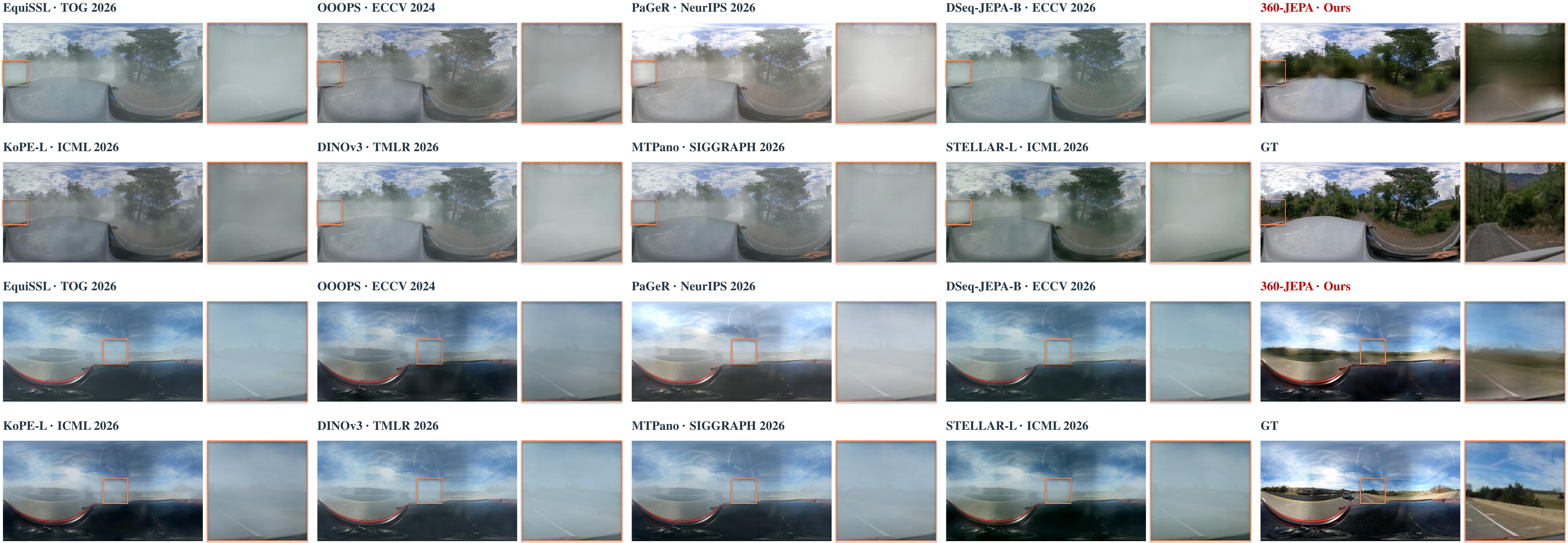}
\caption{\textbf{Panoramic image dehazing on PanoEnhance-10K.} Qualitative comparison across visual encoders using RGB-assisted readouts. Enlarged regions highlight visibility recovery and distant structural detail.}\Description{Two scenes with a panorama and a matched detail crop for each output and reference.}\label{fig:restore-fog}
\par\medskip
\includegraphics[width=\textwidth]{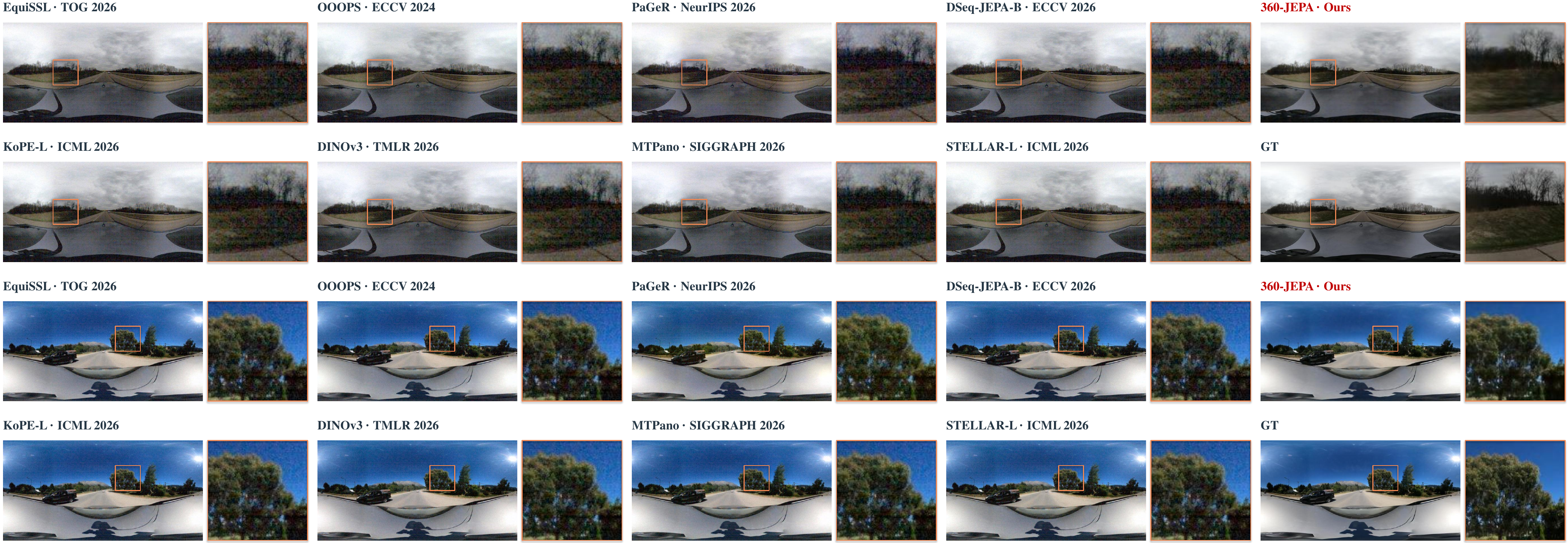}
\caption{\textbf{Panoramic image denoising on PanoEnhance-10K.} Qualitative comparison across visual encoders using RGB-assisted readouts. Enlarged regions highlight noise suppression and texture preservation.}\Description{Two scenes with a panorama and a matched detail crop for each output and reference.}\label{fig:restore-noise}
\end{figure*}

\paragraph{Full $\mathrm{SO}(3)$ orientation coverage.}\label{sec:spherical-main}
Evaluating across the full $0^\circ$--$180^\circ$ rotation spectrum also clarifies the role of training orientation support (Fig.~\ref{fig:jacobian-so3}c; Table~\ref{tab:so3-angles} in Appendix~\ref{sec:further-studies}). When student rotations are restricted to yaw-only ($\theta_z\in[0^\circ,360^\circ]$) or bounded tilts ($\theta\in[0^\circ,90^\circ]$), segmentation holds within the training support ($47.94$ at $90^\circ$ for bounded DINOv3-L vs.\ $25.48$ for yaw-only) but drops under out-of-support $180^\circ$ camera inversion ($36.19$ mIoU; Table~\ref{tab:so3-angles}). Simply widening student rotation sampling to $[0^\circ,180^\circ]$ or uniform $\mathrm{SO}(3)$ Haar eliminates this inversion cliff entirely: on DINOv3-L, uniform $\mathrm{SO}(3)$ Haar cross-rotation achieves $52.68$ upright, $51.80$ at $90^\circ$, $50.76$ at full $180^\circ$ inversion, and $50.96$ Haar-averaged mIoU ($40.77$ for bounded $[0^\circ,90^\circ]$), confirming that ray-aligned latent prediction scales naturally to the entire $\mathrm{SO}(3)$ group.

\subsubsection{Generality Across Visual Encoders}\label{sec:generality}
To test whether cross-frame ray prediction transfers beyond a single pretraining paradigm, we apply the identical one-pass continuous cross-frame recipe ($85\mathrm{k}$ panoramas, $2{,}656$ updates) to sixteen released backbones spanning predictive learning (V-JEPA~2.1 \citep{vjepa}, I-JEPA \citep{ijepa}), self-distillation (DINOv3 \citep{dinov3}, DINOv2 \citep{dinov2}, DINO \citep{dino}, iBOT \citep{ibot}), masked pixel reconstruction (MAE \citep{mae}), 3D geometric and segmentation models (Depth Anything~3 \citep{da3}, VGGT-$\Omega$ \citep{vggtomega}, SAM~3.1 \citep{sam3}), and a convolutional network (ResNeXt-101 \citep{resnext}), respecting each host backbone's native positional and masking interface (interface details and $16\times32$ spatial-adapter controls in Appendix~\ref{app:record}).

\begin{table*}[t]\centering\footnotesize\setlength{\tabcolsep}{0pt}
\caption{\textbf{Cross-architecture generality: paired unadapted (\emph{Orig.}) and adapted (\emph{+360°-JEPA-C}) frozen downstream scores across sixteen pretrained backbones (one pass on 85k, $2{,}656$ updates).} Each pair uses the host backbone's native spatial/positional interface; $\Delta R$ and $\Delta\delta_1$ denote adapted-minus-unadapted gains computed prior to rounding. Positive gains in rotated segmentation ($15/16$) and depth $\delta_1$ ($13/16$) are in \textbf{bold}.}\label{tab:main-generality}
\begin{tabular*}{\textwidth}{@{\extracolsep{\fill}}lrrrrrrrrrrrrrr}\toprule
 & \multicolumn{2}{c}{Upright mIoU} & \multicolumn{3}{c}{Rotated mIoU} & \multicolumn{3}{c}{Depth $\delta_1$ (\%)} & \multicolumn{2}{c}{Scene Top-1} & \multicolumn{2}{c}{PCK@0.05} & \multicolumn{2}{c}{PCK@0.10}\\
\cmidrule(lr){2-3}\cmidrule(lr){4-6}\cmidrule(lr){7-9}\cmidrule(lr){10-11}\cmidrule(lr){12-13}\cmidrule(lr){14-15}
Backbone & Orig. & Adapt. & Orig. & Adapt. & $\Delta R$ & Orig. & Adapt. & $\Delta\delta_1$ & Orig. & Adapt. & Orig. & Adapt. & Orig. & Adapt.\\\midrule
V-JEPA 2.1-B & 39.91 & \textbf{43.59} & 25.12 & 39.14 & \textbf{+14.02} & 65.39 & 71.71 & \textbf{+6.32} & 83.38 & \textbf{85.25} & 44.67 & 43.92 & 76.18 & 75.93\\
V-JEPA 2.1-L & 43.26 & \textbf{47.85} & 28.88 & 46.13 & \textbf{+17.25} & 69.99 & 76.82 & \textbf{+6.83} & 86.33 & \textbf{88.20} & 48.64 & 47.64 & 76.18 & \textbf{77.42}\\
DINOv3-B & 48.06 & \textbf{48.77} & 38.85 & 46.60 & \textbf{+7.76} & 63.96 & 74.05 & \textbf{+10.09} & 83.91 & \textbf{85.25} & 46.90 & 45.41 & 76.18 & 75.19\\
DINOv3-L & 51.00 & \textbf{51.80} & 46.08 & 50.07 & \textbf{+3.99} & 67.25 & 78.09 & \textbf{+10.84} & 84.99 & \textbf{85.79} & 49.38 & 48.64 & 77.42 & 75.19\\
DINOv2-B & 43.21 & \textbf{43.89} & 31.09 & 42.06 & \textbf{+10.97} & 64.99 & 68.86 & \textbf{+3.87} & 88.20 & 86.06 & 49.38 & 44.91 & 76.67 & 74.69\\
DINOv2-L & 45.71 & 44.77 & 36.31 & 43.84 & \textbf{+7.53} & 62.52 & 75.75 & \textbf{+13.23} & 86.86 & 86.06 & 48.14 & 45.16 & 77.92 & 73.70\\
MAE-B & 30.50 & 30.44 & 18.37 & 24.56 & \textbf{+6.20} & 53.65 & 57.78 & \textbf{+4.14} & 80.70 & 63.00 & 36.48 & \textbf{39.21} & 65.51 & \textbf{70.72}\\
MAE-L & 33.52 & 32.02 & 19.71 & 27.72 & \textbf{+8.02} & 53.94 & 60.90 & \textbf{+6.96} & 82.31 & 76.41 & 38.71 & \textbf{40.94} & 69.23 & \textbf{71.22}\\
DINO-B & 34.29 & 29.80 & 21.72 & 26.17 & \textbf{+4.46} & 53.81 & 52.70 & $-1.11$ & 81.77 & 71.31 & 42.68 & 38.71 & 73.45 & 68.98\\
iBOT-B & 36.67 & 33.28 & 23.23 & 30.46 & \textbf{+7.22} & 55.58 & 55.84 & \textbf{+0.26} & 85.25 & 75.07 & 45.16 & 39.95 & 75.68 & 71.46\\
I-JEPA-H/14 & 27.96 & \textbf{31.33} & 15.08 & 28.31 & \textbf{+13.23} & 53.60 & 59.71 & \textbf{+6.10} & 80.70 & 73.46 & 43.92 & 38.96 & 75.93 & 72.46\\
DA3-Base & 30.40 & \textbf{31.33} & 17.46 & 22.08 & \textbf{+4.62} & 64.96 & 63.84 & $-1.12$ & 72.39 & 68.36 & 43.92 & 43.92 & 73.70 & 73.45\\
DA3-Large 1.1 & 31.73 & 21.40 & 17.55 & 15.96 & $-1.58$ & 44.48 & 26.95 & $-17.53$ & 78.55 & 47.99 & 40.69 & 33.25 & 72.46 & 63.77\\
ResNeXt-101 & 24.81 & \textbf{26.83} & 17.16 & 23.70 & \textbf{+6.54} & 46.80 & 47.50 & \textbf{+0.70} & 83.11 & 82.04 & 39.21 & \textbf{42.43} & 71.96 & \textbf{73.70}\\
VGGT-$\Omega$ 416 & 46.07 & \textbf{51.29} & 32.73 & 49.74 & \textbf{+17.00} & 68.58 & 80.01 & \textbf{+11.43} & 85.25 & 84.18 & 46.15 & \textbf{46.40} & 74.94 & \textbf{76.67}\\
SAM 3.1 & 49.00 & \textbf{49.42} & 38.75 & 48.07 & \textbf{+9.32} & 66.89 & 74.05 & \textbf{+7.17} & 85.79 & \textbf{87.94} & 46.40 & 46.15 & 77.92 & 75.93\\\bottomrule
\end{tabular*}\end{table*}

Table~\ref{tab:main-generality} demonstrates broad cross-paradigm improvements: rotated segmentation improves in $15$ of $16$ backbones—including V-JEPA~2.1-L ($+17.25$), VGGT-$\Omega$ ($+17.00$), V-JEPA~2.1-B ($+14.02$), I-JEPA-H/14 ($+13.23$), DINOv2-B ($+10.97$), SAM~3.1 ($+9.32$), and convolutional ResNeXt-101 ($+6.54$)—while linear depth $\delta_1$ improves in $13$ of $16$ encoders (by up to $+13.23$ on DINOv2-L and $+11.43$ on VGGT-$\Omega$), upright mIoU improves in $10$ of $16$, and scene Top-1 improves in $5$ cases. Combined with the task-distilled host continuations on MTPano-140k ($+5.77$ rotated mIoU, $+3.80$ depth $\delta_1$) and MTPano-408k ($+6.09$ rotated mIoU, $-0.71^\circ$ normal error) in Table~\ref{tab:bench-scene}, cross-frame ray prediction acts as a universal omnidirectional upgrade across both planar and panoramic visual encoders.

\subsubsection{Transfer Across Panoramic Datasets}\label{sec:multidata}
\begin{table*}[tbp]\centering\footnotesize\setlength{\tabcolsep}{4.2pt}
\caption{\textbf{Cross-dataset frozen SSL transfer across five indoor and outdoor panoramic benchmarks.} Held-out Structured3D ($1{,}697$ panos) and Matterport3D ($1{,}850$ panos) test buildings are strictly disjoint from the 85k adaptation manifest; SynPASS ($690$) and zero-shot DensePASS ($100$) evaluate a single SynPASS-trained linear head; Deep360 evaluates monocular driving depth up to $1{,}000\,\mathrm{m}$ ($600$ test panos). Bottom group reports ten-pass drift-stabilized continuation ($\mathrm{LR}=2\times10^{-6}$ or $\mathrm{EMA}=0.9999$; Table~\ref{tab:street-final10}) preserving outdoor street priors on our indoor-heavy 85k pool. Best scores within each matched-exposure group are in \textbf{bold}.}\label{tab:main-transfer}
\begin{tabular}{lrrr|rrr|rrr}\toprule
 & \multicolumn{3}{c|}{Structured3D (Indoor)} & \multicolumn{3}{c|}{Matterport3D (Indoor)} & \multicolumn{3}{c}{Outdoor Street \& Driving}\\
Frozen SSL encoder & mIoU $\uparrow$ & $\delta_1$ $\uparrow$ & RMSE $\downarrow$ & mIoU $\uparrow$ & $\delta_1$ $\uparrow$ & RMSE $\downarrow$ & SynPASS $\uparrow$ & DensePASS $\uparrow$ & Deep360 $\delta_1$ $\uparrow$\\\midrule
\multicolumn{10}{l}{\emph{One-pass 85k SSL adaptation from V-JEPA 2.1-L ($2{,}656$ updates)}}\\
V-JEPA 2.1-L (unadapted) & 42.07 & 77.79 & 0.4112 & 25.07 & 57.63 & 2.0035 & 32.94 & 31.02 & 21.62\\
+ Upright same-frame JEPA-L & 46.08 & 82.88 & 0.3834 & 25.91 & \textbf{65.07} & \textbf{1.8240} & 34.18 & 33.43 & \textbf{25.94}\\
+ Cross-rotation iBOT (\textbf{360°-JEPA-P}) & \textbf{47.81} & \textbf{83.97} & \textbf{0.3805} & 26.57 & 64.20 & 1.8973 & \textbf{34.98} & \textbf{34.32} & 25.22\\
+ \textbf{360°-JEPA-C (ours)} & 47.11 & 78.76 & 0.3932 & \textbf{26.97} & 64.23 & 1.8868 & 34.96 & 33.84 & 22.58\\\midrule
\multicolumn{10}{l}{\emph{One-pass 85k SSL adaptation from DINOv3-L ($2{,}656$ updates)}}\\
DINOv3-L (unadapted) & 50.14 & 77.09 & 0.4226 & \textbf{32.52} & 57.71 & 2.0226 & \textbf{36.33} & \textbf{38.74} & \textbf{9.36}\\
+ \textbf{360°-JEPA-P (ours, 1 pass)} & \textbf{51.38} & \textbf{82.95} & \textbf{0.3790} & 32.37 & \textbf{64.13} & \textbf{1.9695} & 36.11 & 37.65 & 5.93\\
+ \textbf{360°-JEPA-C (ours, 1 pass)} & 50.08 & 82.70 & 0.3813 & 31.55 & 64.04 & 2.0142 & 35.72 & 36.41 & 7.04\\\midrule
\multicolumn{10}{l}{\emph{Multi-pass drift-stabilized continuation from DINOv3-L (10 passes on 85k, $26{,}560$ updates)}}\\
+ \textbf{360°-JEPA-C (10p, $\mathrm{LR}\!=\!2\!\times\!10^{-6}$)} & \textbf{52.58} & 77.74 & 0.3935 & \textbf{33.28} & 63.28 & \textbf{1.9635} & 36.57 & \textbf{38.12} & \textbf{7.51}\\
+ \textbf{360°-JEPA-C (10p, $\mathrm{EMA}\!=\!0.9999$)} & 52.56 & \textbf{84.19} & \textbf{0.3683} & 32.58 & \textbf{63.75} & 1.9850 & \textbf{36.78} & 37.96 & 5.94\\\bottomrule
\end{tabular}\end{table*}

Evaluating dataset-specific frozen probes beyond Stanford2D3D (Table~\ref{tab:main-transfer}) confirms strong generalization across unseen buildings and outdoor domains. On V-JEPA~2.1-L, annotation-free latent prediction improves over initialization across every indoor, street, and driving benchmark ($+5.74$ mIoU and $+6.18$ depth $\delta_1$ on Structured3D; $+1.90$ mIoU and $+6.60$ $\delta_1$ on Matterport3D; $+2.04$ / $+3.30$ mIoU on SynPASS / DensePASS; and $+4.32$ $\delta_1$ on Deep360, lowering driving RMSE from $203.29$ to $183.06\,\mathrm{m}$ for \textbf{C} and $165.13\,\mathrm{m}$ for same-frame JEPA). On DINOv3-L, one pass lifts indoor depth $\delta_1$ by $+5.86$ on Structured3D and $+6.42$ on Matterport3D, with \textbf{360°-JEPA-P} outperforming one-pass \textbf{360°-JEPA-C} across all ten Structured3D, Matterport3D, SynPASS, and DensePASS metrics (including AbsRel, Table~\ref{tab:crossdata-dino}), showing that Stanford's depth ordering between \textbf{P} and \textbf{C} is dataset-dependent. Moreover, controlled ten-pass schedules on our indoor-heavy 85k corpus ($\mathrm{LR}=2\times10^{-6}$ or $\mathrm{EMA}=0.9999$; Appendix~\ref{sec:mtpano-continuation}, Table~\ref{tab:street-final10}) lift Structured3D to $52.58$ mIoU and $84.19\%$ depth $\delta_1$ ($0.3683\,\mathrm{m}$ RMSE), Matterport3D to $33.28$ mIoU, and SynPASS above unadapted DINOv3-L ($36.78$ vs.\ $36.33$) while retaining DensePASS ($38.12$), and continuing from street-aware MTPano-408k at $\mathrm{LR}=2\times10^{-6}$ improves both SynPASS ($37.09\to37.15$) and zero-shot DensePASS ($40.07\to40.62$,~$+0.55$).

\subsection{Scaling Panoramic Latent Prediction}\label{sec:model-scaling}
\begin{figure*}[tp]
	\centering
\includegraphics[width=.94\textwidth]{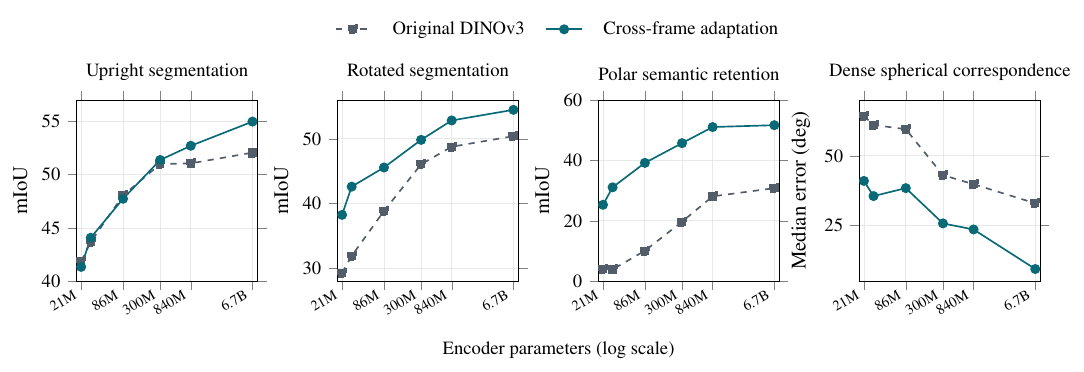}
\caption{\textbf{Scaling panoramic latent prediction across six DINOv3 capacities.} Released DINOv3 encoders and their one-pass continuous cross-frame adaptations from 21M to 6.7B parameters on a logarithmic parameter axis. Correspondence uses the spherical area-weighted median angular error.}\Description{Four plots compare six original and adapted encoders by capacity on upright, rotated and polar mIoU and angular correspondence error.}\label{fig:model-scaling}
\par\medskip
\includegraphics[width=.94\textwidth]{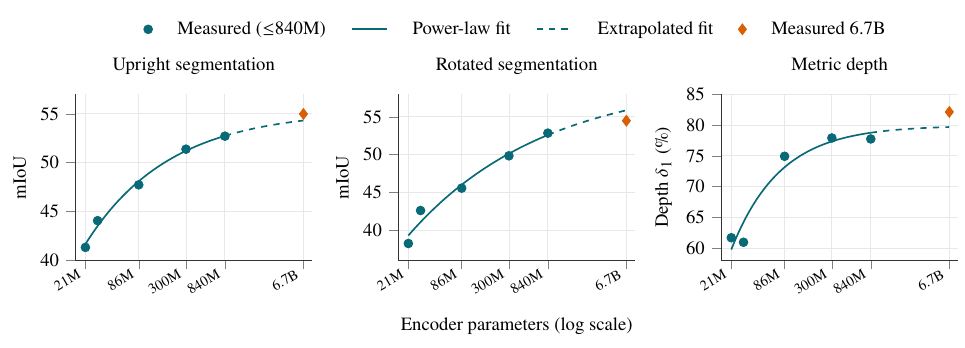}
\caption{\textbf{Saturating power-law fits and $6.7\mathrm{B}$ extrapolation across three DINOv3 downstream tracks.}}\Description{Three panels plot upright mIoU, rotated mIoU, and depth delta-one accuracy against encoder parameter count with saturating power-law fits and held-out 6.7B measurements.}\label{fig:depth-scaling}
\end{figure*}

\begin{table*}[t]\centering\footnotesize\setlength{\tabcolsep}{4.2pt}
\caption{\textbf{Scaling one-pass continuous cross-frame adaptation across six DINOv3 capacities from 21M to 6.7B parameters ($85\mathrm{k}$ pool, $2{,}656$ updates, width-384 predictor).} $R_0$ denotes unadapted rotated mIoU; $\Delta_{\mathrm{C-S}}$ reports the three-seed paired rotated mIoU gain of Cross-frame over Same-frame adaptation (seeds 42, 43, 44). Best scores are in \textbf{bold}.}\label{tab:model-scaling-main}
\begin{tabular}{llrr|rrr|rrrr}\toprule
 & & \multicolumn{2}{c|}{Unadapted / Same} & \multicolumn{3}{c|}{Cross-Frame \textbf{360°-JEPA-C} (Ours)} & \multicolumn{4}{c}{3D \& Spherical Tracks (Cross-Frame)}\\
DINOv3 scale & Params & Orig.\ $R_0$ & Same $R$ & Upright $\uparrow$ & Rotated $\uparrow$ & 3-seed $\Delta_{\mathrm{C-S}}$ $\uparrow$ & Depth $\delta_1$ $\uparrow$ & Polar $\uparrow$ & Match ($^\circ$) $\downarrow$ & Room R@1 $\uparrow$\\\midrule
ViT-S & 21M & 29.30 & 17.98 & 41.35 & 38.26 & $+19.62\pm0.72$ & 61.71 & 25.32 & 41.00 & 16.26\\
ViT-S+ & 29M & 31.91 & 19.03 & 44.08 & 42.62 & $+23.30\pm1.00$ & 60.98 & 31.11 & 35.56 & 28.66\\
ViT-B & 86M & 38.85 & 20.35 & 47.74 & 45.58 & $+23.99\pm1.47$ & 74.93 & 39.20 & 38.41 & 41.73\\
ViT-L & 300M & 46.08 & 49.32 & 51.38 & 49.85 & $+0.91\pm0.44$ & 77.89 & 45.73 & 25.75 & 45.66\\
ViT-H+ & 840M & 48.79 & 51.11 & 52.71 & 52.85 & $+1.52\pm0.19$ & 77.73 & 51.07 & 23.58 & 45.53\\
\textbf{ViT-7B} & \textbf{6.7B} & 50.42 & 51.93 & \textbf{54.98} & \textbf{54.49} & $\mathbf{+2.98\pm0.36}$ & \textbf{82.12} & \textbf{51.68} & \textbf{9.39} & \textbf{51.90}\\\bottomrule
\end{tabular}\end{table*}

\paragraph{Empirical growth across encoder capacity.}
Complementing breadth across model families, we examine how representation quality scales with encoder capacity within DINOv3 (Fig.~\ref{fig:model-scaling} and Table~\ref{tab:model-scaling-main}). Applying our fixed continuous cross-frame recipe ($85\mathrm{k}$ panoramas, $2{,}656$ updates, width-384 predictor) across six sizes from 21M to 6.7B parameters yields gains in upright segmentation ($41.35\to54.98$), rotated segmentation ($38.26\to54.49$), depth $\delta_1$ ($61.71\%\to82.12\%$), and polar retention ($25.32\to51.68$). Spherical ray-matching median error falls dramatically to $9.39^\circ$ at $6.7\mathrm{B}$ ($7.79^\circ$ after two passes; Appendix~\ref{sec:model-scaling-details}), and $90^\circ$-tilted cross-camera room retrieval climbs from $16.26\%$ to $51.90\%$, narrowing the upright-to-rotated semantic gap to just $0.49$ points.

\paragraph{Adaptation gains and paired frame controls across scales.}
Comparing each adapted checkpoint to its unadapted initialization confirms consistent adaptation benefits across all six capacities: rotated mIoU increases by $+8.96$, $+10.71$, $+6.73$, $+3.77$, $+4.06$, and $+4.07$ points from 21M to 6.7B, retaining a $+3.97$-point mean gain across the three largest models (300M--6.7B). Moreover, paired same- versus cross-frame experiments across seeds 42, 43, and 44 improve rotated mIoU in all $18$ seed-scale pairs ($\Delta_{\mathrm{C-S}}$ in Table~\ref{tab:model-scaling-main}), growing from $+0.91\pm0.44$ at 300M to $+1.52\pm0.19$ at 840M and $+2.98\pm0.36$ at 6.7B ($54.49, 54.45, 54.46$ vs.\ $51.93, 51.23, 51.31$).

\paragraph{Empirical trend fitting and extrapolation.}
To test whether larger-scale performance can be anticipated from smaller models within this family and budget, we fit a saturating power law $P(N)=P_\infty - A N^{-\alpha}$ ($N$ in billions of parameters) to the five sub-billion encoders ($21\mathrm{M}$--$840\mathrm{M}$) by constrained nonlinear least squares, holding out the $6.7\mathrm{B}$ run:
\begin{align}
P_{\mathrm{upright}}(N) &= 55.318 - 2.385\,N^{-0.451}, \label{eq:scaling-upright}\\
P_{\mathrm{rotated}}(N) &= 60.071 - 7.119\,N^{-0.277}, \label{eq:scaling-rotated}\\
P_{\mathrm{depth}}(N) &= 79.899 - 1.011\,N^{-0.774}. \label{eq:scaling-depth}
\end{align}
Extrapolating to $6.7\mathrm{B}$ predicts $54.31$ upright, $55.87$ rotated mIoU, and $79.67$ depth $\delta_1$, within $0.67$, $1.38$, and $2.45$ points of the measurements (Fig.~\ref{fig:depth-scaling}; Appendix~\ref{sec:model-scaling-details}).

\section{Discussion}
\paragraph{Why a single latent prediction objective suffices.}
Across our systematic ablations (Appendices~\ref{sec:design-details}--\ref{sec:further-studies}), adding pairwise relational losses, multi-frame teacher ensembles, context-gain residuals, Frozen-Gram anchors, isotropic Gaussian regularizers (SIGReg), or pixel-space RGB reconstruction did not consistently improve upon a single dense ray-aligned latent objective in frozen transfer. Modern pretrained ViTs already encode rich semantic and geometric structure; aligning their latent predictions across spherical coordinate frames suffices to counteract ERP chart distortion and unlock general-purpose omnidirectional transfer at minimal cost. Moreover, this geometric alignment is complementary rather than mutually exclusive with supervised task priors: while adapting plain DINOv3 directly yields the purest spherical equivariance in $1.5$ GPU-hours without external specialists, applying one unlabeled pass of 360°-JEPA to specialist-distilled panoramic backbones simultaneously heals their polar collapse and calibrates their upright 3D depth and surface normals to new highs.

\paragraph{Chart-equivariant transport versus masked completion.}
In perspective images or video, predictive learning must infer unobserved regions under inherent uncertainty from unknown depth, camera motion, and disocclusions. On $\mathbb{S}^2$, camera rotation alters the 2D raster parameterization while preserving exact physical-ray identity across the entire sphere, turning cross-frame prediction at \emph{observed} rays into a direct supervision signal against projection-induced feature drift (Table~\ref{tab:visibleL}). Even at $0\%$ masking—when every patch is visible to the student—switching from same-frame to cross-frame targets lifts three-seed DINOv3-L rotated segmentation from $39.24\pm2.44$ to $48.82\pm0.63$ mIoU, while $50\%$ block masking adds complementary global contextual inference to reach $50.04\pm0.22$ (Table~\ref{tab:maskratio-3seed}; sweep in Table~\ref{tab:maskratio}). Coordinate transport and masked completion thus serve distinct, synergistic roles on the sphere.

\paragraph{Continuous embeddings versus prototype distributions.}
Within an identical predictive architecture (Table~\ref{tab:factorial-core}), target parameterization governs which scene properties become most linearly accessible downstream: temperature-sharpened prototype distributions cluster features into view-stable semantic modes—leading segmentation and all ten cross-dataset transfer scores—whereas unquantized vector regression preserves smooth metric and directional variation, favoring depth, surface normals, and dense ray correspondence. Crucially, cross-frame ray transport improves orientation stability additively across both target forms, demonstrating that spherical coordinate alignment and latent target parameterization act orthogonally.

\paragraph{Full $\mathrm{SO}(3)$ symmetry versus gravity priors.}
Varying training orientation support reveals an intrinsic physical trade-off between full rotation-group invariance and horizon-aligned geometric priors (Fig.~\ref{fig:jacobian-so3}c; Table~\ref{tab:so3-angles}). Because monocular metric depth in indoor and street scenes relies heavily on vertical gravity cues (floors below the horizon, ceilings above), enforcing strict $180^\circ$ upside-down invariance under uniform $\mathrm{SO}(3)$ Haar sampling naturally attenuates linear orientation cues relative to gravity-bounded $[0^\circ,90^\circ]$ tilts while guaranteeing flat accuracy across arbitrary inversions. Practitioners can therefore match rotation support directly to sensor deployment—bounded tilts for gravity-referenced terrestrial platforms, and $\mathrm{SO}(3)$ Haar sampling for unconstrained 6-DoF cameras.

\section{Limitations and Future Work}
Our formulation exploits the exact, occlusion-free ray bijection induced by 3D camera rotations about a fixed optical center; extending ray-aligned latent prediction to $360^\circ$ video with camera translation, depth-dependent parallax, and dynamic scene motion is a natural next step. Because 360°-JEPA aligns stride-16 token representations through a lightweight predictor rather than enforcing algebraic group equivariance or pixel-level reconstruction, sub-patch high-frequency restoration still benefits from pixel skip connections or multi-scale decoders. Finally, multi-pass continuation on indoor-heavy corpora requires conservative update schedules to prevent outdoor domain drift, and full $\mathrm{SO}(3)$ invariance trades a modest gravity-aligned depth prior—motivating broader indoor--outdoor omnidirectional corpora and orientation-conditioned readouts.

\section{Conclusion}
We have shown that ray-aligned latent prediction alone suffices to adapt plain pretrained visual encoders into rotation-resilient, general-purpose $360^\circ$ representations in $1.5$ GPU-hours with zero additional deployment cost. Controlled factorials across continuous and probabilistic targets reveal that cross-frame prediction at \emph{already visible} rays is the primary driver of tilt robustness, preserving bare-encoder equivariance even under extreme polar warp-Jacobian anisotropy and extending seamlessly to full $\mathrm{SO}(3)$ invariance under Haar rotation sampling. Evaluated across 360RepBench and PanoEnhance-10K, these gains transfer across $15$ of $16$ pretrained backbones, upgrade task-distilled panoramic encoders on both spherical equivariance and upright 3D geometry, and scale predictably across DINOv3 capacities up to $6.7\mathrm{B}$ parameters—nearly closing the gap between upright and rotated omnidirectional perception.

\bibliographystyle{ACM-Reference-Format}
\bibliography{360-JEPA}

\appendix
\setcounter{topnumber}{8}
\setcounter{bottomnumber}{8}
\setcounter{totalnumber}{16}
\setcounter{dbltopnumber}{6}
\renewcommand{\topfraction}{0.92}
\renewcommand{\bottomfraction}{0.92}
\renewcommand{\textfraction}{0.04}
\renewcommand{\floatpagefraction}{0.75}
\renewcommand{\dbltopfraction}{0.84}
\renewcommand{\dblfloatpagefraction}{0.60}
\setlength{\textfloatsep}{6pt plus 2pt minus 2pt}
\setlength{\floatsep}{5pt plus 2pt minus 2pt}
\setlength{\intextsep}{6pt plus 2pt minus 2pt}
\setlength{\dbltextfloatsep}{6pt plus 2pt minus 2pt}
\setlength{\dblfloatsep}{5pt plus 2pt minus 2pt}
\captionsetup[table]{skip=3pt}
\renewcommand{\arraystretch}{0.90}

\section{360RepBench: Detailed Evaluation Protocols}\label{app:repbench}
A benchmark entry identifies the encoder checkpoint, readout version and test split. Training seeds refer to encoder adaptation; readout initialization and sample order use seed 42 unless explicitly varied in a control. We keep the encoder in evaluation mode. Reported seed means use the same set of encoder seeds for each metric. The following protocols define the benchmark; the subsequent mechanism and scaling studies retain their recorded readouts.

\begin{table*}[tbp]\centering\footnotesize\setlength{\tabcolsep}{2.2pt}
\caption{\textbf{Overview of the 14 standardized evaluation tracks in 360RepBench.} All encoders remain strictly frozen during evaluation. Tracks~5--7 evaluate our 30,000-pair \textbf{PanoEnhance-10K} dataset without RGB pixel skip connections to isolate spatial detail retained inside stride-16 latent grids (RGB-assisted readouts in Appendix~\ref{sec:panoenhance}); Tracks~8--9 use longitude-periodic ViTDet Mask R-CNN readouts across the $\lambda=\pm\pi$ ERP seam; Tracks~12--14 are parameter-free spherical feature probes.}\label{tab:repbench-protocol}
\begin{tabular}{cllll}\toprule
Track & Capability domain \& task & Dataset \& test scale & Input grid \& frozen readout protocol & Primary metric(s)\\\midrule
\multicolumn{5}{l}{\emph{Domain I: Scene Perception (8-epoch AdamW linear probes on frozen final-layer $16\times32$ spatial tokens)}}\\
1 & Panoramic semantic segmentation & Stanford2D3D Area~5 ($373$ panos) & $256\times512$ ERP; $1\times1$ linear head (13 classes) & Upright \& Rotated mIoU $\uparrow$, Drop $\downarrow$\\
2 & Monocular metric depth & Stanford2D3D Area~5 ($373$ panos) & $256\times512$ ERP; $1\times1$ linear $L_1$ head ($d>0.01\,\mathrm{m}$) & $\delta_1$ (\%) $\uparrow$, RMSE (m) $\downarrow$, AbsRel $\downarrow$\\
3 & Panoramic surface normals & Stanford2D3D Area~5 ($141.5\mathrm{M}$ px) & $256\times512\to512\times1024$ linear $1-\cos$ head & Mean / Med / RMSE ($^\circ$) $\downarrow$, $<\!11.25^\circ$ $\uparrow$\\
4 & Omnidirectional room recognition & Stanford2D3D Area~5 ($373$ panos) & $256\times512$ ERP; global-pooled linear classifier & Scene Top-1 accuracy (\%) $\uparrow$\\\midrule
\multicolumn{5}{l}{\emph{Domain II: Image Restoration on PanoEnhance-10K (8-epoch / $4{,}000$-step feature-only coordinate decoder from ViT blocks 6, 12, 18, 24)}}\\
5 & Panoramic image deraining & PanoEnhance-10K ($1{,}000$ test pairs) & $256\times512\to512\times1024$ feature-only solid-angle $L_1$ & WS-PSNR (dB) $\uparrow$, WS-SSIM $\uparrow$\\
6 & Panoramic image dehazing & PanoEnhance-10K ($1{,}000$ test pairs) & $256\times512\to512\times1024$ feature-only solid-angle $L_1$ & WS-PSNR (dB) $\uparrow$, WS-SSIM $\uparrow$\\
7 & Panoramic camera denoising & PanoEnhance-10K ($1{,}000$ test pairs) & $256\times512\to512\times1024$ feature-only solid-angle $L_1$ & WS-PSNR (dB) $\uparrow$, WS-SSIM $\uparrow$\\\midrule
\multicolumn{5}{l}{\emph{Domain III: Longitude-Periodic Instance Understanding (seam-wrapped detection, segmentation, and human pose)}}\\
8 & Panoramic object detection & Stanford2D3D Area~5 ($10{,}733$ inst.) & $768\times1536$; 40-ep.\ periodic ViTDet Mask R-CNN & Circular Box AP, AP50, AP75 $\uparrow$\\
9 & Panoramic instance segmentation & Stanford2D3D Area~5 ($10{,}733$ inst.) & $768\times1536$; 3-tile ROIAlign + folded masks & Periodic Mask AP, AP50, AP75 $\uparrow$\\
10 & Egocentric human pose estimation & OmniEgoPose~V5 ($403$ visible joints) & $512\times1024$; seam-rolled $4\times4$ RoI ridge ($\alpha\!=\!1$) & PCK@0.10 (\%) $\uparrow$, PCK@0.05 (\%) $\uparrow$\\\midrule
\multicolumn{5}{l}{\emph{Domain IV: Geometry-Aware Spherical Diagnostics (intrinsic ray consistency across $\mathrm{SO}(3)$ orientations on $373$ Area~5 panoramas)}}\\
11 & Polar semantic retention & Equator-to-pole rays ($|\phi|\!<\!30^\circ\!\to\!>\!60^\circ$) & $256\times512$ ERP; Track-1 head under $\pm90^\circ$ pitch/roll & Polar mIoU (\%) $\uparrow$\\
12 & Dense directional correspondence & $3{,}055{,}616$ ray queries ($16$ Haar rot.) & $256\times512$ ERP; parameter-free nearest-cosine match & Solid-angle median error ($^\circ$) $\downarrow$\\
13 & Partial-FoV heading recovery & $2{,}984$ sector queries ($90^\circ$ visible band) & $256\times512$ ERP; parameter-free 72-yaw cyclic match & Mean angular heading error ($^\circ$) $\downarrow$\\
14 & Tilted cross-camera room retrieval & $369$ multi-camera queries ($90^\circ$ tilt) & $256\times512$ ERP; parameter-free solid-angle descriptor & Cross-camera Recall@1 (\%) $\uparrow$\\\bottomrule
\end{tabular}\end{table*}

\paragraph{Scene perception (tracks 1--4)}
Stanford2D3D supplies 1,000 training panoramas, 40 validation panoramas and all 373 Area~5 test panoramas. The dense probes use ImageNet-normalized $256\times512$ ERP input and a $16\times32$ spatial token grid. Prefix and register tokens are discarded. For an image evaluated with a video encoder we use its single-image interface. Native convolutional, multiview and spherical encoders use the spatial adapters described in Appendix~\ref{app:native-frozen} and Sec.~\ref{app:equimulti}. The first four probes use AdamW at constant learning rate and the final head after eight epochs, with weight decay 0.01.

\emph{Semantic segmentation.} A pointwise linear classifier learns 13 foreground categories by cross-entropy, ignoring label zero. Bilinearly sample the 14-channel score grid at the fixed annotation directions with border padding. Rotating the RGB input uses spherical longitude wrap. Use batches of eight and learning rate $10^{-3}$. Score the upright view and average the rotated evaluation over the same three banks of ten bounded rotations across encoders. For each orientation, accumulate the confusion matrix across test images before computing class IoU. Report upright and rotated mIoU and their relative drop as one track.

\emph{Metric depth.} On the frozen final-layer spatial features of each $256\times512$ ERP image, fit a single-channel $1\times1$ convolution by minimizing $L_1$ error over valid depth samples (stored target greater than 0.01). Use AdamW with constant learning rate $10^{-3}$, weight decay 0.01, batch size eight. Evaluate the epoch-eight head on Area~5 and report $\delta_1$, RMSE in metres and AbsRel.

\emph{Surface normals.} The three-channel linear head predicts the supplied Stanford normal components. RGB and decoded labels undergo the same pose-derived circular yaw shift in longitude. The reader reverses the green channel, maps RGB codes to $[-1,1]$, and excludes the all-128 invalid code. The spatial roll relocates samples and leaves their vector components in the stored label convention. Bilinearly upsample predictions to $512\times1024$ and minimize mean $1-\cos$ on valid pixels (batch eight, $10^{-3}$). Report mean and median angular errors, angular RMSE and the fractions within $11.25^\circ$, $22.5^\circ$ and $30^\circ$.

\emph{Room classification.} Average the spatial tokens of each panorama and fit a linear room-type classifier by cross-entropy (batch 16, $10^{-3}$). The vocabulary is defined on the training split. Top-1 is the fraction of correctly classified test panoramas.

\paragraph{Image restoration (tracks 5--7)}
Deraining, dehazing and denoising use separate heads and paired targets from the same PanoEnhance-10K sequence-disjoint splits. Each encoder sees the $256\times512$ degraded panorama. The frozen ViT readout takes blocks 6, 12, 18 and 24; the spherical adapter samples four feature levels onto the common grid. Fit the feature-only coordinate decoder with one $128\times128$ crop per reference per epoch, solid-angle-weighted RGB $L_1$, AdamW (weight decay $10^{-4}$), batch 16 and a cosine learning rate from $3\times10^{-4}$ to $3\times10^{-5}$. Evaluate the eighth epoch (4,000 updates) on the 1,000 full $512\times1024$ test pairs per task. Report cosine-latitude-weighted WS-PSNR and luminance WS-SSIM alongside PSNR and luminance SSIM. The RGB-assisted residual decoder is reported separately in Table~\ref{tab:panoenhance-rgb}; its pixel skip changes the information available to the head. Section~\ref{sec:panoenhance} describes construction, attribution, spatial separation and duplicate screening.

\paragraph{Instance understanding (tracks 8--10)}
The Stanford2D3D box and mask tracks (chair, table, sofa, bookcase, board, door and window) share a longitude-periodic ViTDet Mask R-CNN head \citep{vitdet}. They use the fixed training, validation and Area~5 splits above. Resize upright ERP RGB bicubically to $768\times1536$ and apply ImageNet normalization; cache frozen BF16 features on a $48\times96$ grid. The head uses a stride-16 feature map and simple feature pyramid. Native adapters retain each encoder's own positional and sampling conventions. The head consumes 1,024 channels, with identity at that width or a learned $1\times1$ projection otherwise. COCO initialization covers compatible feature-pyramid, region-proposal and ROI-head parameters. The seven-class classifier, box regressor and mask output layer are initialized anew, as is any channel adapter. The benchmark encoder retains its specified weights.

For each labeled instance on the $256\times512$ mask grid, we find the longest run of unoccupied columns around the longitude circle. Its complement gives the shortest horizontal interval containing the mask. We retain the vertical mask bounds and store the horizontal interval as a start and width, allowing the right edge to exceed the image width. The region proposal network and ROI heads match boxes and suppress duplicates using circular IoU. For regression, we translate the target by an integer number of image widths to put its center nearest the proposal center. Box and mask ROIAlign sample from three horizontally tiled copies of the feature map. The mask head uses periodic target crops; its predictions are pasted onto a tiled canvas, folded onto the original grid and intersected with the valid-pixel mask. Each panorama passes through the frozen encoder once in its upright orientation. Box scores use the regressed boxes directly.

Train with the sum of RPN and ROI classification, box regression and mask losses for 40 epochs (5,000 updates, 125 per epoch), effective batch eight, AdamW at $10^{-4}$ and weight decay 0.05. Each update averages the losses of eight images processed serially on one GPU. Warm up linearly for 250 updates and reduce the rate to $10^{-5}$ and $10^{-6}$ after steps 3,750 and 4,500. Validate every five epochs and keep the earliest head attaining the highest validation mask AP. Evaluate that same head once for test box and mask AP, AP50 and AP75. COCO-style AP averages ten IoU thresholds from 0.50 through 0.95. Boxes use circular IoU and masks use pixel IoU on the original ERP grid.

Pose uses the OmniEgoPose~V5 indoor scene-disjoint 64/16/24 panorama split (16/4/6 scenes). Roll each $512\times1024$ image horizontally to move the seam away from the annotated person. RoIAlign the final $32\times64$ feature grid to $4\times4$ within the ground-truth box. Fit a separate centered ridge regression ($\alpha=1$) for each joint's normalized coordinates. The closed-form fit uses the fixed training set and requires no epoch selection. PCK@0.05 and PCK@0.10 count correct predictions among the same 403 visible test joints, using the box's longer side to normalize the pixel distance.

\paragraph{Spherical understanding (tracks 11--14)}
Use the same 373 Area~5 panoramas and $256\times512$ inputs. Polar retention reuses the track-1 head: pool confusion counts over positive and negative $90^\circ$ tilts about the two horizontal axes for directions moving from $|\phi|<30^\circ$ to $|\phi|>60^\circ$. Dense correspondence matches each rotated patch to its nearest upright patch by feature cosine under 16 fixed Haar rotations (seed 731). Report the solid-angle-weighted median geodesic error over 3,055,616 queries. Heading recovery uses eight continuous yaws per image (seed 191). Mask RGB outside a $90^\circ$ longitude band before encoding and compare the visible tokens against 72 candidate headings using cyclic interpolation; report mean shortest angular error. For room retrieval, area-average normalized tokens and normalize the descriptor. Match $90^\circ$-tilted queries to the upright 373-view gallery, excluding identical camera centers. Report R@1 over the 369 queries with a same-room positive at a different camera. Tracks 12--14 have no learned head or checkpoint selection.

\section{360RepBench Reference Results}\label{app:benchmark-results}
\paragraph{Joint instance evaluation across 45 checkpoints.}
Tables~\ref{tab:repbench-ap} and~\ref{tab:repbench-ap-ref} report the two instance tracks for 13 core and 32 additional encoder checkpoints using the longitude-periodic ViTDet Mask R-CNN protocol in Appendix~\ref{app:repbench}.

Across representation seeds 42, 43 and 44, 360°-JEPA-P achieves $17.11\pm0.09$ box AP and $13.68\pm0.23$ mask AP, while 360°-JEPA-C achieves $17.38\pm0.16$ and $13.77\pm0.14$, respectively. Unadapted DINOv3-L obtains 17.31 box AP and 13.61 mask AP. One-pass MTPano reaches 18.47 and 14.67 under the same panoramic exposure; the final 85k reproduction uses 60,328 updates. Among the two released MTPano checkpoints, 408k gives higher box AP (19.31) and mask AP (15.37).
\begin{table*}[tbp]\centering\footnotesize\setlength{\tabcolsep}{5pt}
\caption{\textbf{Periodic instance readouts for the 13 core checkpoints on Stanford2D3D Area~5.} All heads train for 40 epochs ($5{,}000$ updates) under the uniform schedule in Appendix~\ref{app:repbench}, selecting the checkpoint with the highest validation mask AP and evaluating once on test. Group summaries report mean $\pm$ sample SD across three adaptation seeds.}\label{tab:repbench-ap}
\begin{tabular}{lrrrrrr}\toprule
Encoder & Box AP & AP50 & AP75 & Mask AP & AP50 & AP75\\
\midrule
DINOv3-L & 17.31 & 32.99 & 16.37 & 13.61 & 26.28 & 12.56\\
360°-JEPA-P (seed 42) & 17.01 & 32.14 & 16.38 & 13.50 & 25.46 & 12.69\\
360°-JEPA-P (seed 43) & 17.14 & 33.01 & 15.68 & 13.93 & 26.45 & 13.06\\
360°-JEPA-P (seed 44) & 17.19 & 32.69 & 15.86 & 13.60 & 25.87 & 12.61\\
360°-JEPA-C (seed 42) & 17.29 & 32.39 & 16.48 & 13.71 & 25.56 & 12.85\\
360°-JEPA-C (seed 43) & 17.28 & 32.47 & 16.73 & 13.67 & 25.44 & 12.78\\
360°-JEPA-C (seed 44) & 17.57 & 33.03 & 17.63 & 13.93 & 25.96 & 13.42\\
\midrule
\multicolumn{7}{l}{\emph{Task-distilled panoramic host trajectories and one-pass 360°-JEPA-C host continuation}}\\
MTPano-85k (1-pass trajectory ref.) & 18.47 & 34.58 & 17.68 & 14.67 & 27.74 & 13.27\\
MTPano-85k (22.7-pass final ref.) & 18.52 & 34.95 & 17.68 & 15.11 & 28.70 & 13.96\\
MTPano-140k (host) & 19.10 & 35.94 & 18.11 & 15.23 & 28.89 & 14.01\\
\quad + \textbf{360°-JEPA-C} & 18.80 & 34.89 & 18.05 & 15.20 & 28.31 & \textbf{14.57}\\
MTPano-408k (host) & 19.31 & 36.26 & 18.34 & 15.37 & 29.07 & 14.30\\
\quad + \textbf{360°-JEPA-C} & 18.93 & 35.53 & 17.60 & \textbf{15.65} & \textbf{29.25} & 14.56\\
\midrule
360°-JEPA-P (mean $\pm$ SD) & $17.11\pm0.09$ & -- & -- & $13.68\pm0.23$ & -- & --\\
360°-JEPA-C (mean $\pm$ SD) & $17.38\pm0.16$ & -- & -- & $13.77\pm0.14$ & -- & --\\
\bottomrule\end{tabular}\end{table*}
\begin{table*}[tbp]\centering\footnotesize\setlength{\tabcolsep}{5pt}
\caption{\textbf{Periodic instance readouts for 32 additional checkpoints under the identical 40-epoch schedule, validation mask AP selection rule, and Area~5 test protocol.} PaGeR entries evaluate distinct task-specific encoders.}\label{tab:repbench-ap-ref}
\begin{tabular}{lrrrrrr}\toprule
Encoder & Box AP & AP50 & AP75 & Mask AP & AP50 & AP75\\
\midrule
AIM-600M & 7.41 & 15.92 & 6.32 & 5.47 & 11.63 & 4.54\\
AIMv2-L & 2.66 & 6.93 & 1.65 & 2.07 & 4.60 & 1.77\\
ALPS-B & 9.04 & 19.23 & 7.42 & 6.88 & 14.11 & 5.87\\
C-RADIOv4-SO400M & 21.09 & 37.33 & 21.31 & 16.47 & 30.38 & 15.76\\
Depth Anything 3 Base & 14.21 & 27.21 & 13.72 & 10.88 & 20.94 & 10.09\\
Depth Anything 3 Large 1.1 & 15.08 & 29.33 & 14.36 & 12.10 & 22.81 & 11.53\\
DAP & 18.61 & 34.62 & 18.10 & 14.94 & 27.08 & 14.21\\
DSeq-JEPA-B & 9.07 & 18.23 & 8.20 & 7.32 & 13.82 & 7.01\\
EquiSSL (reproduced) & 0.11 & 0.44 & 0.03 & 0.08 & 0.32 & 0.03\\
KoPE-L & 9.82 & 20.69 & 8.58 & 7.73 & 15.31 & 7.01\\
V-JEPA 2.1-L & 15.90 & 30.37 & 15.19 & 12.89 & 24.29 & 12.22\\
Shared-rotation JEPA (V-JEPA 2.1-L) & 15.15 & 28.70 & 14.38 & 11.95 & 22.57 & 11.28\\
LeVLJEPA-B & 9.57 & 19.50 & 8.33 & 7.33 & 14.33 & 6.74\\
NEPA-L & 1.07 & 2.86 & 0.52 & 0.91 & 2.23 & 0.61\\
VGGT-$\Omega$ 416 & 17.70 & 32.97 & 17.39 & 13.76 & 26.16 & 12.79\\
OOOPS & 10.31 & 21.79 & 9.11 & 7.86 & 16.05 & 6.93\\
PaGeR & 16.58 & 31.65 & 15.86 & 12.79 & 24.77 & 11.62\\
PaGeR depth ERP & 16.72 & 31.75 & 16.38 & 12.72 & 24.57 & 11.43\\
PaGeR normals ERP & 15.74 & 30.48 & 14.67 & 12.12 & 23.24 & 11.33\\
PanDA-L & 15.95 & 30.85 & 14.89 & 12.25 & 24.09 & 11.03\\
PanoSAMic & 12.06 & 25.91 & 9.92 & 9.71 & 19.49 & 8.45\\
PanoVGGT & 15.41 & 29.34 & 14.69 & 12.09 & 23.22 & 11.59\\
PE-Spatial-L & 14.27 & 30.02 & 12.26 & 10.99 & 22.90 & 9.27\\
Pixio-B & 11.07 & 21.99 & 10.12 & 8.56 & 16.56 & 7.76\\
Pixio-L & 12.50 & 25.64 & 10.84 & 10.05 & 19.49 & 9.45\\
ResNeXt-101 & 6.55 & 15.35 & 5.08 & 4.32 & 10.15 & 3.24\\
SAM 3.1 & 17.55 & 33.01 & 17.04 & 12.99 & 25.56 & 11.79\\
SigLIP2 NaFlex & 16.82 & 32.35 & 16.20 & 12.94 & 25.40 & 11.74\\
STELLAR-L & 9.72 & 20.07 & 8.27 & 7.39 & 14.61 & 6.51\\
360°-JEPA-C (V-JEPA 2.1-L) & 16.02 & 30.47 & 15.11 & 12.51 & 23.50 & 11.73\\
Web-DINO & 11.28 & 24.66 & 8.81 & 8.35 & 17.71 & 6.89\\
Web-MAE & 10.43 & 21.22 & 9.43 & 8.17 & 15.73 & 7.46\\
\bottomrule\end{tabular}\end{table*}

\begin{table}[!htbp]\centering\footnotesize\setlength{\tabcolsep}{2.6pt}
\caption{\textbf{Four geometry-aware spherical diagnostics (Tracks~11--14, including partial-FoV heading error) across core annotation-free SSL checkpoints on $373$ Area~5 panoramas.}}\label{tab:main-sphere}
\begin{tabular}{lrrrr}\toprule
Frozen SSL encoder & Polar $\uparrow$ & Match ($^\circ$) $\downarrow$ & Head ($^\circ$) $\downarrow$ & R@1 $\uparrow$\\\midrule
EquiSSL (icosahedral) & 5.85 & \textbf{7.97} & 54.85 & 15.45\\\midrule
V-JEPA 2.1-L (unadapted) & 3.66 & 64.07 & 2.05 & 4.40\\
+ Shared-rotation ($R_T\!=\!R_S$) & 5.95 & 58.12 & 5.56 & 2.10\\
+ \textbf{360°-JEPA-C (ours)} & \textbf{38.65} & \textbf{19.47} & \textbf{1.41} & \textbf{41.46}\\\midrule
DINOv3-L (unadapted) & 19.72 & 43.06 & 4.32 & 35.77\\
+ \textbf{360°-JEPA-P (ours)} & \textbf{46.78} & 29.76 & \textbf{2.93} & 44.44\\
+ \textbf{360°-JEPA-C (ours)} & 45.36 & \textbf{26.99} & 3.17 & \textbf{45.87}\\\bottomrule
\end{tabular}\end{table}

\begin{table*}[tbp]\centering\footnotesize\setlength{\tabcolsep}{5pt}
\caption{\textbf{Four geometry-aware spherical diagnostics (Tracks~11--14) across 41 checkpoints under the unified Area~5 evaluation protocol (373 panoramas).}}\label{tab:repbench39}
\begin{tabular}{lrrrr}\toprule
Checkpoint & Polar mIoU $\uparrow$ & Match median ($^\circ$) $\downarrow$ & Heading mean ($^\circ$) $\downarrow$ & Room R@1 $\uparrow$\\
\midrule
AIM-600M & 7.31 & 77.54 & 57.36 & 12.26\\
AIMv2-L & 4.97 & 81.60 & 14.30 & 2.85\\
ALPS-B & 6.19 & 69.80 & 1.96 & 5.49\\
C-RADIOv4-SO400M & 17.55 & 33.35 & 1.96 & 32.45\\
DAP & 2.63 & 73.48 & 3.95 & 4.95\\
Depth Anything 3 Base & 2.04 & 84.78 & 78.52 & 3.73\\
Depth Anything 3 Large 1.1 & 2.46 & 84.25 & 88.31 & 3.32\\
DINOv3-L & 19.72 & 43.06 & 4.32 & 35.77\\
\quad + \textbf{360°-JEPA-P} & \textbf{46.78} & 29.76 & 2.93 & 44.44\\
\quad + \textbf{360°-JEPA-C} & 45.36 & 26.99 & 3.17 & \textbf{45.87}\\
DSeq-JEPA-B & 7.12 & 72.59 & 8.48 & 10.09\\
EquiSSL (reproduction, epoch 100) & 5.85 & \textbf{7.97} & 54.85 & 15.45\\
KoPE-L & 8.17 & 44.96 & 1.42 & 9.15\\
LeVLJEPA-B & 6.17 & 49.36 & 1.55 & 12.60\\
MTPano-85k (1-pass trajectory ref.) & 24.03 & 38.51 & 3.00 & 26.90\\
MTPano-85k (22.7-pass final ref.) & 22.24 & 35.67 & 2.61 & 29.27\\
MTPano-140k (host) & 15.00 & 42.01 & 3.38 & 26.56\\
\quad + \textbf{360°-JEPA-C} & 40.51 & 28.57 & 3.34 & 40.18\\
MTPano-408k (host) & 13.25 & 46.10 & 2.89 & 22.36\\
\quad + \textbf{360°-JEPA-C} & 39.34 & 29.34 & 2.92 & 38.89\\
NEPA-L & 4.81 & 55.33 & 2.89 & 8.88\\
OOOPS & 4.48 & 70.57 & 3.11 & 6.44\\
PE-Spatial-L & 8.77 & 30.12 & 1.82 & 36.04\\
PaGeR & 4.18 & 83.98 & 84.94 & 1.56\\
PaGeR depth & 6.63 & 84.20 & 87.60 & 1.15\\
PaGeR normals & 7.14 & 85.52 & 88.78 & 3.05\\
PanDA-L & 5.76 & 68.51 & 12.54 & 3.79\\
PanoSAMic & 5.04 & 76.61 & 8.55 & 2.98\\
PanoVGGT & 2.99 & 77.65 & 80.12 & 2.10\\
Pixio-B & 3.77 & 82.87 & 11.05 & 1.56\\
Pixio-L & 3.79 & 78.52 & 9.54 & 0.41\\
ResNeXt-101 ($64\times4$d) & 7.03 & 45.38 & 3.53 & 15.92\\
SAM 3.1 & 10.28 & 56.16 & 1.77 & 11.65\\
STELLAR-L & 5.80 & 63.48 & 1.38 & 9.35\\
SigLIP2 NaFlex & 7.80 & 70.25 & 4.46 & 24.59\\
V-JEPA 2.1-L & 3.66 & 64.07 & 2.05 & 4.40\\
\quad + Shared-rotation JEPA ($R_T\!=\!R_S$) & 5.95 & 58.12 & 5.56 & 2.10\\
\quad + \textbf{360°-JEPA-C} & 38.65 & 19.47 & 1.41 & 41.46\\
VGGT-$\Omega$ 416 & 5.29 & 47.38 & 2.34 & 5.08\\
Web-DINO & 5.74 & 64.42 & 2.60 & 8.06\\
Web-MAE & 5.36 & 52.40 & \textbf{1.34} & 13.89\\
\bottomrule\end{tabular}\end{table*}

\subsection{Feature-Only Restoration}
\begin{table}[!htbp]\centering\footnotesize\caption{\textbf{Feature-only readout on PanoEnhance-10K ($1{,}000$ test panoramas per task, without RGB skip connections).}}\label{tab:panoenhance-features}
\setlength{\tabcolsep}{2.5pt}\begin{tabular}{llrrrr}\toprule Task & Encoder & PSNR & WS-PSNR & SSIM & WS-SSIM\\\midrule
Rain & Input & 22.61 & 20.97 & 0.8556 & 0.8079\\
 & DINOv3-L & 21.09 & 20.97 & 0.7016 & 0.6628\\
 & EquiSSL & 19.05 & 18.81 & 0.6785 & 0.6363\\
 & MTPano-85k Final & 21.10 & 20.97 & 0.7024 & 0.6631\\
 & 360°-JEPA-P & 21.41 & 21.27 & 0.7041 & 0.6651\\\midrule
Fog & Input & 12.39 & 11.12 & 0.7546 & 0.7027\\
 & DINOv3-L & 20.22 & 19.98 & 0.6928 & 0.6530\\
 & EquiSSL & 15.53 & 14.98 & 0.6462 & 0.6026\\
 & MTPano-85k Final & 20.21 & 19.97 & 0.6927 & 0.6525\\
 & 360°-JEPA-P & 20.35 & 20.12 & 0.6952 & 0.6553\\\midrule
Camera noise & Input & 29.85 & 29.62 & 0.8212 & 0.8243\\
 & DINOv3-L & 21.39 & 21.21 & 0.7064 & 0.6668\\
 & EquiSSL & 19.82 & 19.66 & 0.6875 & 0.6472\\
 & MTPano-85k Final & 21.65 & 21.46 & 0.7080 & 0.6688\\
 & 360°-JEPA-P & 21.81 & 21.63 & 0.7100 & 0.6705\\
\bottomrule\end{tabular}\end{table}

\subsection{External Checkpoint Scene, Surface-Normal, and Pose Readouts}
We benchmark 26 external released checkpoints—spanning autoregressive (AIM \citep{aim}, AIMv2 \citep{aimv2}, NEPA \citep{nepa}), contrastive and self-distilled (C-RADIOv4 \citep{cradiov4}, SigLIP2 NaFlex \citep{siglip2}, Web-DINO \citep{webssl}, Pixio \citep{pixio}, PE-Spatial \citep{pespatial}, KoPE \citep{kope}, ALPS \citep{alps}), predictive (DSeq-JEPA \citep{dseqjepa}, LeVLJEPA \citep{levljepa}, STELLAR \citep{stellar}, Web-MAE \citep{webssl}), and panoramic models (MTPano \citep{mtpano}, PaGeR six-face encoders \citep{pager}, PanoSAMic half-turn views \citep{panosamic}, OOOPS side adapter \citep{ooops}, DAP \citep{dap}, PanDA-L \citep{panda360}, and PanoVGGT \citep{panovggt}; $141$ and $216$ of our $373$ Area~5 test panoramas appear in PanoVGGT's published validation and test indices and $0$ in its training index). V-JEPA-initialized 360°-JEPA-C reaches rotated mIoU comparable to unadapted DINOv3-L ($46.13$ vs.\ DINOv3-L's $46.08$), and reaches $38.65$ polar mIoU compared with $19.72$ for DINOv3-L and $15.00$ for MTPano-140k (Table~\ref{tab:repbench39}).

\begin{table*}[tbp]\centering\footnotesize\setlength{\tabcolsep}{4pt}
	\caption{\textbf{Segmentation, linear depth, surface normals, room classification, and pose across 26 external released checkpoints alongside 360°-JEPA-C (V-JEPA 2.1-L).}}
	\begin{tabular}{lrrrrrr}\toprule
		Checkpoint & Upright $\uparrow$ & Rotated $\uparrow$ & $\delta_1$ $\uparrow$ & Normal MAE ($^\circ$) $\downarrow$ & Scene top-1 $\uparrow$ & PCK@.10 $\uparrow$\\\midrule
		MTPano-140k & 52.68 & 46.05 & 80.29 & 25.00 & 87.13 & 79.40\\
		360°-JEPA-C (V-JEPA 2.1-L) & 47.85 & 46.13 & 76.82 & 28.99 & 88.20 & 77.42\\
		AIM-600M & 29.49 & 18.42 & 47.98 & 34.58 & 71.31 & 67.00\\
		AIMv2-L & 31.20 & 18.42 & 49.83 & 39.60 & 82.84 & 69.23\\
		ALPS-B & 37.87 & 24.29 & 44.79 & 34.00 & 85.52 & 70.97\\
		C-RADIOv4-SO400M & 51.54 & 44.75 & 74.65 & 28.75 & 87.13 & 76.18\\
		DAP & 46.14 & 32.51 & 76.71 & 27.39 & 83.91 & 78.41\\
		DINOv3-L & 51.00 & 46.08 & 67.25 & 28.66 & 84.99 & 77.42\\
		DSeq-JEPA-B & 30.98 & 18.86 & 50.40 & 34.02 & 83.65 & 69.73\\
		KoPE-L & 39.71 & 26.57 & 60.58 & 33.68 & 86.86 & 72.46\\
		LeVLJEPA-B & 34.88 & 22.43 & 54.68 & 34.72 & 82.84 & 74.94\\
		MTPano-408k & 52.86 & 44.83 & 80.64 & 25.32 & 86.33 & 78.41\\
		NEPA-L & 7.01 & 6.04 & 37.13 & 73.95 & 62.20 & 63.77\\
		OOOPS & 33.05 & 21.62 & 53.84 & 34.19 & 83.38 & 76.43\\
		PE-Spatial-L & 44.61 & 35.24 & 52.84 & 38.43 & 81.23 & 72.46\\
		PaGeR & 27.16 & 18.12 & 13.63 & 23.91 & 66.49 & 75.43\\
		PaGeR depth & 27.73 & 19.25 & 34.16 & 24.88 & 56.57 & 75.68\\
		PaGeR normals & 26.20 & 17.37 & 3.25 & 23.70 & 64.88 & 70.47\\
		PanDA-L & 46.80 & 35.43 & 83.86 & 27.88 & 84.18 & 76.43\\
		PanoSAMic & 44.39 & 26.94 & 42.31 & 39.15 & 83.65 & 74.44\\
		PanoVGGT & 40.38 & 25.95 & 87.11 & 25.07 & 84.72 & 77.92\\
		Pixio-B & 40.42 & 23.76 & 65.72 & 29.93 & 84.18 & 75.43\\
		Pixio-L & 44.30 & 28.45 & 77.51 & 29.36 & 84.45 & 75.93\\
		STELLAR-L & 30.17 & 18.38 & 57.13 & 34.24 & 82.04 & 72.95\\
		SigLIP2 NaFlex & 40.39 & 30.62 & 59.61 & 34.33 & 85.25 & 74.94\\
		Web-DINO & 44.44 & 31.32 & 65.97 & 28.70 & 86.60 & 74.69\\
		Web-MAE & 32.13 & 19.58 & 54.95 & 32.76 & 81.77 & 67.99\\
		\bottomrule\end{tabular}\end{table*}

\paragraph{Surface normals.}
Each head is fitted independently on the same 1,000 training images. Table~\ref{tab:normal-reference} reports epoch-eight results on 141,488,254 valid pixels from the 373 Area~5 panoramas. The two 85k initialization-study checkpoints are reported separately from the DINOv3-L factorial pair.

\begin{table*}[tbp]\centering\footnotesize\setlength{\tabcolsep}{4pt}
\caption{\textbf{Frozen linear surface-normal readouts on Stanford2D3D Area~5.} Mean, median, and RMSE angular errors are in degrees; threshold columns report the percentage of valid pixels within the indicated angle.}\label{tab:normal-reference}
\begin{tabular}{lrrrrrr}\toprule
Checkpoint & Mean $\downarrow$ & Median $\downarrow$ & RMSE $\downarrow$ & $<11.25^\circ$ $\uparrow$ & $<22.5^\circ$ $\uparrow$ & $<30^\circ$ $\uparrow$\\\midrule
DINOv3-L + 360°-JEPA-P & 27.73 & 20.25 & 35.83 & 27.85 & 53.91 & 64.79\\
DINOv3-L + 360°-JEPA-C & 26.83 & 19.29 & 34.97 & 29.65 & 55.73 & 66.37\\
MTPano-140k (host) & 25.00 & 17.24 & 33.58 & 35.38 & 59.29 & 69.23\\
\quad + \textbf{360°-JEPA-C} & 24.76 & 16.68 & 33.49 & \textbf{36.42} & 60.19 & 69.77\\
MTPano-408k (host) & 25.32 & 17.56 & 33.58 & 33.42 & 58.85 & 69.03\\
\quad + \textbf{360°-JEPA-C} & \textbf{24.61} & \textbf{16.60} & \textbf{33.07} & 35.93 & \textbf{60.52} & \textbf{70.27}\\
V-JEPA 2.1-L + 360°-JEPA-C & 28.99 & 22.60 & 36.90 & 24.85 & 49.83 & 61.79\\
DINOv3-L + 360°-JEPA-C (init.\ study) & 27.20 & 19.67 & 35.36 & 29.12 & 55.03 & 65.69\\
DINOv3-L + 360°-JEPA-P (Frozen Gram) & 27.83 & 20.37 & 35.96 & 28.00 & 53.70 & 64.60\\
\bottomrule\end{tabular}\end{table*}

For the three-seed Frozen-Gram 360°-JEPA-P replication, the eight-epoch linear probes give mean normal errors of $27.83^\circ$, $28.13^\circ$, and $27.88^\circ$ across seeds 42, 43, and 44, with corresponding depth $\delta_1$ of $76.42\%$, $77.50\%$, and $76.97\%$. Linear depth probing at seed 42 gives $76.43\%$ $\delta_1$, $0.3026$ RMSE, and $0.1726$ AbsRel for Frozen-Gram 360°-JEPA-P, versus $80.29\%$, $0.2772$, and $0.1485$ for unadapted MTPano-140k.

\subsection{Effect of Longitude-Periodic Instance Readouts}
The ERP seam introduces an artificial discontinuity for conventional planar instance readouts. A chair spanning the first and last columns can occupy a narrow longitude interval while its planar bounding box spans the image width. Table~\ref{tab:wrap-pair} compares planar and periodic readouts across representative encoders. For a controlled comparison on 360°-JEPA-P, we rescore the original planar head against the periodic ground truth. Under identical periodic annotations and scoring, the periodic readout increases seam-crossing recall from 26.73\% to 67.26\% (151 to 380 of 565 instances), while non-seam recall remains comparable (39.24\% to 38.70\%; 3,990 to 3,935 of 10,168 instances). We therefore use longitude-periodic readouts for both instance tracks in 360RepBench.
\begin{table*}[tbp]\centering\footnotesize\setlength{\tabcolsep}{4pt}
\caption{\textbf{Effect of longitude-periodic instance readouts.} Top: planar and periodic instance evaluation across representative frozen encoders, using their respective box definitions and IoU rules. Bottom: a controlled comparison on 360°-JEPA-P under identical periodic annotations and scoring. Seam R50 and Other R50 denote recall at IoU 0.50 for seam-crossing and non-seam instances, respectively. Group AP summaries report mean $\pm$ sample SD over three adaptation seeds.}\label{tab:wrap-pair}
\begin{tabular}{lrrrr}\toprule
Encoder & Planar Box AP & Periodic Box AP & Planar Mask AP & Periodic Mask AP\\\midrule
DINOv3-L & 15.81 & 17.31 & 12.28 & 13.61\\
MTPano-85k E1 & 17.52 & 18.47 & 13.58 & 14.67\\
MTPano-140k & 17.68 & 19.10 & 13.96 & 15.23\\
C-RADIOv4-SO400M & 19.70 & 21.09 & 14.92 & 16.47\\
360°-JEPA-P & $16.11\pm0.15$ & $17.11\pm0.09$ & $12.55\pm0.30$ & $13.68\pm0.23$\\
360°-JEPA-C & $16.01\pm0.48$ & $17.38\pm0.16$ & $12.48\pm0.12$ & $13.77\pm0.14$\\\bottomrule
\end{tabular}
\par\smallskip
\begin{tabular}{lrrrrrrrr}\toprule
Readout & Box AP & AP50 & AP75 & Mask AP & AP50 & AP75 & Seam R50 & Other R50\\\midrule
Planar, rescored & 14.91 & 29.31 & 13.95 & 12.69 & 24.64 & 11.45 & 26.73 & 39.24\\
Periodic & 17.01 & 32.14 & 16.38 & 13.50 & 25.46 & 12.69 & 67.26 & 38.70\\\bottomrule
\end{tabular}\end{table*}

\section{Design and Adaptation Details}\label{sec:design-details}
\subsection{Design Choices}\label{sec:ablation}
Appendices~\ref{sec:design-details}--\ref{sec:further-studies} examine resolution, seam handling, auxiliary targets, and optimization schedules. Raising teacher resolution from $256\times512$ to $384\times768$ adds $+4.10\pm1.33$ depth $\delta_1$ points across three paired seeds, driven by denser teacher grids rather than source pixel detail. Solid-angle weighting and half-turn seam randomization provide modest gains ($+0.94$ upright mIoU for seam shifting), whereas pairwise feature differences or context-gain residuals trade off semantic or scene accuracy for isolated depth gains. Over multi-epoch schedules, constant $2\times10^{-5}$ encoder learning rates eventually degrade transfer, while conservative rates ($5\times10^{-7}$ on DINOv3-L) improve monotonically through 10 epochs ($52.13$ upright / $51.51$ rotated mIoU).
\paragraph{Teacher longitudinal seam randomization.}
A $180^\circ$ longitudinal shift relocates the $\lambda=\pm\pi$ ERP seam while preserving exact patch correspondences. Shifting half ($16$ of $32$) of the teacher inputs per update by half a panorama and inverting the shift on the teacher grid prior to target interpolation requires no extra forward passes. In Table~\ref{tab:teacherchoices}, sampling one shifted teacher view raises upright mIoU from $47.99$ to $48.93$ ($+0.94$) and rotated mIoU from $46.16$ to $47.01$ ($+0.85$), while maintaining room recognition ($88.20\%$) and pose ($77.67\%$).

\paragraph{Teacher resolution and grid density.}
Holding the $256\times512$ student fixed, increasing native teacher resolution from $256\times512$ to $384\times768$ raises depth $\delta_1$ from $72.46\%$ to $77.25\%$ and rotated mIoU from $45.29$ to $46.13$ (Table~\ref{tab:teacherres}), adding $+4.10\pm1.33$ depth points across paired seeds 42, 43, and 44. To separate source pixel detail from token-grid density ($24\times48$ vs.\ $16\times32$), we compare native $384\times768$ teacher inputs against bicubic upsampling of the $256\times512$ student raster (Table~\ref{tab:largecontrols}). Across the three paired seeds, native minus upsampled inputs change upright mIoU by $+0.29\pm0.02$, rotated mIoU by $+0.18\pm0.23$, and depth $\delta_1$ by $-0.53\pm0.81$, showing that the depth gain persists even when high-frequency pixels are interpolated (further increasing native resolution to $512\times1024$ yields $47.60$ upright, $45.97$ rotated, and $77.06\%$ depth).

\begin{table}[!htbp]
	\caption{\textbf{Teacher resolution ablation at fixed $256\times512$ student input (ViT-L).} Top pair uses 8 GPUs; lower three rows use 4 GPUs. \emph{Upsampled} bicubically resizes the $256\times512$ source raster.}\label{tab:teacherres}
	\centering\small\setlength{\tabcolsep}{3.5pt}
	\begin{tabular}{lrrr}\toprule
		Teacher & Upright & Rotated & $\delta_1$\\\midrule
		Native $256\times512$ & 47.20 & 45.29 & 72.46\\
		Native $384\times768$ & 47.90 & 46.13 & 77.25\\\midrule
		Native $384\times768$ (4 GPUs) & 47.85 & 46.13 & 76.82\\
		Native $512\times1024$ & 47.60 & 45.97 & 77.06\\
		Upsampled $384\times768$ & 47.53 & 46.20 & 76.75\\
		\bottomrule\end{tabular}
\end{table}

\paragraph{Solid-angle weighting and auxiliary predictive constraints.}
Weighting student sites by solid angle ($w_i=\cos\phi_i$) rather than uniform averaging adds $+0.30$ upright mIoU, $+0.16$ rotated mIoU, and $+1.05$ depth $\delta_1$ points on average across three paired ViT-L runs (with one pair declining slightly on all three), motivating solid-angle aggregation while showing that target-frame selection has a much larger effect. Adding a pairwise feature-difference loss (weight $0.25$) raises depth $\delta_1$ by $+1.21$ points on ViT-B and $+0.88$ on ViT-L, while changing rotated mIoU by $-0.02$ and $-0.25$ and room Top-1 by $-0.54$ (Table~\ref{tab:largecontrols}). Across three paired seeds, distant pairwise differences add $+1.88$ depth points with $-0.19$ rotated mIoU, whereas context-gain heads trade substantial segmentation and scene accuracy for depth (Appendix~\ref{sec:auxiliary}). We therefore retain a single dense prediction loss by default.

\subsection{Adaptation Budget and Efficiency}\label{sec:scaling}
\paragraph{Optimization schedules across epochs.}
Because both student and teacher evolve during continuation, training loss alone does not indicate optimal transfer duration. Under a constant $2\times10^{-5}$ encoder learning rate, transfer degrades between epochs 5 and 20, ending at $38.92$ rotated mIoU ($37.46$ with cosine and layer-wise decay; Table~\ref{tab:scale}, Table~\ref{tab:kmrates}). Reducing the encoder rate tenfold ($2\times10^{-6}$) eliminates this drop, reaching $45.94$ rotated mIoU ($76.18\%$ depth) at epoch 5 and $46.48$ ($78.14\%$ depth) at epoch 10; uniform $5\times10^{-6}$ reaches $46.72$ rotated mIoU ($74.69\%$ depth) at epoch 5, and $0.75\times$ layer decay from $2\times10^{-5}$ yields $44.10$ and $76.98\%$ (predictor LR fixed at $10^{-4}$).

\begin{table*}[tbp]
	\caption{\textbf{Epoch checkpoints on 85k panoramas.} Each block lists upright mIoU (U), rotated mIoU (R), and depth $\delta_1$ across separate runs (\emph{Long}: constant-rate 20-epoch schedule; \emph{Short}: separate 2-epoch run; \emph{MTP}: controlled MTPano reproduction). Separate runs are not joined into a single curve; one-pass baselines appear in Table~\ref{tab:budget}. N/A indicates an epoch beyond the run's training budget. A dash indicates that no evaluation result is available for that checkpoint.}\label{tab:scale}
	\centering\footnotesize\setlength{\tabcolsep}{4pt}
	\begin{tabular}{lrrrrrrrrrr}\toprule
		Epoch & Updates & Long U & Long R & Long $\delta_1$ & Short U & Short R & Short $\delta_1$ & MTP U & MTP R & MTP $\delta_1$\\\midrule
		1 & 2,656 & -- & -- & -- & 48.05 & 46.30 & 76.71 & 52.63 & 47.41 & 77.61\\
		2 & 5,312 & -- & -- & -- & 48.09 & 46.67 & 74.50 & -- & -- & --\\
		5 & 13,280 & 46.70 & 45.39 & 67.24 & N/A & N/A & N/A & 52.48 & 46.98 & 75.94\\
		10 & 26,560 & 42.47 & 39.68 & 66.36 & N/A & N/A & N/A & 52.48 & 46.20 & 73.74\\
		15 & 39,840 & 41.42 & 38.85 & 65.90 & N/A & N/A & N/A & 52.56 & 46.19 & 72.37\\
		20 & 53,120 & 40.79 & 38.92 & 67.73 & N/A & N/A & N/A & -- & -- & --\\
		\bottomrule\end{tabular}
\end{table*}

\paragraph{Distinct panoramas versus repeated passes.}
At $5{,}314$ fixed updates ($\approx170\mathrm{k}$ presentations) on ViT-B, replacing repeated passes over $17\mathrm{k}$ panoramas with two passes over $85\mathrm{k}$ raises zero-shot Stanford-head transfer by $+0.28$ mIoU across $250$ held-out Structured3D buildings (doors $+3.51$, windows $-2.04$) and $+0.57$ across $11$ Matterport3D buildings (sign-invariant to dropping any single building). On ViT-L, expanding one pass from $85\mathrm{k}$ to $140\mathrm{k}$ panoramas (increasing both inventory and updates) changes rotated mIoU from $46.13$ to $46.06$ and depth $\delta_1$ from $77.25\%$ to $73.57\%$.

\paragraph{Adaptation resources and inference parity.}
On one RTX PRO 6000 GPU, a single $85\mathrm{k}$ pass ($2{,}656$ updates, global batch 32) of our native-teacher ViT-L takes $1{,}478.43\,\mathrm{s}$ ($0.411$ GPU-hours) and $10.09\,\mathrm{GiB}$ peak memory ($23.15\,\mathrm{min}$ and $10.17\,\mathrm{GiB}$ for shared rotation), while 4-GPU runs take $1.69$--$1.74$ GPU-hours across seeds ($1.737$ at seed 42; Table~\ref{tab:cost}). After discarding the teacher and predictor, the deployed $304.68\mathrm{M}$-parameter ViT-L matches its starting encoder exactly in forward operations: at batch 1 on an A100-SXM4-80GB (\texttt{bfloat16}), both execute $335.81$ GFLOPs with median forward times of $50.53\,\mathrm{ms}$ and $50.93\,\mathrm{ms}$.

\begin{table*}[tbp]
	\caption{\textbf{Measured adaptation-loop resources and student inference FLOPs.} Adaptation GPU-hours exclude upstream pretraining and downstream probing. A dash indicates an unavailable measurement. Zero pseudo-label GPU-hours means that the method requires no pseudo-label generation.}\label{tab:cost}
	\centering\footnotesize\setlength{\tabcolsep}{4pt}
	\begin{tabular}{lrrrrrr}\toprule
		Run & Images seen & Updates & GPU-h & Peak GiB & Pseudo-label GPU-h & Inference GFLOPs\\\midrule
		360°-JEPA-L (one GPU) & 84,992 & 2,656 & 0.411 & 10.09 & 0 & 335.81\\
		360°-JEPA-L (four GPUs) & 84,992 & 2,656 & 1.737 & -- & 0 & 335.81\\
		MTPano-L reproduction (8 RTX PRO 6000) & 84,992 & 2,656 & 7.87 & 76.46 & 173.91 & --\\
		\bottomrule\end{tabular}
\end{table*}

\paragraph{Hardware and first-use costs.} GPU-hours distinguish main-loop training, warm-up, and the estimated cost of generating the pseudo-labels.
\begin{table*}[tbp]\centering\footnotesize\setlength{\tabcolsep}{4.5pt}\caption{\textbf{End-to-end first-use adaptation GPU-hours and peak per-GPU memory across $1\times$/$8\times$ RTX PRO 6000 and $4\times$ A100 nodes ($84{,}992$ presentations, $2{,}656$ main-loop updates).} Single-GPU $1\times$ RTX PRO 6000 peak VRAM for ViT-L is $10.09\,\mathrm{GiB}$ (Table~\ref{tab:cost}).}\label{tab:e4-hw}\begin{tabular}{llrrrrr}\toprule
		Adaptation run & Hardware & Main loop & Warm-up & Pseudo-labels (est.) & First-use total & Peak GiB\\\midrule
		MTPano-85k (32-view specialist distillation) & $8\times$ RTX PRO 6000 & 7.87 & 2.37 & 173.91 & 184.15 & 76.46\\
		\textbf{360°-JEPA-C} (DINOv3-L) & $8\times$ RTX PRO 6000 & 1.51 & \textbf{0.00} & \textbf{0.00} & 1.51 & 10.09$^*$\\
		\textbf{360°-JEPA-C} (DINOv3-L / V-JEPA-L, 1 GPU) & $1\times$ RTX PRO 6000 & \textbf{0.411} & \textbf{0.00} & \textbf{0.00} & \textbf{0.411} & 10.09\\
		\textbf{360°-JEPA-P} (DINOv3-L) & $4\times$ A100 & 1.31 & \textbf{0.00} & \textbf{0.00} & 1.31 & 9.06\\
		\textbf{360°-JEPA-C} (DINOv3-L) & $4\times$ A100 & 1.22 & \textbf{0.00} & \textbf{0.00} & 1.22 & \textbf{8.34}\\
		\textbf{360°-JEPA-C} (V-JEPA 2.1-L) & $4\times$ A100 & 1.74 & \textbf{0.00} & \textbf{0.00} & 1.74 & --\\
		\bottomrule\end{tabular}\end{table*}

\section{Released-Model Comparisons and Full Metrics}\label{sec:external}
Tables~\ref{tab:largecontrols}--\ref{tab:released} report additional frozen readouts for unadapted initializations, one-pass adaptations, paired native-versus-upsampled teacher runs, and published MTPano checkpoints ($140\mathrm{k}$ and $408\mathrm{k}$). In the ViT-B benchmark (Table~\ref{tab:released}), DINOv2-B achieves strong room recognition ($88.20\%$), DINOv3-B leads upright segmentation ($48.06$), and one pass of same-frame panoramic distillation raises DINOv3-B rotated mIoU from $38.85$ to $43.97$ and depth $\delta_1$ from $63.96\%$ to $68.78\%$.

\begin{table*}[tbp]
\caption{\textbf{Additional ViT-L frozen evaluations.} \emph{Top:} Unadapted initializations. \emph{Middle:} One-pass adaptations at seed 42. \emph{Bottom:} Paired training seeds comparing native $384\times768$ versus bicubically upsampled $384\times768$ teacher inputs at fixed $24\times48$ grid density.}\label{tab:largecontrols}
\centering\footnotesize\setlength{\tabcolsep}{5pt}
\begin{tabular}{lrrrrr}\toprule
Encoder or teacher input & Upright & Rotated & Depth & Top-1 & PCK@.10\\\midrule
Random ViT-L/16 & 12.26 & 8.76 & 39.04 & 69.17 & 65.01\\
MAE-L & 33.52 & 19.71 & 53.94 & 82.31 & 69.23\\
DINOv2-L & 45.71 & 36.31 & 62.52 & 86.86 & 77.92\\\midrule
DINOv3-L distillation & 51.37 & 50.90 & 73.96 & 84.99 & 77.17\\
360°-JEPA-L & 47.85 & 46.13 & 76.82 & 88.20 & 77.42\\
360°-JEPA-L + feature differences & 47.50 & 45.88 & 77.70 & 87.67 & 76.67\\\midrule
Native, seed 42 & 47.85 & 46.13 & 76.82 & 88.20 & 77.42\\
Upsampled, seed 42 & 47.53 & 46.20 & 76.75 & 87.67 & 77.67\\
Native, seed 43 & 48.10 & 46.71 & 73.47 & 88.20 & 76.92\\
Upsampled, seed 43 & 47.82 & 46.34 & 73.68 & 89.28 & 77.42\\
Native, seed 44 & 48.60 & 47.25 & 72.90 & 88.20 & 77.92\\
Upsampled, seed 44 & 48.33 & 47.01 & 74.35 & 88.47 & 77.42\\
\bottomrule\end{tabular}\end{table*}

\begin{table*}[tbp]
	\caption{\textbf{Frozen transfer endpoint for V-JEPA-initialized 360°-JEPA-L (one pass).}}\label{tab:readouts}
	\centering\footnotesize\setlength{\tabcolsep}{4pt}
	\begin{tabular}{lrrrrrrr}\toprule
		Model & Upright & Rotated & $\delta_1$ & RMSE & AbsRel & Top-1 & PCK@.10\\\midrule
		360°-JEPA-L & 47.85 & 46.13 & 76.82 & 0.2962 & 0.1739 & 88.20 & 77.42\\
		\bottomrule\end{tabular}
\end{table*}

\begin{table*}[tbp]
	\caption{\textbf{Published MTPano host weights (140k and 408k) before and after one unlabeled pass of 360°-JEPA-C.}}\label{tab:external}
	\centering\footnotesize\setlength{\tabcolsep}{4pt}
	\begin{tabular}{lrrrrrrr}\toprule
		Encoder & Upright & Rotated & $\delta_1$ & RMSE & AbsRel & Top-1 & PCK@.10\\\midrule
		MTPano-140k (host) & 52.68 & 46.05 & 80.29 & 0.2772 & 0.1485 & 87.13 & 79.40\\
		\quad + \textbf{360°-JEPA-C} (one pass) & \textbf{53.19} & \textbf{51.82} & \textbf{84.09} & \textbf{0.2617} & \textbf{0.1379} & 86.86 & 79.16\\
		MTPano-408k (host) & 52.86 & 44.83 & 80.64 & 0.2739 & 0.1456 & 86.33 & 78.41\\
		\quad + \textbf{360°-JEPA-C} (one pass) & 53.08 & 50.92 & 81.05 & 0.2647 & \textbf{0.1453} & 85.79 & 78.66\\
		\bottomrule\end{tabular}
\end{table*}

\begin{table*}[tbp]
	\caption{\textbf{Frozen Base-scale (and I-JEPA-H) checkpoints alongside one-pass DINOv3-B panoramic distillation.}}\label{tab:released}
	\centering\footnotesize
	\begin{tabular}{lrrrrr}\toprule
		Encoder / objective & Upright & Rotated & Depth $\delta_1$ & Room & PCK@.10\\\midrule
		Random initialization & 11.15 & 8.33 & 36.95 & 66.76 & 63.03\\
		MAE-B & 30.50 & 18.37 & 53.65 & 80.70 & 65.51\\
		iBOT-B & 36.67 & 23.23 & 55.58 & 85.25 & 75.68\\
		DINO-B & 34.29 & 21.72 & 53.81 & 81.77 & 73.45\\
		DINOv2-B & 43.21 & 31.09 & 64.99 & 88.20 & 76.67\\
		I-JEPA-H & 27.96 & 15.08 & 53.60 & 80.70 & 75.93\\
		DINOv3-B & 48.06 & 38.85 & 63.96 & 83.91 & 76.18\\
		DINOv3-B + panoramic distillation & 48.14 & 43.97 & 68.78 & 86.06 & 75.43\\
		V-JEPA 2.1-B & 39.91 & 25.12 & 65.39 & 83.38 & 76.18\\
		\bottomrule\end{tabular}
\end{table*}

\section{Additional Predictive Objective Studies}\label{sec:auxiliary}
\subsection{Short-Budget Geometry, Relational Targets, and Seam Studies}
\begin{table*}[tbp]
	\caption{\textbf{Matched 17k ViT-B task-geometry study (one pass, $532$ updates).} Each run keeps $256$ visible sites and supervises $128$ hidden sites plus visible sites on $256\times512$ ERP (cross-projection encodes visible perspective cube faces independently).}\label{tab:geometry}
	\centering\footnotesize\setlength{\tabcolsep}{4pt}
	\begin{tabular}{lrrrrrr}\toprule
		Prediction task & Upright & Rotated & $\delta_1$ & RMSE (m) & Top-1 & PCK@.10\\\midrule
		Vanilla JEPA & 40.88 & 26.51 & 66.33 & 0.68 & 83.91 & 70.72\\
		Dense cross-rotation & 41.67 & 36.02 & 57.92 & 0.72 & 84.18 & 75.19\\
		Spherical context & 40.72 & 26.14 & 66.28 & 0.68 & 83.65 & 70.97\\
		Near extrapolation & 40.67 & 25.40 & 63.36 & 0.70 & 83.11 & 71.46\\
		Far extrapolation & 39.97 & 24.57 & 62.50 & 0.71 & 83.65 & 70.72\\
		Cross-projection & 38.27 & 23.86 & 66.14 & 0.72 & 83.65 & 73.70\\
		\bottomrule\end{tabular}
\end{table*}

\paragraph{Pairwise feature-difference targets.}
Adding an auxiliary pairwise feature-difference loss (weight $0.25$) improves depth $\delta_1$ across all tested angular ray separations without favoring a unique pair distance (Table~\ref{tab:angular}). Across seeds 42, 43, and 44, adjacent and re-paired differences raise depth $\delta_1$ by $+1.24\pm0.80$ and $+1.88\pm0.86$ points while changing rotated mIoU by $-0.13$ and $-0.19$.

\begin{table}[!htbp]
	\caption{\textbf{Angular separation of paired rays in the auxiliary feature-difference target (ViT-L).} Angles specify paired target rays rather than camera tilt.}\label{tab:angular}
	\centering\footnotesize
	\setlength{\tabcolsep}{2.5pt}\begin{tabular}{lrrrrr}\toprule
		Target & Upright & Rotated & $\delta_1$ & AbsRel & PCK@.10\\\midrule
		Absolute only & 47.93 & 46.20 & 76.69 & 0.1729 & 77.67\\
		10$^\circ$ & 47.95 & 46.24 & 77.70 & 0.1729 & 77.42\\
		45$^\circ$ & 48.10 & 46.33 & 77.56 & 0.1726 & 77.42\\
		90$^\circ$ & 47.70 & 46.11 & 77.40 & 0.1763 & 76.92\\
		135$^\circ$ & 47.55 & 45.90 & 77.02 & 0.1794 & 77.17\\
		175$^\circ$ & 47.83 & 46.16 & 77.09 & 0.1775 & 76.67\\
		Mixed ranges & 47.78 & 46.03 & 77.57 & 0.1754 & 76.92\\
		\bottomrule\end{tabular}
\end{table}

\paragraph{Residual, multi-frame, and regularizer controls.}
In same-frame controls on ViT-L ($85\mathrm{k}$, $2{,}656$ updates; Table~\ref{tab:relcontrols}), alternative relational targets reach at most $35.54$ rotated mIoU (aligned vs.\ shuffled context differences give $35.40$ vs.\ $35.31$). Under cross-rotation, combining two teacher frames yields $44.04$ (equal weights) and $44.23$ (latitude weights) rotated mIoU versus $46.13$ for a single teacher frame. Predicting full-sphere minus hemisphere \emph{context-gain} residuals raises depth $\delta_1$ from $76.74\%$ to $78.85\%$ but reduces rotated mIoU ($46.14\to41.75$) and scene Top-1 ($88.47\%\to81.77\%$), whereas a matched auxiliary absolute-feature head retains $78.51\%$ depth and $45.71$ rotated mIoU. Adding prototype distillation to ViT-L regression raises room Top-1 ($88.47\%\to89.54\%$) while reducing rotated mIoU ($46.14\to44.10$). In a $100\mathrm{k}$-image shared-weight detached experiment, ordinary and spherical SIGReg \citep{panoExtraLeJEPA} yield $60.55\%$ and $62.56\%$ depth $\delta_1$ versus $68.82\%$ without regularization, while backpropagating into a shared target without regularization reduces rotated mIoU to $2.30$.

\begin{table*}[tbp]\caption{\textbf{Target construction controls on ViT-L (85k panoramas, 4 GPUs, $2{,}656$ updates).} Upper block predicts in a shared frame; lower block transports targets across frames.}\label{tab:relcontrols}
\centering\footnotesize\begin{tabular}{lrrrrrr}\toprule
Target construction & Upright & Rotated & $\delta_1$ & RMSE & AbsRel & Top-1\\\midrule
Same-frame point target & 45.55 & 35.21 & 73.45 & 0.3085 & 0.1806 & 86.06\\
Random pairs & 45.90 & 34.84 & 71.71 & 0.3123 & 0.1817 & 87.40\\
Ring pairs & 45.98 & 35.54 & 72.42 & 0.3122 & 0.1799 & 86.86\\
Aligned context difference & 45.46 & 35.40 & 71.76 & 0.3181 & 0.1855 & 86.86\\
Shuffled context difference & 45.39 & 35.31 & 72.28 & 0.3150 & 0.1865 & 86.86\\\midrule
Cross-rotation point target & 47.85 & 46.13 & 76.82 & 0.2962 & 0.1739 & 88.20\\
Four-point footprint & 47.79 & 45.81 & 76.17 & 0.2994 & 0.1747 & 88.47\\
Adjacent feature differences & 47.99 & 46.25 & 77.51 & 0.2960 & 0.1741 & 87.94\\
Re-paired feature differences & 47.50 & 45.88 & 77.70 & 0.2948 & 0.1742 & 87.67\\
Two teacher frames, equal weights & 45.44 & 44.04 & 76.68 & 0.2991 & 0.1729 & 87.67\\
Two teacher frames, latitude weights & 45.82 & 44.23 & 76.23 & 0.3017 & 0.1748 & 87.94\\
Teacher latitude, aligned & 48.05 & 46.44 & 75.80 & 0.3023 & 0.1773 & 88.47\\
Teacher latitude, shifted & 47.91 & 46.16 & 77.00 & 0.2945 & 0.1732 & 88.47\\
\bottomrule\end{tabular}\end{table*}

\paragraph{Teacher field of view, seam diagnostics, and mask topology.}
Restricting supervision to a random $90^\circ$ viewport with a full-ERP teacher reduces rotated mIoU from $46.16$ to $45.20$ and depth $\delta_1$ from $77.60\%$ to $74.25\%$; rendering a perspective teacher for those rays further lowers rotated mIoU to $35.77$ and room Top-1 from $88.20\%$ to $66.76\%$ (Table~\ref{tab:teacherchoices}). Replacing visible absolute targets with feature differences lowers depth ($75.19\%$).

On unadapted V-JEPA ($64$ panoramas, $73{,}728$ patches), same-ray cosine across a half-turn is $0.811$ within $15^\circ$ of the seam versus $0.954$ at $75^\circ$--$90^\circ$; referenced against quarter-turn views on another $64$ images ($12{,}288$ near-seam sites), near-seam, two-view mean, and far-seam cosines are $0.836$, $0.949$, and $0.970$. Averaging two half-turn teacher views improves upright IoU on 12 of 13 classes (up to $+4.06$ on sofas; student near-seam cosine rises $0.946\to0.968$ while cross-image cosine moves $0.587\to0.603$, a net $+0.006$ margin shift). Sampling one shifted teacher view takes $49.0$ versus $63.8\,\mathrm{min}$ and adds $+0.94$ upright mIoU ($95\%$ room-bootstrap interval $[0.51,1.43]$ over $73$ rooms; adding longitude loss weighting shifts upright/rotated mIoU by $-0.65/-0.50$). In Table~\ref{tab:maskshape}, pooling all supervised sites in one solid-angle loss adds $+3.43$ rotated mIoU and $+6.39$ depth points over masked-only supervision, while substituting contiguous hemisphere masks on $20\%$ of samples changes upright mIoU by $+0.58$ (interval $[-0.02,1.32]$).

\begin{table*}[tbp]\caption{\textbf{Target and teacher field-of-view / seam variants (ViT-L, 85k, one pass).}}\label{tab:teacherchoices}
\centering\footnotesize\setlength{\tabcolsep}{3pt}\begin{tabular}{lrrrrrrr}\toprule
Variant & Upright & Rotated & $\delta_1$ & RMSE & AbsRel & Top-1 & PCK@.10\\\midrule
Dense baseline & 47.99 & 46.16 & 77.60 & 0.2941 & 0.1731 & 88.20 & 77.67\\
Sphere-centered target & 47.58 & 45.23 & 77.31 & 0.2929 & 0.1710 & 88.74 & 76.92\\
Interpolated target & 48.02 & 46.39 & 76.00 & 0.3004 & 0.1755 & 89.01 & 77.42\\
Masked difference, nearest visible anchor & 46.48 & 45.03 & 77.83 & 0.2956 & 0.1738 & 88.20 & 76.92\\
Masked difference, same-latitude pairing & 46.72 & 45.03 & 76.06 & 0.3021 & 0.1743 & 88.20 & 76.43\\
Absolute masked / relative visible & 47.67 & 45.45 & 75.19 & 0.3027 & 0.1800 & 88.74 & 77.42\\
Full ERP teacher, viewport loss & 47.85 & 45.20 & 74.25 & 0.2991 & 0.1891 & 88.20 & 77.67\\
Perspective teacher, viewport loss & 41.09 & 35.77 & 72.67 & 0.3104 & 0.1890 & 66.76 & 73.20\\
Two half-turn views, aligned average & 48.78 & 46.79 & 73.84 & 0.3033 & 0.1799 & 87.67 & 77.67\\
Two views, select farther from seam & 48.45 & 46.60 & 75.29 & 0.2994 & 0.1768 & 87.40 & 77.42\\
One sampled teacher view & 48.93 & 47.01 & 75.66 & 0.2994 & 0.1748 & 88.20 & 77.67\\
Sampled view + longitude weighting & 48.27 & 46.51 & 75.72 & 0.2988 & 0.1750 & 87.67 & 77.67\\
\bottomrule\end{tabular}\end{table*}

\begin{table*}[tbp]
\caption{\textbf{Visible-site supervision and context geometry on ViT-L.} Hemisphere rows replace four-block contexts on $20\%$ of samples.}\label{tab:maskshape}
\centering\footnotesize
\begin{tabular}{lrrrrr}\toprule
Context and prediction target & Upright & Rotated & $\delta_1$ & Room & PCK@.05\\\midrule
Four blocks, masked + 0.5 visible loss & 47.99 & 46.16 & 77.60 & 88.20 & 47.39\\
Add feature differences & 47.65 & 45.96 & 77.14 & 88.47 & 47.39\\
Include hemisphere contexts & 48.57 & 46.34 & 77.06 & 87.67 & 47.89\\
Hemisphere contexts + differences & 47.91 & 46.26 & 76.34 & 88.47 & 48.64\\
Four blocks, masked sites only & 46.68 & 42.97 & 70.51 & 88.74 & 49.38\\
Four blocks, joint all-site loss & 47.69 & 46.40 & 76.90 & 87.94 & 48.39\\
\bottomrule\end{tabular}
\end{table*}

\subsection{Schedule, Loss-Weight, Latitude, and Extrapolation Controls}
Tables~\ref{tab:kmrates}--\ref{tab:unseenrot} report learning-rate schedules on V-JEPA-L, visible-loss weight $\lambda$ sweeps ($+3.39$ rotated mIoU from $\lambda=0$ to $0.5$, and $+0.15$ more at $\lambda=1.0$), ViT-L latitude-grouped encoder agreement across $12$ checkpoints (cross-frame prediction raises polar $60^\circ$--$90^\circ$ cosine from $0.704$ to $0.827$ on DINOv3-P and $0.732$ to $0.882$ on DINOv3-C, with opposite-meridian margins $0.423$ and $0.392$), and rotation extrapolation to $135^\circ$ and $180^\circ$ when trained with maximum angle $90^\circ$.

\begin{table*}[tbp]\caption{\textbf{Encoder learning-rate schedules on V-JEPA-initialized ViT-L (85k panoramas).}}\label{tab:kmrates}
\centering\footnotesize\setlength{\tabcolsep}{4pt}\begin{tabular}{lrrrrrrrr}\toprule
Encoder schedule & Epoch & Upright & Rotated & $\delta_1$ & RMSE & AbsRel & Top-1 & PCK@.10\\\midrule
Uniform $2\times10^{-5}$ & 5 & 46.70 & 45.39 & 67.24 & 0.3147 & 0.1948 & 83.65 & 76.67\\
Uniform $2\times10^{-5}$ & 10 & 42.47 & 39.68 & 66.36 & 0.3301 & 0.2131 & 81.50 & 76.18\\
Uniform $2\times10^{-5}$ & 15 & 41.42 & 38.85 & 65.90 & 0.3391 & 0.2139 & 83.38 & 75.93\\
Uniform $2\times10^{-5}$ & 20 & 40.79 & 38.92 & 67.73 & 0.3278 & 0.2245 & 79.09 & 74.44\\
Cosine + layer decay & 5 & 46.19 & 44.78 & 58.60 & 0.3422 & 0.2140 & 83.65 & 77.17\\
Cosine + layer decay & 10 & 43.43 & 41.27 & 56.05 & 0.3565 & 0.2270 & 81.23 & 75.43\\
Cosine + layer decay & 15 & 40.61 & 37.76 & 51.15 & 0.3789 & 0.2447 & 79.62 & 73.45\\
Cosine + layer decay & 20 & 39.92 & 37.46 & 68.21 & 0.3405 & 0.1985 & 76.68 & 74.44\\
Uniform $5\times10^{-6}$ & 1 & 48.08 & 45.22 & 76.33 & 0.3016 & 0.1741 & 87.94 & 77.42\\
Uniform $5\times10^{-6}$ & 5 & 48.03 & 46.72 & 74.69 & 0.3002 & 0.1893 & 85.25 & 77.17\\
Layer decay $0.75$ & 1 & 46.58 & 40.82 & 76.87 & 0.3018 & 0.1774 & 87.40 & 77.67\\
Layer decay $0.75$ & 5 & 46.37 & 44.10 & 76.98 & 0.2941 & 0.1800 & 87.67 & 78.66\\
\bottomrule\end{tabular}\end{table*}

\begin{table}[!htbp]
	\caption{\textbf{Visible-site loss weight $\lambda$ on ViT-L (masked weight fixed at $1$).}}\label{tab:weight}
	\centering\footnotesize\setlength{\tabcolsep}{2.5pt}\begin{tabular}{rrrr}\toprule
		Weight $\lambda$ & Upright & Rotated & $\delta_1$\\\midrule
		0 & 46.69 & 42.73 & 72.30\\
		0.10 & 47.25 & 44.74 & 73.69\\
		0.25 & 47.82 & 45.61 & 76.49\\
		0.50 & 47.85 & 46.13 & 76.82\\
		1.00 & 47.61 & 46.27 & 77.62\\
		\bottomrule\end{tabular}
\end{table}

\begin{table}[!htbp]
\caption{\textbf{Cosine agreement between rotated and transported upright ViT-B encoder tokens by student latitude ($48$ panoramas, 18k 10-epoch run).} \emph{Margin} subtracts opposite-meridian cosine.}\label{tab:lat}
\centering\footnotesize\setlength{\tabcolsep}{2.8pt}
\begin{tabular}{lrrrr}\toprule
Encoder & $0$--$30^\circ$ & $30$--$60^\circ$ & $60$--$90^\circ$ & Margin\\\midrule
Original ViT-B & 0.815 & 0.816 & 0.795 & 0.101\\
Dense cross-rotation ViT-B & \textbf{0.923} & \textbf{0.919} & \textbf{0.897} & \textbf{0.186}\\\bottomrule
\end{tabular}
\end{table}

\begin{table}[!htbp]\caption{\textbf{Frozen ViT-L encoder agreement by student latitude ($48$ held-out panoramas, $256\times512$, rotation seed 27 in $[0^\circ,90^\circ]$).} \emph{Margin} subtracts 16-column opposite-meridian cosine.}\label{tab:latL}\centering\footnotesize\setlength{\tabcolsep}{2.5pt}\begin{tabular}{lrrrr}\toprule
Encoder & $0$--$30^\circ$ & $30$--$60^\circ$ & $60$--$90^\circ$ & Margin\\\midrule
V-JEPA 2.1-L & 0.729 & 0.726 & 0.657 & 0.184\\
Upright same-frame JEPA-L & 0.782 & 0.775 & 0.682 & 0.218\\
Shared-rotation JEPA-L & 0.797 & 0.787 & 0.706 & 0.217\\
Dense cross-rotation iBOT-L & 0.866 & 0.848 & 0.768 & 0.402\\
Cross-rotation JEPA-L & 0.956 & 0.952 & 0.926 & 0.264\\
DINOv3-L & 0.761 & 0.738 & 0.608 & 0.302\\
DINOv3-L P same & 0.832 & 0.801 & 0.704 & 0.370\\
DINOv3-L P cross & 0.896 & 0.884 & 0.827 & 0.423\\
DINOv3-L C same & 0.866 & 0.843 & 0.732 & 0.321\\
DINOv3-L C cross & 0.927 & 0.921 & 0.882 & 0.392\\
\midrule
MTPano-85k E1 (task-distilled ref.) & 0.794 & 0.776 & 0.730 & 0.360\\
MTPano-140k (unadapted host ref.) & 0.807 & 0.795 & 0.756 & 0.297\\
\bottomrule\end{tabular}\end{table}

\begin{table*}[tbp]
	\caption{\textbf{Rotation magnitude extrapolation along identical world rays (ViT-L, trained on $[0^\circ,90^\circ]$).}}\label{tab:unseenrot}
	\centering\footnotesize\begin{tabular}{lrrrrrr}\toprule
		& \multicolumn{3}{c}{mIoU} & \multicolumn{3}{c}{$\delta_1$}\\
		\cmidrule(lr){2-4}\cmidrule(lr){5-7}
		Model & $90^\circ$ & $135^\circ$ & $180^\circ$ & $90^\circ$ & $135^\circ$ & $180^\circ$\\\midrule
\multicolumn{7}{l}{\emph{Yaw}}\\
		V-JEPA 2.1-L & 43.17 & 43.25 & 43.47 & 69.84 & 69.70 & 69.82\\
		Shared rotation JEPA-L & 44.27 & 44.40 & 44.53 & 70.41 & 70.68 & 70.94\\
		Dense cross-rotation iBOT-L & 48.02 & 48.07 & 48.18 & 72.35 & 72.29 & 71.84\\
		360°-JEPA-L & 48.02 & 48.06 & 48.03 & 76.95 & 77.02 & 77.07\\
\multicolumn{7}{l}{\emph{Pitch}}\\
		V-JEPA 2.1-L & 5.69 & 8.15 & 16.68 & 27.90 & 27.92 & 52.34\\
		Shared rotation JEPA-L & 5.56 & 11.84 & 17.03 & 25.41 & 33.11 & 50.43\\
		Dense cross-rotation iBOT-L & 36.00 & 17.60 & 19.39 & 60.23 & 45.45 & 36.70\\
		360°-JEPA-L & 39.73 & 19.35 & 21.58 & 58.15 & 42.93 & 45.73\\
\multicolumn{7}{l}{\emph{Roll}}\\
		V-JEPA 2.1-L & 6.64 & 9.23 & 16.73 & 23.55 & 29.09 & 52.34\\
		Shared rotation JEPA-L & 7.06 & 12.22 & 16.84 & 22.14 & 30.09 & 50.31\\
		Dense cross-rotation iBOT-L & 36.36 & 17.75 & 19.63 & 58.37 & 43.84 & 36.87\\
		360°-JEPA-L & 40.95 & 19.72 & 21.51 & 56.33 & 42.28 & 46.10\\
		\bottomrule\end{tabular}
\end{table*}

\section{Additional Main-Experiment Controls}\label{sec:main-controls}
\subsection{Additional Learning-Objective Comparisons}\label{sec:legacy-objectives}
Tables~\ref{tab:budget} and~\ref{tab:objectives} compare 360°-JEPA against masked RGB prediction (MAE), iBOT, iBOT + masked RGB, and same-frame JEPA controls at matched $85\mathrm{k}$, $2{,}656$-update budgets starting from V-JEPA 2.1-L, DINOv3-L, and V-JEPA 2.1-B.

\begin{table*}[tbp]
	\caption{\textbf{Matched-exposure ViT-L comparison ($85\mathrm{k}$ panoramas, one pass, $2{,}656$ updates).} Stars ($^*$) denote three-seed means (seeds 42, 43, and 44); other rows report seed-42 endpoints.}\label{tab:budget}
	\centering\footnotesize\setlength{\tabcolsep}{3.6pt}
	\begin{tabular}{llcrrrrr}\toprule
		Model & Initialization & Pseudo-labels & Upright & Rotated & $\delta_1$ & Top-1 & PCK@.10\\\midrule
		\multicolumn{8}{l}{\emph{No panoramic adaptation}}\\
		DINOv3-L & DINOv3-L & -- & 51.00 & 46.08 & 67.25 & 84.99 & 77.42\\
		V-JEPA 2.1-L & V-JEPA 2.1-L & -- & 43.26 & 28.88 & 69.99 & 86.33 & 76.18\\\midrule
		\multicolumn{8}{l}{\emph{One-pass panoramic adaptation}}\\
		DINOv3-L distillation & DINOv3-L & No & 51.37 & 50.90 & 73.96 & 84.99 & 77.17\\
		360°-JEPA-L & DINOv3-L & No & 51.33 & 49.82 & 77.87 & 86.06 & 75.68\\
		Masked RGB (MAE-L) & V-JEPA 2.1-L & No & 43.78 & 30.43 & 69.02 & 86.06 & 77.42\\
		iBOT-L & V-JEPA 2.1-L & No & 46.06 & 33.34 & 71.08 & 87.94 & 76.67\\
		iBOT + masked RGB-L & V-JEPA 2.1-L & No & 46.15 & 33.81 & 71.75 & 87.40 & 76.67\\
		Cross-rotation iBOT-L & V-JEPA 2.1-L & No & 45.91 & 42.20 & 69.20 & 88.20 & 78.16\\
		Dense cross-rotation iBOT-L$^{*}$ & V-JEPA 2.1-L & No & 47.72 & 44.06 & 73.41 & 88.38 & 76.84\\
		Pure Vanilla JEPA-L & V-JEPA 2.1-L & No & 43.08 & 30.68 & 65.72 & 86.86 & 73.95\\
		Upright same-frame JEPA-L$^{*}$ & V-JEPA 2.1-L & No & 45.86 & 34.79 & 72.68 & 87.22 & 77.50\\
		Shared rotation JEPA-L$^{*}$ & V-JEPA 2.1-L & No & 44.55 & 33.04 & 71.65 & 85.97 & 77.01\\
		360°-JEPA-L$^{*}$ & V-JEPA 2.1-L & No & 48.18 & 46.69 & 74.40 & 88.20 & 77.42\\\midrule
		\multicolumn{8}{l}{\emph{Task-distilled pseudo-label reference (32-view specialist teachers, $512\times1024$ student)}}\\
		MTPano-85k E1 (trajectory ref.) & DINOv3-L & Yes & 52.63 & 47.41 & 77.61 & 87.13 & 77.92\\
		\bottomrule\end{tabular}
\end{table*}

On V-JEPA 2.1-L, \emph{Pure Vanilla JEPA-L} (symmetric $256\times512$ upright inputs, uniform patch loss) moves rotated mIoU from $28.88$ to $30.68$ ($43.26\to43.08$ upright, $69.99\%\to65.72\%$ depth), whereas adding asymmetric $384\times768$ teacher inputs and $\cos\phi$ weighting (\emph{Upright same-frame JEPA-L}) reaches $35.23$ rotated mIoU and $73.06\%$ depth ($34.79\pm0.38$ rotated over three seeds). Adding cross-rotation (\emph{360°-JEPA-L}) reaches $46.69\pm0.56$ rotated mIoU, ahead of three-seed \emph{Dense cross-rotation iBOT-L} ($44.06\pm0.34$) in segmentation and depth. Starting from DINOv3-L ($303.13\mathrm{M}$ parameters, retaining rotary coordinates on the $256$ visible patches with random coordinate rescaling disabled), continuous cross-rotation raises rotated mIoU from $46.08$ to $49.82$ and depth $\delta_1$ from $67.25\%$ to $77.87\%$ ($51.33/49.82$ vs.\ $47.85/46.13$ mIoU for V-JEPA; AbsRel $0.1701$ vs.\ $0.1739$; RMSE $0.3049$ vs.\ $0.2962$; room Top-1 $86.06\%$ vs.\ $88.20\%$). Same-frame DINOv3-L distillation reaches $50.90$ rotated mIoU ($0.92\%$ vs.\ $3.60\%$ relative drop) with lower depth ($73.96\%$). Across ViT-B and ViT-L (Table~\ref{tab:objectives}), switching from upright same-frame to cross-rotation JEPA yields similar gains of $+11.25$ (ViT-B, $27.89\to39.14$; seed 43 repeat $27.05$) and $+10.90$ (ViT-L) rotated mIoU ($+3.82/+2.23$ upright, $+2.07/+3.76$ depth; same-frame DINOv3 distillation adds $+5.13$ on B and $+4.82$ on L).

\begin{table*}[tbp]
	\caption{\textbf{Controlled ViT-B objective comparison from V-JEPA 2.1-B ($85\mathrm{k}$ manifest, $2{,}656$ updates, seed 42 plus seed-43 repeat).}}\label{tab:objectives}
	\centering\footnotesize
	\begin{tabular}{lrrrrr}\toprule
		Encoder / objective & Upright & Rotated & Depth $\delta_1$ & Room & PCK@.10\\\midrule
		Masked RGB prediction & 37.14 & 25.31 & 64.62 & 83.11 & 74.94\\
		Same-frame iBOT & 41.52 & 29.22 & 70.29 & 84.18 & 75.19\\
		Same-frame iBOT + masked RGB & 41.69 & 29.78 & 66.77 & 83.38 & 74.94\\
		Same-frame JEPA (seed 42) & 39.77 & 27.89 & 69.64 & 82.57 & 76.43\\
		Same-frame JEPA (seed 43) & 39.18 & 27.05 & 69.20 & 83.38 & 75.93\\
		Cross-rotation iBOT & 42.48 & 36.32 & 67.74 & 84.99 & 75.43\\
		Dense cross-rotation iBOT & 43.95 & 38.38 & 70.89 & 84.72 & 76.18\\
		Masked-only cross-rotation JEPA & 41.96 & 36.38 & 66.12 & 85.25 & 77.17\\
		Cross-rotation JEPA & 43.59 & 39.14 & 71.71 & 85.25 & 75.93\\
		Cross-rotation JEPA + relative prediction & 43.39 & 39.12 & 72.92 & 84.18 & 75.68\\
		\bottomrule\end{tabular}
\end{table*}

\subsection{Additional Cross-Dataset Evaluations}\label{sec:legacy-transfer}
Table~\ref{tab:multidata} reports dataset-specific frozen probes for V-JEPA-initialized models alongside DINOv3-L and MTPano-85k. On indoor scenes, 360°-JEPA-L improves over V-JEPA 2.1-L by $+5.05$ mIoU on Structured3D and $+1.91$ on Matterport3D (reducing Stanford normal MAE from $55.02^\circ$ to $54.49^\circ$ and Structured3D normal MAE from $24.16^\circ$ to $23.76^\circ$), while dense cross-rotation iBOT-L reaches $83.97\%$ Structured3D depth $\delta_1$. On synthetic driving panoramas (Deep360: 8-epoch head trained on $2{,}100$ frames and evaluated on $600$ frames across six episodes, $23.94\mathrm{M}$ valid directions up to $1{,}000\,\mathrm{m}$; Table~\ref{tab:deepout}), 360°-JEPA-L improves over initialization ($22.58\%$ vs.\ $21.62\%$ $\delta_1$; RMSE $183.06$ vs.\ $203.29\,\mathrm{m}$) while upright same-frame JEPA-L reaches $25.94\%$ ($165.13\,\mathrm{m}$ RMSE); rays between $999$ and $1{,}000\,\mathrm{m}$ account for $70.5\%$ of the squared error of 360°-JEPA-L.

\begin{table*}[tbp]
	\caption{\textbf{Cross-dataset frozen evaluation with dataset-specific heads.} S3D: Structured3D; MP3D: Matterport3D.}\label{tab:multidata}
	\centering\footnotesize\setlength{\tabcolsep}{4pt}
	\begin{tabular}{lrrrrrrrr}\toprule
		& \multicolumn{3}{c}{S3D} & \multicolumn{2}{c}{MP3D} & \multicolumn{3}{c}{Outdoor}\\
		\cmidrule(lr){2-4}\cmidrule(lr){5-6}\cmidrule(lr){7-9}
		Model & mIoU & $\delta_1$ & Normal MAE & mIoU & $\delta_1$ & SynPASS & DensePASS & Deep360 $\delta_1$\\\midrule
		DINOv3-L & 50.14 & 77.09 & -- & 32.52 & 57.71 & 36.33 & 38.74 & 9.36\\
		V-JEPA 2.1-L & 42.07 & 77.79 & 24.16 & 25.07 & 57.63 & 32.94 & 31.02 & 21.62\\
		Upright same-frame JEPA-L & 46.08 & 82.88 & -- & 25.91 & 65.07 & 34.18 & 33.43 & 25.94\\
		Dense cross-rotation iBOT-L & 47.81 & 83.97 & 24.60 & 26.57 & 64.20 & 34.98 & 34.32 & 25.22\\
		360°-JEPA-L & 47.11 & 78.76 & 23.76 & 26.97 & 64.23 & 34.96 & 33.84 & 22.58\\\midrule
		MTPano-85k E1 (task-distilled ref.) & 51.70 & 83.04 & -- & 32.78 & 63.58 & 36.41 & 40.79 & --\\
		\bottomrule\end{tabular}
\end{table*}

\begin{table}[!htbp]\caption{\textbf{Deep360 monocular depth up to $1{,}000\,\mathrm{m}$.}}\label{tab:deepout}\centering\small
\begin{tabular}{lrrr}\toprule Encoder & $\delta_1$ (\%) & RMSE (m) & AbsRel\\\midrule
DINOv3-L & 9.36 & 464.80 & 2.159\\
V-JEPA 2.1-L & 21.62 & 203.29 & 4.583\\
Upright same-frame JEPA-L & 25.94 & 165.13 & 4.641\\
Dense cross-rotation iBOT-L & 25.22 & 173.56 & 3.062\\
360°-JEPA-L & 22.58 & 183.06 & 3.634\\\bottomrule\end{tabular}\end{table}

\subsection{Mask Ratio and Projection Warp Formulation}
\paragraph{Context mask ratio.}
Varying quadrant masking across $0\%, 25\%, 50\%, 75\%$ ($8\times4$, $8\times8$, or $8\times12$ masked patches per quadrant; at $0\%$, all $512$ sites are visible under $0.5\,D(C)$) for DINOv3-L continuous prediction (Table~\ref{tab:maskratio}; three-seed replication in Table~\ref{tab:maskratio-3seed}) shows that with all patches visible ($0\%$), cross-frame supervision raises rotated mIoU from $38.08$ to $48.13$. Adding $25\%$--$75\%$ masking raises cross-frame rotated mIoU further to $50.06$--$50.39$, with $50\%$ achieving the highest cross-frame upright mIoU ($51.80$).

\begin{table}[!htbp]\caption{\textbf{DINOv3-L mask-ratio sweep ($2{,}656$ updates).}}\label{tab:maskratio}\centering\footnotesize\setlength{\tabcolsep}{2.5pt}\begin{tabular}{lrrrrr}\toprule
Mask & Visible & Frame & Upright & Rotated & GPU-h\\\midrule
0\% & 512 & Same & 43.17 & 38.08 & 1.16\\
0\% & 512 & Cross & 48.52 & 48.13 & 1.21\\
25\% & 384 & Same & 50.77 & 48.91 & 1.35\\
25\% & 384 & Cross & 51.66 & 50.39 & 1.26\\
50\% & 256 & Same & 51.84 & 49.33 & 1.23\\
50\% & 256 & Cross & 51.80 & 50.07 & 1.22\\
75\% & 128 & Same & 50.32 & 46.63 & 1.18\\
75\% & 128 & Cross & 51.33 & 50.06 & 1.15\\
\bottomrule\end{tabular}\end{table}

\paragraph{Local ERP projection deformation.}
Away from the seam and poles, the composite raster warp $\pi\circ R\circ\pi^{-1}$ has a $2\times2$ Jacobian whose singular values $(\sigma_1,\sigma_2)$ measure local anisotropic shape distortion ($\log(\sigma_1/\sigma_2)$) and area scaling ($|\log(\sigma_1\sigma_2)|$). Appendix~\ref{sec:further-studies} stratifies matched test rays into distortion quintiles to examine feature cosine and segmentation accuracy at low versus high projection deformation.

\section{Additional Experimental Results}\label{app:record}
All evaluations below retain the checkpoint weights and head-selection protocols of their respective studies.

\paragraph{Target frame and objective under DINOv3-L initialization.}
Table~\ref{tab:dino-frame-target} reports all eleven downstream metrics for the controlled DINOv3-L $2\times2$ factorial across seeds 42, 43, and 44 ($2{,}656$ updates, $84{,}992$ shared-order presentations per seed; $8{,}192$ prototypes for P; no \texttt{[CLS]} token loss in any condition, unlike the earlier $50.90$-mIoU DINOv3 distillation baseline that included a \texttt{[CLS]} loss and masked-only patch targets). Switching to cross-frame prediction raises rotated mIoU by $+1.21\pm1.02$ points with probability targets and $+1.19\pm0.52$ points with continuous targets (interaction $-0.02\pm0.93$, changing sign across seeds). Under cross-frame supervision, probability targets attain higher rotated mIoU ($51.54$ vs.\ $50.04$) and lower relative rotation drop ($1.60\%$ vs.\ $3.02\%$), while continuous targets attain higher fixed-head depth $\delta_1$ ($78.19\%$ vs.\ $76.33\%$).

\begin{table*}[tbp]\caption{\textbf{Full DINOv3-L target-frame and patch-target comparison (mean $\pm$ sample SD across training seeds 42, 43, 44; fixed final heads).}}\label{tab:dino-frame-target}\centering\footnotesize
	\begin{tabular}{lrrrr}\toprule
		& \multicolumn{2}{c}{Probability target} & \multicolumn{2}{c}{Continuous target}\\
		\cmidrule(lr){2-3}\cmidrule(lr){4-5}
		Metric & Same frame & Cross-frame & Same frame & Cross-frame\\\midrule
		Upright mIoU & $52.02\pm0.51$ & $52.38\pm0.26$ & $51.47\pm0.34$ & $51.60\pm0.19$\\
		Rotated mIoU & $50.33\pm0.84$ & $51.54\pm0.61$ & $48.85\pm0.43$ & $50.04\pm0.22$\\
		Relative mIoU drop (\%) & $3.25\pm1.04$ & $1.60\pm0.67$ & $5.08\pm0.22$ & $3.02\pm0.63$\\
		Depth $\delta_1$ (\%) & $75.14\pm1.42$ & $76.33\pm0.99$ & $77.62\pm0.80$ & $78.19\pm0.10$\\
		Depth RMSE & $0.3078\pm0.0058$ & $0.3042\pm0.0045$ & $0.3032\pm0.0030$ & $0.3037\pm0.0006$\\
		Depth AbsRel & $0.1752\pm0.0044$ & $0.1722\pm0.0029$ & $0.1718\pm0.0031$ & $0.1704\pm0.0022$\\
		Scene top-1 (\%) & $87.04\pm0.15$ & $86.68\pm0.41$ & $86.51\pm0.41$ & $85.52\pm0.46$\\
		PCK@.05 & $49.05\pm0.62$ & $48.97\pm0.57$ & $47.64\pm0.66$ & $48.80\pm0.52$\\
		PCK@.10 & $76.76\pm0.14$ & $77.01\pm0.62$ & $75.52\pm0.38$ & $75.35\pm0.52$\\
		\bottomrule\end{tabular}\end{table*}

\paragraph{Matched ERP seam versus center evaluation.}
Applying eight horizontal cyclic shifts spaced by $45^\circ$ to all $373$ Area~5 test panoramas places identical labeled surfaces in both seam and center regions. Periodic interpolation reduces the seam penalty even on unadapted encoders, and adapted ViT-L exhibits a smaller border-readout penalty ($-1.33$, or $-1.11$ under periodic interpolation) than unadapted ViT-L ($-2.29$) or MTPano-140k ($-1.86$).

\begin{table*}[tbp]\caption{\textbf{Matched seam and center mIoU across $45^\circ$ cyclic shifts on $373$ Area~5 panoramas.}}\centering\footnotesize\begin{tabular}{lrrrrrr}\toprule
		Encoder & Border seam & Center & Difference & Periodic seam & Center & Difference\\\midrule
		Original ViT-B & 38.31 & 40.13 & -1.82 & 38.52 & 40.13 & -1.61\\
		Original ViT-L & 41.16 & 43.45 & -2.29 & 41.44 & 43.45 & -2.01\\
		Adapted ViT-L & 47.00 & 48.33 & -1.33 & 47.22 & 48.33 & -1.11\\
		MTPano-140k & 51.26 & 53.12 & -1.86 & 51.57 & 53.12 & -1.55\\\bottomrule\end{tabular}\end{table*}

\paragraph{Downstream label budget, data diversity, and feature extraction resolution.}
With $128$ labeled training panoramas, dense cross-rotation retains a $+4.03$-point upright mIoU lead over shared rotation ($+3.46$ with all $1{,}000$ images). In the repeated-$17\mathrm{k}$ ViT-L study, fixing each image's orientation across epochs lowers rotated mIoU from $46.90$ to $45.75$ and zero-shot Structured3D mIoU by $-2.81$ points (building interval $[-3.15,-2.45]$; Matterport3D $+0.08$, $[-0.26,0.56]$). Increasing Holo360D pose coverage gives $46.36$ rotated mIoU and $75.92\%$ depth $\delta_1$ (vs.\ $75.20\%$ for repeated $17\mathrm{k}$), and Structured3D subsets of $2{,}011$ and $2{,}977$ scenes yield $46.66$ and $46.55$ rotated mIoU. On a student trained at height $256$, raising readout height to $384$ changes mIoU from $44.81$ to $48.00$ and depth $\delta_1$ from $75.09\%$ to $74.38\%$; exporting the EMA teacher in a separate ViT-L run raises rotated mIoU from $46.25$ to $46.83$ and depth from $77.43\%$ to $77.69\%$.

\begin{table}[!htbp]\caption{\textbf{Area~5 upright mIoU across labeled subset budgets ($128$-image subset SD vs.\ full $1{,}000$-image split).}}\centering\footnotesize\setlength{\tabcolsep}{2.5pt}\begin{tabular}{lrrr}\toprule
		Encoder & 128 images & Subset SD & 1,000 images\\\midrule
		Dense cross-rotation & 45.85 & 1.40 & 47.86\\
		Shared rotation & 41.82 & 0.66 & 44.39\\
		Original V-JEPA-L & 39.92 & 1.00 & 43.28\\
		MTPano-140k & 52.25 & 0.52 & 52.68\\\bottomrule\end{tabular}\end{table}

\paragraph{ViT-G continuation, backbone fine-tuning, depth head capacity, and DDP sync.}
One $85\mathrm{k}$ pass on ViT-G raises rotated mIoU from $27.87$ to $41.68$ and depth $\delta_1$ from $70.48\%$ to $76.67\%$. On our locally trained 100-epoch EquiSSL checkpoint, linear probing of the $162$-node bottleneck yields $7.70$ upright and $7.34$ rotated mIoU versus $47.85$ and $46.23$ for $85\mathrm{k}$ ViT-L (multiscale and native-decoder comparisons appear in Sec.~\ref{app:equimulti}). Full fine-tuning of V-JEPA-B (50-epoch head warm-up + 350-epoch backbone updates) yields $48.32$ and $45.95$ Area~5 mIoU at seeds 42 and 123 without panoramic pre-adaptation versus $45.80$ and $47.63$ with pre-adaptation. Replacing a linear depth head with a GELU head raises three-checkpoint mean $\delta_1$ from $77.67\%$ to $84.78\%$ on adapted ViT-L and from $81.70\%$ to $89.55\%$ on MTPano-140k. Synchronizing gradients only on the final microbatch raises 4-GPU throughput from $62.71$ to $77.05\,\mathrm{img/s}$ on RTX PRO 6000 ($55.14\to55.78$ on A100).

\subsection{Frozen Image Encoders from Released Models}\label{app:native-frozen}
Table~\ref{tab:native-frozen} evaluates five released encoders without panoramic continuation—ResNeXt-101 $64\times4$d (ImageNet-1K final convolutional stage), Depth Anything 3 Base and Large-1.1 (bilinearly resized to multiples of patch size 14 in single-image mode), VGGT-$\Omega$ 416 (single-image ViT prior to multi-view aggregation), and SAM~3.1 (visual trunk on aspect-padded $1008\times1008$ squares cropped back to $504\times1008$)—bilinearly sampled onto a common $H/16\times W/16$ grid under frozen heads. At comparable parameter counts ($\approx304\mathrm{M}$), VGGT-$\Omega$ exceeds DA3-Large-1.1 by $+15.19$ rotated mIoU ($32.74$ vs.\ $17.55$), and MTPano-140k has the smallest rotation drop ($12.59\%$).

\begin{table*}[tbp]\centering\footnotesize
	\caption{\textbf{Frozen transfer across six panoramic tasks for five unadapted image encoders alongside MTPano-140k.}}\label{tab:native-frozen}
	\begin{tabular}{lrrrrrr}\toprule
		& ResNeXt-101 & DA3 & DA3 & VGGT-$\Omega$ & SAM~3.1 & MTPano\\
		& $64\times4$d & Base & Large-1.1 & 416 & & 140k\\\midrule
		Encoder (M parameters) & 81.4 & 86.6 & 304.4 & 303.2 & 446.2 & --\\\midrule
		Upright mIoU & 24.81 & 30.41 & 31.75 & 46.07 & 48.98 & 52.68\\
		Rotated mIoU & 17.16 & 17.47 & 17.55 & 32.74 & 38.74 & 46.05\\
		Relative drop (\%) & 30.82 & 42.57 & 44.73 & 28.93 & 20.91 & 12.59\\
		Depth $\delta_1$ & 46.85 & 64.96 & 44.48 & 68.71 & 66.91 & 80.29\\
		Depth RMSE & 0.5122 & 0.3414 & 0.4368 & 0.3292 & 0.3259 & 0.2772\\
		Depth AbsRel & 0.3175 & 0.2179 & 0.4113 & 0.1871 & 0.2257 & 0.1485\\
		Scene top-1 & 83.11 & 72.39 & 78.55 & 85.25 & 85.79 & 87.13\\
		PCK@.05 & 39.70 & 44.17 & 40.45 & 46.15 & 46.40 & 52.61\\
		PCK@.10 & 71.96 & 73.70 & 72.21 & 74.94 & 78.16 & 79.40\\
		\bottomrule\end{tabular}\end{table*}

\subsection{Panoramic Continuation Across Sixteen Released Backbones}
Each of the sixteen adaptation runs in Sec.~\ref{sec:generality} uses the ordered $85\mathrm{k}$ inventory, and $2{,}656$ updates of batch 32 ($84{,}992$ presentations), minimizing solid-angle latent $L_1$ error ($1.0$ masked + $0.5$ visible, $50\%$ quadrant masking, $256\times512$ student, $384\times768$ upright EMA teacher, encoder LR $2\times10^{-5}$, predictor LR $10^{-4}$, weight decay $0.04$, EMA $0.996$, 12-layer width-384 predictor initialized from size-compatible V-JEPA predictor weights where available). Backbone masking interfaces preserve native positional encodings: DINOv3 and VGGT-$\Omega$ retain prefix tokens and rotary coordinates of visible patches; DINOv2 and I-JEPA-H/14 resize to $224\times448$ ($336\times672$ teacher) and pass visible tokens; MAE, DINO, and iBOT retain native positional interpolation; DA3 masks pixels at patch-14 multiples; ResNeXt-101 masks pixels with frozen BatchNorm statistics; and SAM~3.1 uses normalized $1008\times1008$ square inputs, crops valid ERP features, and uses an unfused student MLP for backpropagation.

\begin{table*}[tbp]\centering\footnotesize\setlength{\tabcolsep}{5pt}\caption{\textbf{Single-seed downstream scores across sixteen released backbones after one pass of 85k continuous cross-frame adaptation.}}\begin{tabular}{lrrrrrr}\toprule
		Encoder & Upright & Rotated & $\delta_1$ & Top-1 & PCK@.05 & $\Delta$ rotated\\\midrule
		V-JEPA 2.1-B & 43.59 & 39.14 & 71.71 & 85.25 & 43.92 & +14.02\\
		V-JEPA 2.1-L & 47.85 & 46.13 & 76.82 & 88.20 & 47.64 & +17.25\\
		DINOv3-L & 51.80 & 50.07 & 78.09 & 85.79 & 48.64 & +3.99\\
		DINOv3-B & 48.77 & 46.60 & 74.05 & 85.25 & 45.41 & +7.76\\
		DINOv2-B & 43.89 & 42.06 & 68.86 & 86.06 & 44.91 & +10.97\\
		DINOv2-L & 44.77 & 43.84 & 75.75 & 86.06 & 45.16 & +7.53\\
		MAE-B & 30.44 & 24.56 & 57.78 & 63.00 & 39.21 & +6.20\\
		MAE-L & 32.02 & 27.72 & 60.90 & 76.41 & 40.94 & +8.02\\
		DINO-B & 29.80 & 26.17 & 52.70 & 71.31 & 38.71 & +4.46\\
		iBOT-B & 33.28 & 30.46 & 55.84 & 75.07 & 39.95 & +7.22\\
		I-JEPA-H/14 & 31.33 & 28.31 & 59.71 & 73.46 & 38.96 & +13.23\\
		DA3-Base & 31.33 & 22.08 & 63.84 & 68.36 & 43.92 & +4.62\\
		DA3-Large 1.1 & 21.40 & 15.96 & 26.95 & 47.99 & 33.25 & -1.58\\
		ResNeXt-101 & 26.83 & 23.70 & 47.50 & 82.04 & 42.43 & +6.54\\
		VGGT-$\Omega$ & 51.29 & 49.74 & 80.01 & 84.18 & 46.40 & +17.00\\
		SAM 3.1 & 49.42 & 48.07 & 74.05 & 87.94 & 46.15 & +9.32\\
		\bottomrule\end{tabular}\end{table*}

\subsection{Variations on Cross-Frame Probability Targets}\label{app:prob-variants}
Starting from DINOv3-L 360°-JEPA-P ($8{,}192$ prototypes, student/teacher temperatures $0.10 / 0.04$, center momentum $0.95$, loss weights $1.0$ masked / $0.5$ visible), we screen five variants at seed 42 and replicate two at seeds 43 and 44: \emph{Frozen Gram} (matching pairwise cosine similarities among visible student tokens to an additional frozen DINOv3 encoder at aligned rays, scaled to an initial gradient RMS ratio of $0.1$), \emph{Joint L1} ($+0.5$ continuous aligned loss), \emph{Probability interpolation} (computing teacher probabilities on the native grid prior to spherical interpolation), \emph{25\% upright} student rotation mixing, and student-versus-EMA readout from a common trajectory replay. Across seeds 42, 43, and 44, Frozen Gram and Probability interpolation change upright mIoU by $+0.07\pm0.33$ and $+0.11\pm0.35$ over 360°-JEPA-P ($51.72\pm0.14$ and $51.82\pm0.23$ rotated mIoU; $76.96\pm0.54\%$ and $75.09\pm1.94\%$ depth $\delta_1$).

\begin{table}[!htbp]\centering\footnotesize\setlength{\tabcolsep}{2.5pt}\caption{\textbf{Cross-frame probability-target variants on DINOv3-L.}}\begin{tabular}{lrrrrr}\toprule
		Variant & Upright & Rotated & $\delta_1$ & Top-1 & PCK@.05\\\midrule
		360°-JEPA-P & 52.12 & 50.95 & 75.86 & 86.33 & 48.64\\
		Frozen Gram & 52.48 & 51.58 & 76.43 & 86.86 & 48.88\\
		Joint L1 & 52.25 & 51.10 & 76.70 & 86.33 & 49.13\\
		Probability interpolation & 52.62 & 51.87 & 72.89 & 86.06 & 48.14\\
		25\% upright & 52.37 & 50.85 & 77.64 & 86.60 & 49.88\\
		Replay student & 52.13 & 50.93 & 75.90 & 86.33 & 48.88\\
		Replay EMA teacher & 52.26 & 51.18 & 77.11 & 86.33 & 48.64\\
		\bottomrule\end{tabular}\end{table}

\begin{table*}[tbp]\centering\footnotesize\setlength{\tabcolsep}{5pt}\caption{\textbf{Three-seed comparison (42, 43, 44) of 360°-JEPA-P, Frozen Gram, and Probability Interpolation alongside MTPano-140k.}}\begin{tabular}{lrrrr}\toprule
		Metric & 360°-JEPA-P & Frozen Gram & Probability interpolation & MTPano-140k\\\midrule
		Upright mIoU & $52.38\pm0.26$ & $52.45\pm0.08$ & $52.49\pm0.12$ & 52.68\\
		Rotated mIoU & $51.54\pm0.61$ & $51.72\pm0.14$ & $51.82\pm0.23$ & 46.05\\
		Depth $\delta_1$ & $76.33\pm0.99$ & $76.96\pm0.54$ & $75.09\pm1.94$ & 80.29\\
		Scene top-1 & $86.68\pm0.41$ & $86.77\pm0.41$ & $86.68\pm0.56$ & 87.13\\
		PCK@.05 & $48.97\pm0.57$ & $49.30\pm0.38$ & $48.88\pm0.66$ & 52.61\\
		Depth RMSE & $0.3042\pm0.0045$ & $0.3033\pm0.0023$ & $0.3089\pm0.0053$ & 0.2772\\
		Depth AbsRel & $0.1722\pm0.0029$ & $0.1685\pm0.0036$ & $0.1764\pm0.0045$ & 0.1485\\
		PCK@.10 & $77.01\pm0.62$ & $76.92\pm0.43$ & $77.17\pm0.50$ & 79.40\\
		\bottomrule\end{tabular}\end{table*}

\subsection{Early Checkpoints of 85k Task-Prior Adaptation}\label{app:early-mtpano}
Our 85k MTPano reproduction initializes from DINOv3-L and trains DPT-based multi-task heads on equal-weighted semantic (InternImage), depth, and normal (MoGe) pseudo-labels generated across $32$ perspective views per panorama ($85{,}000$ verified IDs; Adam LR $2\times10^{-5}$, weight decay $5\times10^{-6}$, polynomial schedule over $60{,}328$ steps, gradient clip $10$, $1{,}000$ warm-up updates, $8\times4$ batch). Comparing epochs 1 ($2{,}656$ updates) and 5 ($13{,}280$ updates) against continuous JEPA runs initialized from V-JEPA 2.1-L (LR $5\times10^{-6}$) and DINOv3-L shows that DINOv3-JEPA attains higher rotated mIoU ($49.82$).

\begin{table}[!htbp]\centering\footnotesize\setlength{\tabcolsep}{2.5pt}\caption{\textbf{Continuous 360°-JEPA from V-JEPA (V) and DINOv3 (D) at matched 85k adaptation epochs. Table~\ref{tab:mtp-later} gives the corresponding MTPano measurements.}}\begin{tabular}{lrrr}\toprule
		Metric & V ep. 1 & V ep. 5 & D ep. 1\\\midrule
		Upright mIoU & 48.08 & 48.03 & 51.33\\
		Rotated mIoU & 45.22 & 46.72 & 49.82\\
		Relative drop (\%) & 5.94 & 2.73 & 2.95\\
		Depth $\delta_1$ & 76.33 & 74.69 & 77.87\\
		Depth RMSE & 0.3016 & 0.3002 & 0.3049\\
		Depth AbsRel & 0.1741 & 0.1893 & 0.1701\\
		Scene top-1 & 87.94 & 85.25 & 86.06\\
		PCK@.05 & 48.39 & 46.15 & 48.88\\
		PCK@.10 & 77.42 & 77.17 & 75.68\\
		\bottomrule\end{tabular}\end{table}

\subsection{Cross-Dataset Transfer of One-Epoch MTPano-85k}
Evaluating 8-epoch dataset-specific frozen heads (Structured3D $18{,}351/1{,}697$ positive finite depths; Matterport3D $6{,}946/1{,}850$ radial depths in $(0.05,50)\,\mathrm{m}$; SynPASS $5{,}700$ train $\to 690$ SynPASS / $100$ DensePASS test) records the reference transfer profile of one-epoch DINOv3-initialized perspective pseudo-label distillation (MTPano-85k) and released MTPano-140k alongside annotation-free V-JEPA-initialized 360°-JEPA-L ($64.23\%$ vs.\ $63.58\%$ Matterport3D $\delta_1$; host continuation results appear in Appendix~\ref{sec:mtpano-continuation}).

\begin{table}[!htbp]\centering\footnotesize\setlength{\tabcolsep}{2.5pt}\caption{\textbf{Cross-dataset frozen transfer comparing V-JEPA-L + 85k, one-epoch MTPano-85k, and released MTPano-140k.}}\begin{tabular}{lrrr}\toprule
		Dataset and metric & V-JEPA-L + 85k & MTPano-85k & MTPano-140k\\\midrule
		Structured3D mIoU & 47.11 & 51.70 & 55.22\\
		Structured3D $\delta_1$ (\%) & 78.76 & 83.04 & 85.38\\
		Structured3D RMSE (m) & 0.3932 & 0.3609 & 0.3258\\
		Structured3D AbsRel & 0.1678 & 0.1441 & 0.1305\\
		Matterport3D mIoU & 26.97 & 32.78 & 33.43\\
		Matterport3D $\delta_1$ (\%) & 64.23 & 63.58 & 68.35\\
		Matterport3D RMSE (m) & 1.8868 & 1.9945 & 1.9086\\
		Matterport3D AbsRel & 0.2431 & 0.2362 & 0.2222\\
		SynPASS mIoU & 34.96 & 36.41 & 36.93\\
		DensePASS mIoU & 33.84 & 40.79 & 40.65\\
		\bottomrule\end{tabular}\end{table}

\subsection{Frozen-Gram Prediction Alongside Panoramic Reference Checkpoints}
We compare our Frozen-Gram DINOv3-L variant (Sec.~\ref{app:prob-variants}) against EquiSSL, V-JEPA-initialized 360°-JEPA-C, MTPano-85k epochs 1 and 5, and released MTPano-140k. Across three independent adaptation seeds (42, 43, and 44), Frozen-Gram 360°-JEPA-P achieves $52.45\pm0.08$ upright mIoU, $51.72\pm0.14$ rotated mIoU, and $1.39\pm0.40\%$ relative drop.

\begin{table*}[tbp]\centering\footnotesize\setlength{\tabcolsep}{4.5pt}\caption{\textbf{Frozen readouts across released and reproduced panoramic models alongside Frozen-Gram 360°-JEPA-P (three-seed mean $\pm$ sample SD).}}\begin{tabular}{lrrrrrr}\toprule
		Metric & EquiSSL & 360°-JEPA-C (V-JEPA) & MTPano-85k E1 & MTPano-85k E5 & MTPano-140k & Frozen-Gram (3 seeds)\\\midrule
		Upright mIoU & 7.70 & 47.85 & 52.63 & 52.48 & 52.68 & $52.45\pm0.08$\\
		Rotated mIoU & 7.34 & 46.13 & 47.41 & 46.98 & 46.05 & $51.72\pm0.14$\\
		Relative drop (\%) & 4.59 & 3.60 & 9.90 & 10.49 & 12.59 & $1.39\pm0.40$\\
		Depth $\delta_1$ & 34.60 & 76.82 & 77.61 & 75.94 & 80.29 & $76.96\pm0.54$\\
		Depth RMSE & 0.6416 & 0.2962 & 0.2987 & 0.3021 & 0.2772 & $0.3033\pm0.0023$\\
		Depth AbsRel & 0.4513 & 0.1739 & 0.1591 & 0.1632 & 0.1485 & $0.1685\pm0.0036$\\
		Scene top-1 & 43.70 & 88.20 & 87.13 & 86.60 & 87.13 & $86.77\pm0.41$\\
		PCK@.05 & 25.56 & 47.64 & 50.12 & 51.36 & 52.61 & $49.30\pm0.38$\\
		PCK@.10 & 52.61 & 77.42 & 77.92 & 78.16 & 79.40 & $76.92\pm0.43$\\
		\bottomrule\end{tabular}\end{table*}

\subsection{Cross-Dataset Transfer}
\paragraph{Cross-dataset ordering of 360°-JEPA-P and 360°-JEPA-C.}
Across all ten Structured3D, Matterport3D, SynPASS, and DensePASS transfer metrics, one-pass 360°-JEPA-P scores higher than one-pass 360°-JEPA-C on DINOv3-L—including indoor depth—showing that C's Stanford depth advantage does not generalize across datasets (Table~\ref{tab:crossdata-dino}).

\begin{table*}[tbp]\centering\footnotesize\setlength{\tabcolsep}{4pt}\caption{\textbf{Cross-dataset transfer on DINOv3-L with dataset-specific frozen probes (RMSE in meters).}}\label{tab:crossdata-dino}\begin{tabular}{lrrrrr}\toprule
		Dataset and metric & DINOv3-L & + 360°-JEPA-P & + 360°-JEPA-C & MTPano-85k & MTPano-140k\\\midrule
		Structured3D mIoU & 50.14 & 51.38 & 50.08 & 51.70 & 55.22\\
		Structured3D $\delta_1$ & 77.09 & 82.95 & 82.70 & 83.04 & 85.38\\
		Structured3D RMSE & 0.4226 & 0.3790 & 0.3813 & 0.3609 & 0.3258\\
		Structured3D AbsRel & 0.1799 & 0.1550 & 0.1577 & 0.1441 & 0.1305\\
		Matterport3D mIoU & 32.52 & 32.37 & 31.55 & 32.78 & 33.43\\
		Matterport3D $\delta_1$ & 57.71 & 64.13 & 64.04 & 63.58 & 68.35\\
		Matterport3D RMSE & 2.0226 & 1.9695 & 2.0142 & 1.9945 & 1.9086\\
		Matterport3D AbsRel & 0.2772 & 0.2437 & 0.2519 & 0.2362 & 0.2222\\
		SynPASS mIoU & 36.33 & 36.11 & 35.72 & 36.41 & 36.93\\
		DensePASS mIoU & 38.74 & 37.65 & 36.41 & 40.79 & 40.65\\
		\bottomrule\end{tabular}\end{table*}

\subsection{EquiSSL Spatial Features}\label{app:equimulti}
On our locally reproduced epoch-100 EquiSSL encoder ($19{,}267$ Structured3D panoramas), interpolating four intermediate icosahedral stages plus the $162$-node bottleneck onto the common $16\times32$ ERP grid using inverse-distance weights over the three nearest nodes raises upright mIoU from $7.70$ to $9.74$ ($23.34$ test mIoU when using its native 50-epoch spherical decoder) and lowers median direction-matching error from $7.96^\circ$ to $5.33^\circ$ (Table~\ref{tab:equimulti}), while ViT adaptations achieve much stronger dense segmentation.

\begin{table*}[tbp]\caption{\textbf{Frozen readouts at common evaluation directions comparing EquiSSL bottleneck and multiscale features with ViT adaptations.}}\label{tab:equimulti}\centering\footnotesize\setlength{\tabcolsep}{2.5pt}\begin{tabular}{lrrr}\toprule
		Encoder & Upright & Rotated & Match error ($^\circ$)\\\midrule
		EquiSSL bottleneck & 7.70 & 7.34 & 7.96\\
		EquiSSL multiscale & 9.74 & 9.72 & 5.33\\
		DINOv3-L + 360°-JEPA-P & 52.12 & 50.95 & 29.76\\
		DINOv3-L + 360°-JEPA-C & 51.80 & 50.07 & 26.99\\
		MTPano-140k & 52.68 & 46.05 & 42.01\\
		MTPano-85k (epoch 1) & 52.63 & 47.41 & 38.51\\
		\bottomrule\end{tabular}\end{table*}

\subsection{Later Checkpoints of Task-Prior Adaptation}
Evaluating six checkpoints across the $60{,}328$-step ($\approx22.71$-pass) MTPano-85k run alongside one-pass DINOv3-L 360°-JEPA-P ($52.12$ upright and $50.95$ rotated mIoU: $-0.51$ and $+3.53$ vs.\ epoch-1 MTPano before rounding) shows that upright mIoU changes little ($52.63\to52.70$) and rotated mIoU decreases from $47.41$ to $46.39$ (Table~\ref{tab:mtp-later}).

\begin{table*}[tbp]\centering\footnotesize\setlength{\tabcolsep}{4pt}\caption{\textbf{Frozen transfer across six MTPano-85k checkpoints alongside one-pass 360°-JEPA-P and released MTPano-140k.}}\label{tab:mtp-later}\begin{tabular}{lrrrrrrrr}\toprule
		& & \multicolumn{6}{c}{MTPano-85k} & Released\\
		\cmidrule(lr){3-8}
		Metric & 360°-JEPA-P & Ep. 1 & Ep. 5 & Ep. 10 & Ep. 15 & Ep. 20 & Final & MTPano-140k\\\midrule
		Upright mIoU & 52.12 & 52.63 & 52.48 & 52.48 & 52.56 & 52.62 & 52.70 & 52.68\\
		Rotated mIoU & 50.95 & 47.41 & 46.98 & 46.20 & 46.19 & 46.35 & 46.39 & 46.05\\
		Relative drop (\%) & 2.25 & 9.90 & 10.49 & 11.97 & 12.12 & 11.92 & 11.98 & 12.59\\
		Depth $\delta_1$ & 75.86 & 77.61 & 75.94 & 73.74 & 72.37 & 75.03 & 74.74 & 80.29\\
		Depth RMSE & 0.3029 & 0.2987 & 0.3021 & 0.3102 & 0.3151 & 0.3095 & 0.3103 & 0.2772\\
		Depth AbsRel & 0.1755 & 0.1591 & 0.1632 & 0.1693 & 0.1725 & 0.1677 & 0.1691 & 0.1485\\
		Scene top-1 & 86.33 & 87.13 & 86.60 & 87.13 & 86.06 & 84.99 & 84.99 & 87.13\\
		PCK@.05 & 48.64 & 50.12 & 51.36 & 52.85 & 51.86 & 50.87 & 49.88 & 52.61\\
		PCK@.10 & 76.92 & 77.92 & 78.16 & 79.90 & 79.65 & 79.16 & 79.16 & 79.40\\
		\bottomrule\end{tabular}\end{table*}

\subsection{Three-Seed Mask-Ratio and Feature-Equivariance Replications}
Tables~\ref{tab:maskratio-3seed} and~\ref{tab:latL-3seed} report three-seed replications (seeds 42, 43, and 44) of the DINOv3-L continuous mask-ratio factorial ($48.82\pm0.63$ vs.\ $39.24\pm2.44$ rotated mIoU for Cross vs.\ Same at $0\%$ masking) and predictor-free latitude-grouped encoder feature agreement across DINOv3-L and V-JEPA~2.1-L adaptations.

\begin{table*}[tbp]\centering\footnotesize\setlength{\tabcolsep}{5pt}
	\caption{\textbf{Three-seed DINOv3-L continuous mask-ratio study ($2{,}656$ updates; mean $\pm$ sample SD across seeds 42, 43, and 44).}}\label{tab:maskratio-3seed}
	\begin{tabular}{lrrrr}\toprule
		Frame & Mask & Upright & Rotated & GPU-hours\\\midrule
		Same & 0\% & 44.36 $\pm$ 2.27 & 39.24 $\pm$ 2.44 & 1.15 $\pm$ 0.01\\
		Same & 25\% & 50.20 $\pm$ 0.50 & 47.66 $\pm$ 1.10 & 1.22 $\pm$ 0.12\\
		Same & 50\% & 51.47 $\pm$ 0.34 & 48.85 $\pm$ 0.43 & 1.23 $\pm$ 0.01\\
		Same & 75\% & 50.23 $\pm$ 0.14 & 46.81 $\pm$ 0.26 & 1.17 $\pm$ 0.03\\
		Cross & 0\% & 49.17 $\pm$ 0.61 & 48.82 $\pm$ 0.63 & 1.19 $\pm$ 0.02\\
		Cross & 25\% & 51.39 $\pm$ 0.86 & 50.39 $\pm$ 0.84 & 1.19 $\pm$ 0.07\\
		Cross & 50\% & 51.60 $\pm$ 0.19 & 50.04 $\pm$ 0.22 & 1.19 $\pm$ 0.04\\
		Cross & 75\% & 51.29 $\pm$ 0.04 & 49.77 $\pm$ 0.50 & 1.12 $\pm$ 0.02\\
		\bottomrule\end{tabular}
\end{table*}

\begin{table*}[tbp]\centering\footnotesize\setlength{\tabcolsep}{5pt}
	\caption{\textbf{Three-seed predictor-free encoder feature agreement under bounded $[0^\circ,90^\circ]$ rotation on $48$ panoramas (mean $\pm$ sample SD across seeds 42, 43, and 44).}}\label{tab:latL-3seed}
	\begin{tabular}{lrrrr}\toprule
		Adapted encoder & $0$--$30^\circ$ & $30$--$60^\circ$ & $60$--$90^\circ$ & Margin\\\midrule
		DINOv3-L + Same-frame P & 0.825 $\pm$ 0.007 & 0.792 $\pm$ 0.008 & 0.690 $\pm$ 0.012 & 0.362 $\pm$ 0.018\\
		DINOv3-L + \textbf{360°-JEPA-P} & 0.897 $\pm$ 0.001 & 0.885 $\pm$ 0.001 & 0.828 $\pm$ 0.002 & 0.418 $\pm$ 0.023\\
		DINOv3-L + Same-frame C & 0.857 $\pm$ 0.008 & 0.834 $\pm$ 0.008 & 0.729 $\pm$ 0.014 & 0.316 $\pm$ 0.005\\
		DINOv3-L + \textbf{360°-JEPA-C} & 0.923 $\pm$ 0.005 & 0.915 $\pm$ 0.006 & 0.872 $\pm$ 0.011 & 0.398 $\pm$ 0.005\\\midrule
		V-JEPA 2.1-L + Upright same-frame JEPA & 0.786 $\pm$ 0.008 & 0.778 $\pm$ 0.009 & 0.691 $\pm$ 0.017 & 0.214 $\pm$ 0.015\\
		V-JEPA 2.1-L + Shared-rotation JEPA & 0.790 $\pm$ 0.006 & 0.781 $\pm$ 0.005 & 0.707 $\pm$ 0.005 & 0.216 $\pm$ 0.003\\
		V-JEPA 2.1-L + Cross-rotation iBOT (\textbf{360°-JEPA-P}) & 0.867 $\pm$ 0.001 & 0.851 $\pm$ 0.002 & 0.773 $\pm$ 0.004 & 0.397 $\pm$ 0.006\\
		V-JEPA 2.1-L + \textbf{360°-JEPA-C} & 0.956 $\pm$ 0.000 & 0.952 $\pm$ 0.000 & 0.926 $\pm$ 0.000 & 0.258 $\pm$ 0.007\\
		\bottomrule\end{tabular}\end{table*}

\section{Encoder Scaling Details}\label{sec:model-scaling-details}
Table~\ref{tab:model-scaling-results} reports the six DINOv3 continuous cross-frame endpoints shown in Fig.~\ref{fig:model-scaling} ($R_0$ is reconstructed from paired $\Delta R$ gains; at $300\mathrm{M}$, the matched same-frame checkpoint scores $49.32$ rotated mIoU).

\begin{table*}[tbp]
\caption{\textbf{DINOv3 encoder scaling under the fixed 85k, one-pass continuous cross-frame recipe.} $R_0$ denotes unadapted rotated mIoU and $\Delta R$ the adaptation gain.}\label{tab:model-scaling-results}
\centering\footnotesize\setlength{\tabcolsep}{5pt}
\begin{tabular}{llrrrrr}\toprule
Encoder & Params & Upright & Rotated & $\delta_1$ & $R_0$ & $\Delta R$\\\midrule
S   & 21M  & 41.35 & 38.26 & 61.71 & 29.30 & +8.96\\
S+  & 29M  & 44.08 & 42.62 & 60.98 & 31.91 & +10.71\\
B   & 86M  & 47.74 & 45.58 & 74.93 & 38.85 & +6.73\\
L   & 300M & 51.38 & 49.85 & 77.89 & 46.08 & +3.77\\
H+  & 840M & 52.71 & 52.85 & 77.73 & 48.79 & +4.06\\
7B  & 6.7B & 54.98 & 54.49 & 82.12 & 50.42 & +4.07\\\bottomrule
\end{tabular}\end{table*}

\paragraph{Fitting protocol.}
For each metric independently, we minimize squared residuals over the five smaller encoders $N\in\{0.021,\allowbreak 0.029,\allowbreak 0.086,\allowbreak 0.300,\allowbreak 0.840\}$ subject to $\max_{i\leq 5} P_i \leq P_\infty \leq 100$, $0\leq A\leq 1000$, and $10^{-7}\leq\alpha\leq 5$ across nine initializations, and evaluate the unrounded curve at $N=6.7$ (Table~\ref{tab:model-scaling-fits}). Here $P_\infty$ is a curve-fitting parameter rather than a theoretical upper bound.

\begin{table*}[tbp]
\caption{\textbf{Saturating power-law fits using only the five encoders up to 840M parameters, evaluated at 6.7B.}}\label{tab:model-scaling-fits}
\centering\footnotesize
\begin{tabular}{lrrrrrr}\toprule
Metric & $P_{\infty}$ & $A$ & $\alpha$ & Predicted 7B & Measured 7B & Abs. error\\\midrule
Upright mIoU & 55.31815 & 2.38499 & 0.45134 & 54.31 & 54.98 & 0.67\\
Rotated mIoU & 60.07078 & 7.11926 & 0.27699 & 55.87 & 54.49 & 1.38\\
Depth $\delta_1$ & 79.89904 & 1.01105 & 0.77403 & 79.67 & 82.12 & 2.45\\
\bottomrule
\end{tabular}\end{table*}

\subsection{Matched Frame, Data, and Update Budgets Across Scales}
Holding the $384$-width predictor, learning rates ($2\times10^{-5}$ encoder, $10^{-4}$ predictor), batch size $32$, and downstream readouts fixed across DINOv3 sizes separates target frame, candidate pool size, and update count. Across all six sizes and all three paired seeds, cross-frame prediction improves rotated mIoU over same-frame prediction in every pair; the paired gap is largest on S--B because smaller encoders drop below initialization under same-frame adaptation at $2\times10^{-5}$ ($38.85\to20.35$ on B), whereas L--7B improve even in the same frame ($46.08\to49.32$ on L) and gain a further $+0.91$ to $+2.98$ points from cross-frame targets. Varying candidate pool size from $8{,}500$ to $140{,}000$ images at $84{,}992$ fixed presentations yields stable accuracy across scales ($54.49$ vs.\ $54.45$ rotated mIoU on 7B at $85\mathrm{k}$ vs.\ $140\mathrm{k}$). Extending constant-rate $2\times10^{-5}$ training to $26{,}560$ updates ($10$ passes) lowers rotated mIoU across S--H+ ($52.85\to52.53\to38.86$ at $1, 5, 10$ passes on H+). On H+, widening the predictor from $384$ to $768$ at $2\times10^{-5}$ changes rotated mIoU from $52.85$ to $52.51$; on 7B, widening the predictor from $384$ to $1{,}024$ changes rotated mIoU from $54.49$ to $54.35$ and polar mIoU from $51.68$ to $53.29$.

\begin{table*}[tbp]\centering\footnotesize\setlength{\tabcolsep}{5pt}
\caption{\textbf{Effect of cross-frame target transport across DINOv3 scales ($2{,}656$ updates).} Left columns report rotated test mIoU; right columns report within-seed cross-minus-same differences across seeds 42, 43, and 44.}
\begin{tabular}{lrrrrrrr}\toprule
Encoder & Original & Same & Cross & $\Delta_{42}$ & $\Delta_{43}$ & $\Delta_{44}$ & Mean $\pm$ SD\\\midrule
S & 29.30 & 17.98 & 38.26 & 20.27 & 19.75 & 18.84 & 19.62 $\pm$ 0.72\\
S+ & 31.91 & 19.03 & 42.62 & 23.59 & 24.12 & 22.18 & 23.30 $\pm$ 1.00\\
B & 38.85 & 20.35 & 45.58 & 25.23 & 24.36 & 22.37 & 23.99 $\pm$ 1.47\\
L & 46.08 & 49.32 & 49.85 & 0.52 & 0.83 & 1.38 & 0.91 $\pm$ 0.44\\
H+ & 48.79 & 51.11 & 52.85 & 1.73 & 1.36 & 1.47 & 1.52 $\pm$ 0.19\\
7B & 50.42 & 51.93 & 54.49 & 2.56 & 3.22 & 3.15 & 2.98 $\pm$ 0.36\\
\bottomrule\end{tabular}\end{table*}

\begin{table*}[tbp]\centering\footnotesize\setlength{\tabcolsep}{5pt}
\caption{\textbf{Candidate data-pool size at $84{,}992$ fixed presentations.} Entries report rotated test mIoU (\%). Pools up to $42{,}500$ are nested source-stratified subsets of the $85\mathrm{k}$ pool. At all six sizes the 140k pool supplies 84,992 distinct images over 2,656 updates.}
\begin{tabular}{lrrrrr}\toprule
Encoder & 8,500 & 17,000 & 42,500 & 85,000 & 140,000\\\midrule
S & 37.87 & 38.00 & 37.77 & 38.26 & 38.01\\
S+ & 41.23 & 41.85 & 42.07 & 42.62 & 41.98\\
B & 44.89 & 44.66 & 45.20 & 45.58 & 45.01\\
L & 50.23 & 49.97 & 50.82 & 49.85 & 52.03\\
H+ & 52.92 & 53.03 & 52.83 & 52.85 & 52.48\\
7B & 54.19 & 54.56 & 54.11 & 54.49 & 54.45\\
\bottomrule\end{tabular}\end{table*}

\begin{table*}[tbp]\centering\footnotesize\setlength{\tabcolsep}{5pt}
\caption{\textbf{Cross-frame rotated test mIoU across optimizer updates on the 85k pool (constant $2\times10^{-5}$ encoder LR).}}
\begin{tabular}{lrrrrrr}\toprule
Encoder & 664 & 1,328 & 2,656 & 5,312 & 13,280 & 26,560\\\midrule
S & 36.68 & 37.84 & 38.26 & 37.17 & 32.88 & 32.42\\
S+ & 40.80 & 42.13 & 42.62 & 36.72 & 30.05 & 30.18\\
B & 45.90 & 45.90 & 45.58 & 36.32 & 30.67 & 30.29\\
L & 50.19 & 49.82 & 49.85 & 49.50 & 44.40 & 32.52\\
H+ & 52.29 & 52.48 & 52.85 & 52.62 & 52.53 & 38.86\\
7B & 53.75 & 54.21 & 54.49 & 54.80 & 54.17 & 52.87\\
\bottomrule\end{tabular}\end{table*}

\begin{table*}[tbp]\centering\footnotesize\setlength{\tabcolsep}{5pt}
\caption{\textbf{Predictor width and encoder learning-rate sensitivity on H+ and 7B (one pass, Area~5 test mIoU).}}
\begin{tabular}{lrrrrr}\toprule
Encoder & Width & Encoder LR & Rotated & Upright & Polar\\\midrule
H+ & 384 & 2e-05 & 52.85 & 52.71 & 51.07\\
H+ & 384 & 5e-06 & 52.28 & 52.40 & 48.30\\
H+ & 384 & 2e-06 & 52.41 & 52.47 & 46.51\\
H+ & 768 & 2e-05 & 52.51 & 52.72 & 51.06\\
H+ & 768 & 5e-06 & 52.95 & 53.01 & 50.77\\
H+ & 768 & 2e-06 & 52.92 & 52.67 & 49.33\\
7B & 384 & 2e-05 & 54.49 & 54.98 & 51.68\\
7B & 384 & 5e-06 & 53.84 & 54.29 & 51.92\\
7B & 384 & 2e-06 & 54.08 & 54.42 & 51.69\\
7B & 1024 & 2e-05 & 54.35 & 54.74 & 53.29\\
7B & 1024 & 5e-06 & 54.07 & 54.22 & 53.51\\
7B & 1024 & 2e-06 & 54.32 & 54.44 & 52.82\\
\bottomrule\end{tabular}\end{table*}

\paragraph{Training duration at 7B.}
At one, two, five, and ten passes, the 7B encoder reaches 54.49, 54.80, 54.17, and 52.87 rotated mIoU. Among these budgets, two passes give the lowest median ray-matching error ($7.79^\circ$), while one pass gives the highest upright mIoU ($54.98$). The two-, five-, and ten-pass checkpoints come from a single trajectory.

\section{Further Adaptation, Restoration, and Control Studies}\label{sec:further-studies}
\subsection{TaskPrompter with Matched Panoramic Supervision}
We train TaskPrompter-L/16 (initialized from official ImageNet-21k/1k 384px AugReg ViT-L/16 weights) on the ordered $85\mathrm{k}$ manifest and 150-class semantic, metric-depth, and surface-normal pseudo-labels used in MTPano-85k ($256\times512$ inputs; loss weights $1, 1, 10$; batch 32; Adam LR $10^{-5}$, $0.9$-power polynomial decay, weight decay $10^{-6}$, gradient clip $10$). Freezing post-prompt shared patch tokens up to $40{,}000$ updates ($15$ epochs plus $160$ updates), depth $\delta_1$ increases from $61.22\%$ at epoch 1 to $65.06\%$ at step $40{,}000$ and scene Top-1 peaks at epoch 1 ($88.74\%$), while rotated mIoU stays between $31.66$ and $32.46$.

\begin{table*}[tbp]\centering\footnotesize\setlength{\tabcolsep}{4pt}
\caption{\textbf{TaskPrompter-L/16 frozen transfer across panoramic adaptation steps on the 85k pseudo-labeled corpus.}}
\begin{tabular}{lrrrrrrr}\toprule
Step & Upright & Rotated & $\delta_1$ & RMSE & AbsRel & Scene & Pose\\\midrule
2656 & 42.36 & 31.66 & 61.22 & 0.3480 & 0.2265 & 88.74 & 76.67\\
13280 & 43.74 & 32.46 & 56.96 & 0.3513 & 0.2293 & 86.86 & 78.91\\
26560 & 44.79 & 31.96 & 62.93 & 0.3360 & 0.2133 & 86.33 & 77.92\\
39840 & 44.56 & 32.16 & 64.88 & 0.3283 & 0.2088 & 86.60 & 77.17\\
40000 & 44.59 & 32.20 & 65.06 & 0.3280 & 0.2081 & 86.60 & 77.17\\
\bottomrule\end{tabular}\end{table*}

\subsection{PanoEnhance-10K: A Dataset for Panoramic Image Enhancement}\label{sec:panoenhance}
We contribute \textbf{PanoEnhance-10K}, a paired outdoor enhancement benchmark of $10{,}000$ distinct $512\times1024$ CC BY-SA 4.0 street panoramas from $3{,}140$ Panoramax sequences, each paired with three pixel-aligned synthetic degradations—\emph{rain} (falling droplets, occlusion, and veiling), \emph{fog} (depth-dependent scattering from 12-view perspective radial depth capped at $65.5\,\mathrm{m}$), and \emph{camera noise} (Bayer sampling, shot/read noise, banding, pixel-response variation, demosaicing, and JPEG compression)—totaling $30{,}000$ pairs. Sequence-disjoint splits ($8{,}000 / 1{,}000 / 1{,}000$ viewpoints; $24{,}000 / 3{,}000 / 3{,}000$ pairs) enforce $\geq200\,\mathrm{m}$ within-split and $\geq1\,\mathrm{km}$ cross-split camera spacing, hash-screened against our $100\mathrm{k}$ pretraining manifest with per-record checksums. Metadata identify the photographer, original source URL and license for each photograph and its adaptations. Spatial spacing and sequence isolation reduce near-duplicate viewpoints; the digest check detects exact file matches. A three-layer RGB sanity network ($192$ training images, eight $64\times64$ crops, $250$ Adam updates) raises validation crop PSNR across $96$ panoramas from $22.89$ to $25.02\,\mathrm{dB}$ on rain, $12.44$ to $15.54\,\mathrm{dB}$ on fog, and $29.64$ to $31.18\,\mathrm{dB}$ on noise.

We benchmark unadapted DINOv3-L, epoch-100 EquiSSL, full-schedule MTPano-85k ($60{,}328$ updates), and one-pass \textbf{360°-JEPA-P} ($2{,}656$ updates) on $256\times512$ degraded inputs (blocks 6, 12, 18, 24 for ViTs; four resampled spherical levels for EquiSSL on $16\times32$). All $24$ heads train for 8 epochs ($4{,}000$ AdamW updates, batch 16, cosine LR $3\times10^{-4}\to3\times10^{-5}$, one $128\times128$ solid-angle $L_1$ crop per image/epoch) and are evaluated on all $1{,}000$ test panoramas at $512\times1024$ using either an \emph{RGB-assisted} residual head (Table~\ref{tab:panoenhance-rgb}) or a \emph{feature-only} coordinate head without pixel skip connections (Table~\ref{tab:panoenhance-features}). With RGB assistance, 360°-JEPA-P improves PSNR over DINOv3-L by $+0.07\,\mathrm{dB}$ on rain and $+0.10\,\mathrm{dB}$ on fog ($33.48$ vs.\ $33.51\,\mathrm{dB}$ on noise). With features alone, 360°-JEPA-P achieves the highest PSNR and SSIM among all four encoders on every task, gaining $+0.32$, $+0.13$, and $+0.42\,\mathrm{dB}$ over DINOv3-L on rain, fog ($12.39\to20.35\,\mathrm{dB}$), and noise, while comparison against input PSNR underscores the dominant role of direct pixel skip connections for high-frequency detail.

\begin{table*}[tbp]\centering\footnotesize\caption{\textbf{RGB-assisted readout on PanoEnhance-10K ($1{,}000$ test panoramas per task).}}\label{tab:panoenhance-rgb}
\begin{tabular}{llrrrr}\toprule Task & Encoder & PSNR & WS-PSNR & SSIM & WS-SSIM\\\midrule
Rain & Input & 22.61 & 20.97 & 0.8556 & 0.8079\\
 & DINOv3-L & 32.33 & 30.87 & 0.9375 & 0.9179\\
 & EquiSSL & 27.79 & 26.44 & 0.8927 & 0.8578\\
 & MTPano-85k Final & 32.34 & 30.86 & 0.9379 & 0.9180\\
 & 360°-JEPA-P & 32.40 & 30.95 & 0.9346 & 0.9140\\\midrule
Fog & Input & 12.39 & 11.12 & 0.7546 & 0.7027\\
 & DINOv3-L & 24.53 & 23.34 & 0.8919 & 0.8605\\
 & EquiSSL & 18.07 & 16.76 & 0.8375 & 0.7899\\
 & MTPano-85k Final & 24.26 & 23.02 & 0.8850 & 0.8488\\
 & 360°-JEPA-P & 24.63 & 23.44 & 0.8886 & 0.8538\\\midrule
Camera noise & Input & 29.85 & 29.62 & 0.8212 & 0.8243\\
 & DINOv3-L & 33.51 & 32.83 & 0.9274 & 0.9168\\
 & EquiSSL & 32.53 & 31.96 & 0.9074 & 0.8973\\
 & MTPano-85k Final & 33.52 & 32.85 & 0.9275 & 0.9169\\
 & 360°-JEPA-P & 33.48 & 32.81 & 0.9275 & 0.9169\\
\bottomrule\end{tabular}\end{table*}

\subsection{Additional Scaling and Long-Training Controls}
At 7B, same-frame training gives rotated mIoUs of 51.93, 51.23 and 51.31 at seeds 42, 43 and 44. The paired cross-frame runs score 54.49, 54.45 and 54.46. The within-seed gain is $2.98\pm0.36$ points (mean and sample standard deviation). On DINOv3-L, varying the constant encoder learning rate over $26{,}560$ updates ($10$ passes, $14.11$ vs.\ $14.16$ GPU-hours) removes the long-run degradation seen at $2\times10^{-5}$: at $5\times10^{-7}$, accuracy increases monotonically to $52.13$ upright and $51.51$ rotated mIoU. Separately, pose-diversity sampling across $3{,}461$ Holo360D poses in $58$ scenes raises median nearest-neighbor pose distance from $0.76$ to $2.11$ while lowering 90th-percentile candidate-to-selected distance from $3.90$ to $2.74$.

\begin{table*}[tbp]\centering\footnotesize\setlength{\tabcolsep}{4pt}
\caption{\textbf{Long-training DINOv3-L segmentation across constant encoder learning rates.} Top: upright / rotated Area~5 mIoU along three trajectories. Bottom: all nine rates after one and ten passes.}
\begin{tabular}{lrrr}\toprule
Updates & $10^{-7}$ & $5\times10^{-7}$ & $2\times10^{-5}$\\\midrule
664 & 51.24 / 47.30 & 51.41 / 48.74 & 51.69 / 50.19\\
1328 & 51.35 / 47.90 & 51.57 / 49.40 & 51.56 / 49.82\\
2656 & 51.39 / 48.42 & 51.73 / 50.08 & 51.38 / 49.85\\
5312 & 51.47 / 48.96 & 51.82 / 50.49 & 50.58 / 49.50\\
7968 & 51.53 / 49.33 & 51.88 / 50.71 & --\\
13280 & 51.58 / 49.71 & 51.97 / 51.02 & 45.68 / 44.40\\
21248 & 51.64 / 49.92 & 52.11 / 51.37 & --\\
26560 & 51.65 / 49.99 & 52.13 / 51.51 & 33.76 / 32.52\\
\midrule Encoder LR & Upright / rotated (1 pass) & Upright / rotated (10 passes)\\\midrule
1e-07 & 51.39 / 48.42 & 51.65 / 49.99\\
5e-07 & 51.73 / 50.08 & 52.13 / 51.51\\
1e-06 & 51.82 / 50.53 & 52.57 / 52.02\\
2e-06 & 51.87 / 50.94 & 52.91 / 52.45\\
5e-06 & 52.13 / 51.30 & 49.43 / 48.60\\
1e-05 & 52.28 / 51.20 & 43.00 / 41.98\\
2e-05 & 51.38 / 49.85 & 33.76 / 32.52\\
5e-05 & 51.41 / 50.58 & 27.27 / 24.40\\
0.0001 & 50.36 / 49.63 & 29.44 / 28.68\\
\bottomrule\end{tabular}\end{table*}

\paragraph{Learning-rate schedules.}
At the fixed encoder rate $2\times10^{-6}$, increasing training from one to ten passes improves upright / rotated mIoU from 51.87 / 50.94 to 52.91 / 52.45. At the same peak rate and ten-pass budget, cosine decay lowers rotated mIoU to 52.11.

\begin{table*}[tbp]\centering\footnotesize\setlength{\tabcolsep}{5pt}
\caption{\textbf{Encoder learning-rate schedules on 85k panoramas after 26,560 updates.} Fixed-rate counterparts appear in the preceding table.}
\begin{tabular}{llrr}\toprule
Peak LR & Schedule & Upright & Rotated\\\midrule
2e-05 & Cosine to zero & 41.73 & 39.76\\
2e-05 & Cosine to 10\% & 37.55 & 35.15\\
2e-05 & Linear & 41.33 & 39.31\\
2e-05 & Warmup + cosine & 41.05 & 39.58\\
2e-05 & Warmup + linear & 40.91 & 39.48\\
2e-05 & Exponential & 46.38 & 44.83\\
2e-05 & Step decay & 50.12 & 49.25\\
2e-05 & Warmup, stable, decay & 33.10 & 32.00\\
2e-05 & Inverse & 47.54 & 45.91\\\midrule
1e-06 & Cosine to 10\% & 52.34 & 51.79\\
1e-06 & Warmup + cosine & 52.33 & 51.78\\
1e-06 & Warmup, stable, decay & 52.49 & 51.89\\
2e-06 & Cosine to 10\% & 52.75 & 52.11\\
2e-06 & Warmup + cosine & 52.75 & 52.19\\
2e-06 & Warmup, stable, decay & 52.88 & 52.48\\
5e-06 & Cosine to 10\% & 51.59 & 50.64\\
5e-06 & Warmup + cosine & 50.63 & 49.50\\
5e-06 & Warmup, stable, decay & 49.01 & 47.95\\
1e-05 & Cosine to 10\% & 47.87 & 46.49\\
1e-05 & Warmup + cosine & 48.16 & 46.87\\
1e-05 & Warmup, stable, decay & 44.14 & 42.69\\
\bottomrule\end{tabular}\end{table*}
\paragraph{Pool size and repeated exposure.}
We compare candidate pools at fixed numbers of cumulative image presentations, evaluating checkpoints along each multi-pass pool trajectory.

\begin{table*}[tbp]\centering\footnotesize\setlength{\tabcolsep}{4pt}
\caption{Rotated mIoU at matched cumulative image presentations. Column headings give actual image counts. A pool can be revisited within a training run.}
\begin{tabular}{lrrrrr}\toprule
Pool & 16,992 & 42,496 & 84,992 & 169,984 & 424,992\\\midrule
8,500 & 49.91 & 50.26 & 50.47 & 49.20 & 42.91\\
17,000 & 49.54 & 50.34 & 50.41 & 49.30 & 45.48\\
42,500 & 49.50 & 50.57 & 50.43 & 48.37 & 41.95\\
85,000 & 50.38 & 50.74 & 51.07 & 51.25 & 46.13\\
140,000 & 50.00 & 51.00 & 51.94 & 51.92 & 41.74\\
\bottomrule\end{tabular}\end{table*}
\paragraph{Diversity of viewpoints and prediction tasks.}
At 84,992 image presentations, sampling for scene diversity improves rotated mIoU over the random reference by 1.22 points on the 8,500-image pool and 1.25 on the 17,000-image pool. The camera-pose variant changes rotated mIoU by $-0.06$ points on the smaller pool. We also repeat each image with either fixed or resampled rotations and masks to distinguish diversity of the prediction task from diversity of the images.

\begin{table*}[tbp]\centering\footnotesize\setlength{\tabcolsep}{5pt}
\caption{\textbf{Curated pool sampling at fixed exposure ($84{,}992$ presentations).} Differences are relative to random sampling at the same pool size and seed.}
\begin{tabular}{lrrr}\toprule
Sampling strategy & Pool & Rotated & $\Delta$ rotated\\\midrule
Scene diversity & 8,500 & 51.46 & +1.22\\
Camera pose & 8,500 & 50.17 & -0.06\\
Feature diversity & 8,500 & 49.70 & -0.54\\
Scene diversity & 17,000 & 51.22 & +1.25\\
Feature diversity & 17,000 & 49.87 & -0.10\\
\bottomrule\end{tabular}\end{table*}

\begin{table*}[tbp]\centering\footnotesize\setlength{\tabcolsep}{4pt}
\caption{Fixed versus resampled assignments at 2,656 updates. The first term in each column describes rotation and the second describes masking. Entries give rotated mIoU.}
\begin{tabular}{lrrrr}\toprule
Pool & Fixed / fixed & Fixed / resampled & Resampled / fixed & Resampled / resampled\\\midrule
8500 & 50.15 & 49.97 & 51.44 & 50.23\\
17000 & 50.40 & 51.02 & 50.26 & 49.97\\
\bottomrule\end{tabular}\end{table*}

\subsection{Predictor, Teacher, Rotation, Perspective, and Distortion Controls}
Starting from DINOv3-L on the $85\mathrm{k}$ pool, we evaluate predictor depth/width and MLP variants, teacher update schedules (five-pass endpoints for frozen, $\mathrm{EMA}=0.996$, and $\mathrm{EMA}=0.999$ teachers), continuous matching losses, teacher longitude context spans, mixed visible/masked target frames, and training rotation distributions. Expanding training rotations from bounded $[0^\circ,90^\circ]$ tilts to $[0^\circ,180^\circ]$ or full $\mathrm{SO}(3)$ Haar sampling maintains segmentation through $180^\circ$ inversion ($49.46$ and $50.76$ mIoU at $180^\circ$, versus $36.19$ for $[0^\circ,90^\circ]$ and $21.90$ for yaw-only), with lower linear depth $\delta_1$ on Haar ($71.56\%$).

Perspective transfer on ADE20K ($20{,}210/2{,}000$) and NYUv2 ($795/654$) with 8-epoch heads, along with partial-field evaluations on 360°-JEPA-P (at $60^\circ$ horizontal coverage, mIoU moves from $56.87$ to $52.68$ and depth from $74.68\%$ to $64.24\%$; at $120^\circ$ coverage, $57.34$ to $55.53$ mIoU and $75.12\%$ to $68.20\%$ depth), confirms strong retention on bounded fields of view. Finally, sampling $2{,}048$ rays per Area~5 panorama, excluding rays within approximately $5^\circ$ of a pole in either frame, and binning matched rays into five equal-count quintiles by warp-Jacobian shape distortion $\log(\sigma_1/\sigma_2)$ (retaining the natural class and latitude composition of each bin) shows that between the lowest ($Q_1$) and highest ($Q_5$) distortion quintiles, same-frame P feature cosine drops from $0.927$ to $0.672$, whereas cross-frame 360°-JEPA-P ($0.951\to0.820$) and 360°-JEPA-C ($0.967\to0.894$) maintain high feature agreement and stable mIoU.

\begin{table*}[tbp]\footnotesize
\begin{minipage}[t]{0.485\textwidth}\centering
\centering\footnotesize\setlength{\tabcolsep}{2.5pt}
\caption{\textbf{Predictor capacity and teacher update controls on DINOv3-L.} Frozen, EMA $0.996$, and EMA $0.999$ teacher rows report five-pass endpoints.}
\begin{tabular}{llrrr}\toprule
Factor & Condition & Upright & Rotated & $\delta_1$\\\midrule
Predictor & 1 block, 384 & 49.74 & 48.71 & 76.10\\
Predictor & 2 blocks, 384 & 50.61 & 49.71 & 77.75\\
Predictor & 4 blocks, 384 & 51.10 & 50.27 & 78.90\\
Predictor & 6 blocks, 384 & 52.39 & 51.65 & 79.09\\
Predictor & 8 blocks, 384 & 52.08 & 51.51 & 79.19\\
Predictor & 12 blocks, 384 & 52.33 & 51.62 & 78.14\\
Predictor & 12 blocks, 192 & 50.14 & 49.02 & 77.71\\
Predictor & 12 blocks, 768 & 52.23 & 51.31 & 76.87\\
Predictor & MLP, 384 & 49.10 & 47.87 & 75.04\\\midrule
Teacher & Frozen & 52.69 & 52.85 & 76.53\\
Teacher & EMA 0.99 & 50.60 & 48.54 & 77.66\\
Teacher & EMA 0.996 (5 passes) & 44.96 & 44.57 & 77.81\\
Teacher & EMA 0.999 (5 passes) & 51.70 & 51.46 & 73.13\\
Teacher & EMA 0.9999 & 52.61 & 51.62 & 76.68\\
Teacher & Scheduled EMA & 52.33 & 51.01 & 78.52\\
Teacher & Shared weights & 47.31 & 45.17 & 76.48\\
\bottomrule\end{tabular}
\end{minipage}\hfill
\begin{minipage}[t]{0.485\textwidth}\centering
\centering\footnotesize\setlength{\tabcolsep}{2.5pt}
\caption{\textbf{Objectives, teacher context spans, mixed target frames, and training rotation distributions on DINOv3-L.}}
\begin{tabular}{llrrr}\toprule
Factor & Condition & Upright & Rotated & $\delta_1$\\\midrule
Objective & Normalized $L_2$ & 52.51 & 51.46 & 77.92\\
Objective & Smooth regression & 51.73 & 50.05 & 77.63\\
Objective & Cosine & 52.19 & 51.20 & 75.50\\
Objective & Unit-vector $L_2$ & 51.35 & 49.85 & 75.37\\
Objective & Channel probability & 52.05 & 50.70 & 75.50\\
Objective & Signed target & 49.87 & 48.18 & 73.38\\\midrule
Context & $90^\circ$ span & 51.83 & 50.83 & 72.71\\
Context & $180^\circ$ span & 51.56 & 50.50 & 76.09\\
Context & $270^\circ$ span & 51.72 & 50.41 & 75.68\\
Context & $360^\circ$ span & 51.59 & 50.27 & 75.40\\\midrule
Frame & C, masked cross & 50.85 & 48.45 & 78.80\\
Frame & C, visible cross & 51.67 & 49.77 & 77.12\\
Frame & P, masked cross & 51.99 & 50.27 & 75.62\\
Frame & P, visible cross & 52.59 & 51.29 & 74.99\\\midrule
Rotation & Yaw only & 51.96 & 42.68 & 77.33\\
Rotation & Bounded $[0^\circ,30^\circ]$ & 51.22 & 46.53 & 78.16\\
Rotation & Bounded $[0^\circ,60^\circ]$ & 51.31 & 49.45 & 77.39\\
Rotation & Bounded $[0^\circ,135^\circ]$ & 52.12 & 51.43 & 76.70\\
Rotation & Bounded $[0^\circ,180^\circ]$ & 51.92 & 51.28 & 74.54\\
Rotation & $\mathrm{SO}(3)$ Haar & 52.68 & 52.07 & 71.56\\
Rotation & Mixture & 52.10 & 51.06 & 77.12\\
\bottomrule\end{tabular}
\end{minipage}
\end{table*}

\begin{table*}[tbp]\footnotesize
\begin{minipage}[t]{0.485\textwidth}\centering
\centering\footnotesize\setlength{\tabcolsep}{2.5pt}
\caption{\textbf{Perspective transfer on ADE20K segmentation and NYUv2 depth (fixed 8-epoch heads).}}\label{tab:persp-transfer}
\begin{tabular}{lrrrr}\toprule
Checkpoint & ADE mIoU & NYU $\delta_1$ & NYU RMSE & NYU AbsRel\\\midrule
DINOv3-L (unadapted) & 49.77 & 74.70 & 0.63 & 0.17\\
\quad + Same-frame P & 47.04 & 77.55 & 0.59 & 0.15\\
\quad + \textbf{360°-JEPA-P} & 47.97 & 77.52 & 0.59 & 0.15\\
\quad + Same-frame C & 44.80 & 76.59 & 0.61 & 0.16\\
\quad + \textbf{360°-JEPA-C} & 45.30 & 75.60 & 0.61 & 0.16\\\midrule
MTPano-85k (1 pass) & 49.20 & 78.01 & 0.58 & 0.15\\
MTPano-140k & 50.24 & 79.81 & 0.55 & 0.14\\
\bottomrule\end{tabular}
\end{minipage}\hfill
\begin{minipage}[t]{0.485\textwidth}\centering
\centering\footnotesize\setlength{\tabcolsep}{2.5pt}\caption{\textbf{Feature cosine agreement and semantic mIoU on matched rays in the lowest ($Q_1$) and highest ($Q_5$) ERP warp-Jacobian shape-distortion quintiles.}}\label{tab:jacobian-quintiles}
\begin{tabular}{lrrrr}\toprule
Checkpoint & Cosine $Q_1$ & Cosine $Q_5$ & mIoU $Q_1$ & mIoU $Q_5$\\\midrule
DINOv3-L (unadapted) & 0.904 & 0.621 & 46.82 & 32.94\\
\quad + Same-frame P & 0.927 & 0.672 & 48.99 & 47.14\\
\quad + \textbf{360°-JEPA-P} & 0.951 & 0.820 & 48.77 & 48.98\\
\quad + Same-frame C & 0.945 & 0.726 & 47.57 & 43.43\\
\quad + \textbf{360°-JEPA-C} & 0.967 & 0.894 & 48.13 & 47.05\\
\bottomrule\end{tabular}
\end{minipage}
\end{table*}

\begin{table*}[tbp]\centering\footnotesize\setlength{\tabcolsep}{4pt}\caption{\textbf{Test mIoU at fixed rotation angles ($0^\circ$--$180^\circ$) and $\mathrm{SO}(3)$ Haar rotations across training orientation distributions on DINOv3-L.}}\label{tab:so3-angles}
\begin{tabular}{lrrrrrrrrrr}\toprule
Training rotation support & $0^\circ$ & $15^\circ$ & $30^\circ$ & $45^\circ$ & $60^\circ$ & $75^\circ$ & $90^\circ$ & $135^\circ$ & $180^\circ$ & Haar\\\midrule
Yaw only ($\theta_z\in[0^\circ,360^\circ]$) & 51.97 & 50.73 & 49.06 & 46.03 & 40.39 & 31.52 & 25.48 & 20.66 & 21.90 & 24.02\\
Bounded $[0^\circ,30^\circ]$ & 51.22 & 50.90 & 50.05 & 48.36 & 45.24 & 40.57 & 36.63 & 28.93 & 28.11 & 31.98\\
Bounded $[0^\circ,60^\circ]$ & 51.31 & 51.13 & 50.59 & 49.89 & 48.43 & 47.54 & 45.51 & 33.42 & 32.41 & 36.96\\
Bounded $[0^\circ,90^\circ]$ (default) & 51.80 & 51.47 & 50.63 & 50.01 & 49.62 & 48.92 & 47.94 & 38.31 & 36.19 & 40.77\\
Bounded $[0^\circ,135^\circ]$ & 52.12 & 52.08 & 51.48 & 51.63 & 51.49 & 51.06 & 50.87 & 49.70 & 45.90 & 49.56\\
Bounded $[0^\circ,180^\circ]$ & 51.91 & 51.75 & 51.76 & 51.44 & 51.09 & 51.07 & 50.44 & 49.80 & 49.46 & 50.29\\
Uniform $\mathrm{SO}(3)$ Haar & \textbf{52.68} & \textbf{52.59} & \textbf{52.50} & \textbf{52.77} & \textbf{52.32} & \textbf{51.71} & \textbf{51.80} & \textbf{50.63} & \textbf{50.76} & \textbf{50.96}\\
Orientation mixture & 52.10 & 51.87 & 51.35 & 50.68 & 50.33 & 50.02 & 50.14 & 49.09 & 48.56 & 49.44\\
\bottomrule\end{tabular}\end{table*}

\paragraph{Matched teacher-update budgets.}
We evaluate 37 adaptation configurations alongside the four DINOv3-L factorial reference checkpoints. Across the teacher context-span controls ($90^\circ$--$360^\circ$), the student context and supervised rays are shared. Widening the teacher's longitude span from $90^\circ$ to $180^\circ$ increases depth $\delta_1$ from $72.71$ to $76.09$ while rotated mIoU changes from $50.83$ to $50.50$; further widening to $360^\circ$ yields $75.40$ and $50.27$, respectively. Table~\ref{tab:teacher-budget-s42} compares the three extended teacher trajectories at identical update counts. For the $0.996$ EMA teacher, rotated mIoU is $50.40$ after one pass and $44.57$ after five passes. Predictor-capacity comparisons use random predictor initialization, including the 12-block width-384 control.

\begin{table*}[tbp]\centering\footnotesize
\caption{\textbf{Teacher update trajectories at matched training budgets.} Entries give upright mIoU / rotated mIoU / depth $\delta_1$ on a 0--100 scale. One pass contains 2,656 updates.}\label{tab:teacher-budget-s42}
\begin{tabular}{lrrr}\toprule
Updates & Frozen teacher & EMA 0.996 & EMA 0.999\\\midrule
664 & 52.03 / 51.01 / 75.63 & 51.95 / 50.76 / 75.50 & 52.06 / 50.92 / 75.54\\
1,328 & 51.94 / 50.91 / 73.89 & 51.90 / 50.52 / 75.94 & 51.89 / 50.78 / 75.28\\
2,656 & 52.61 / 51.70 / 76.38 & 51.84 / 50.40 / 78.29 & 52.40 / 51.26 / 78.15\\
5,312 & 52.71 / 52.14 / 76.89 & 50.55 / 49.56 / 76.87 & 52.13 / 51.61 / 78.21\\
13,280 & 52.69 / 52.85 / 76.53 & 44.96 / 44.57 / 77.81 & 51.70 / 51.46 / 73.13\\
\bottomrule\end{tabular}\end{table*}
\paragraph{Matched-ray diagnostics.}
Table~\ref{tab:jacobian-quintiles} summarizes matched-ray shape-distortion endpoints across unadapted DINOv3-L and its four same- versus cross-frame adaptations. In the highest shape-distortion quintile ($Q_5$), switching continuous targets from same-frame to cross-frame raises bare-encoder feature cosine from $0.726$ to $0.894$ and semantic mIoU from $43.43$ to $47.05$.

\section{Encoder Learning Rate, Data Scale, and Teacher Updates on DINOv3-L}\label{sec:lr-ema-tenpass}
We study how conservative encoder learning rates, data-pool scale, and teacher momentum stabilize multi-pass adaptation on DINOv3-L, evaluating all checkpoints on the 373 Stanford2D3D Area~5 test panoramas.

\paragraph{Data scale at conservative encoder learning rate.}
We train for five passes at each pool size under constant encoder learning rate $2\times10^{-6}$. Increasing the pool from 8,500 to 42,500 images raises rotated test mIoU by 1.37 points. From 85,000 to 140,000 images, rotated mIoU rises by another 0.22 points. Pool size changes the number of optimizer updates in this comparison, and the 140k pool also changes the source composition.
\begin{table*}[tbp]\centering\footnotesize\setlength{\tabcolsep}{4pt}
\caption{\textbf{Five-pass adaptation across pool sizes at constant encoder learning rate $2\times10^{-6}$, batch size 32, and teacher EMA 0.996.}}
\begin{tabular}{lrrr}\toprule
Pool & Updates & Upright & Rotated\\
\midrule
8,500 & 1,325 & 51.96 & 50.43\\
17,000 & 2,655 & 51.90 & 50.87\\
42,500 & 6,640 & 52.44 & 51.80\\
85,000 & 13,280 & 52.76 & 52.10\\
140,000 & 21,875 & 52.93 & 52.32\\
\bottomrule\end{tabular}\end{table*}
\paragraph{Interaction between encoder learning rate and teacher updates.}
For the teacher sweep we fix the 85k pool, a width-384 predictor with learning rate $10^{-4}$, batch size 32, and 26,560 updates. With encoder rate $2\times10^{-5}$, increasing fixed EMA momentum from 0.996 to 0.9999 raises rotated mIoU from 32.52 to 52.95. Freezing the initial teacher gives 52.81. At encoder rate $2\times10^{-6}$ the same increase in EMA momentum changes rotated mIoU by only 0.17 points. These are within-seed comparisons.

Under the same frozen evaluation, the released MTPano-140k reference reaches 46.05 rotated mIoU and 87.13\% scene Top-1, whereas stabilized ten-pass unlabeled adaptation on plain DINOv3-L reaches $52.95$ rotated mIoU ($+6.90$ over unadapted MTPano-140k's $46.05$); starting directly from task-distilled MTPano hosts combines specialist depth priors with spherical equivariance (Appendix~\ref{sec:mtpano-continuation}).
\begin{table*}[tbp]\centering\footnotesize\setlength{\tabcolsep}{4pt}
\caption{\textbf{Frozen readouts after ten passes on DINOv3-L.} Cosine momentum starts at 0.996; Frozen uses the initial teacher throughout.}\label{tab:tenpass-ema}
\begin{tabular}{lrrrr}\toprule
Encoder LR & Teacher & Upright & Rotated & Scene\\
\midrule
2e-5 & 0.99 & 28.23 & 27.07 & 72.65\\
2e-5 & 0.996 & 33.76 & 32.52 & 78.82\\
2e-5 & 0.999 & 46.78 & 46.35 & 80.43\\
2e-5 & 0.9999 & 53.17 & 52.95 & 85.79\\
2e-5 & Cosine to 1 & 43.31 & 42.71 & 82.84\\
2e-5 & Frozen & 52.75 & 52.81 & 84.99\\
2e-6 & 0.99 & 52.85 & 52.45 & 85.52\\
2e-6 & 0.996 & 52.91 & 52.45 & 85.52\\
2e-6 & 0.999 & 52.83 & 52.33 & 85.79\\
2e-6 & 0.9999 & 52.97 & 52.62 & 85.79\\
2e-6 & Cosine to 1 & 52.86 & 52.38 & 85.52\\
2e-6 & Frozen & 52.60 & 52.34 & 84.72\\
\bottomrule\end{tabular}\end{table*}
\begin{table*}[tbp]\centering\footnotesize\setlength{\tabcolsep}{5pt}
\caption{\textbf{Rotated test mIoU along ten-pass teacher trajectories across optimizer updates on the 85k pool.}}
\begin{tabular}{llrrrrrr}\toprule
Encoder LR & Teacher & 664 & 1,328 & 2,656 & 5,312 & 13,280 & 26,560\\
\midrule
2e-5 & 0.99 & 50.45 & 50.40 & 50.54 & 50.22 & 35.98 & 27.07\\
2e-5 & 0.996 & 50.19 & 49.82 & 49.85 & 49.50 & 44.40 & 32.52\\
2e-5 & 0.999 & 50.68 & 50.68 & 51.03 & 51.21 & 50.95 & 46.35\\
2e-5 & 0.9999 & 51.01 & 51.05 & 51.37 & 52.06 & 52.74 & 52.95\\
2e-5 & Cosine to 1 & 50.59 & 50.73 & 51.02 & 51.29 & 48.73 & 42.71\\
2e-5 & Frozen & 51.03 & 50.98 & 51.42 & 51.82 & 52.51 & 52.81\\\midrule
2e-6 & 0.99 & 49.87 & 50.42 & 50.90 & 51.50 & 52.12 & 52.45\\
2e-6 & 0.996 & 49.90 & 50.44 & 50.94 & 51.51 & 52.10 & 52.45\\
2e-6 & 0.999 & 49.92 & 50.53 & 51.07 & 51.58 & 52.31 & 52.33\\
2e-6 & 0.9999 & 49.91 & 50.56 & 51.14 & 51.66 & 52.33 & 52.62\\
2e-6 & Cosine to 1 & 49.90 & 50.45 & 50.95 & 51.52 & 52.21 & 52.38\\
2e-6 & Frozen & 49.94 & 50.57 & 51.14 & 51.64 & 52.18 & 52.34\\
\bottomrule\end{tabular}\end{table*}

\paragraph{Predictor learning rate.}
With the encoder learning rate fixed at $2\times10^{-6}$ and teacher EMA at 0.996, we vary the predictor learning rate across six values. All runs use the same 85k pool, batch size 32 and 26,560 updates. Lowering the predictor rate from $10^{-4}$ to $5\times10^{-5}$ reduces rotated mIoU by 0.47 points. A further reduction to $10^{-5}$ gives 40.57 rotated mIoU.
\begin{table*}[tbp]\centering\footnotesize\setlength{\tabcolsep}{5pt}
\caption{\textbf{Predictor learning-rate sweep after ten passes ($26{,}560$ updates) on the 373 Area~5 test panoramas.}}
\begin{tabular}{lrrr}\toprule
Predictor LR & Upright & Rotated & Scene\\
\midrule
1e-05 & 41.73 & 40.57 & 82.84\\
2e-05 & 51.30 & 50.19 & 84.18\\
5e-05 & 52.66 & 51.98 & 84.99\\
0.0001 & 52.91 & 52.45 & 85.52\\
0.0002 & 52.51 & 52.25 & 85.52\\
0.0005 & 51.56 & 51.14 & 85.25\\
\bottomrule\end{tabular}\end{table*}
\paragraph{Warmup at matched peak rates.}
At teacher EMA 0.996, we compare schedules with the same peak and terminal encoder rates and the same predictor rate ($10^{-4}$). Linear warmup occupies the first 1,328 of 26,560 updates. With cosine decay to one tenth of the peak, warmup gives a larger segmentation gain at the higher peak rate.
\begin{table*}[tbp]\centering\footnotesize\setlength{\tabcolsep}{5pt}
\caption{\textbf{Effect of 5\% linear warmup on rotated Area~5 test mIoU after ten passes.} Differences are computed before rounding.}
\begin{tabular}{llrrr}\toprule
Peak encoder LR & Decay & Without warmup & With warmup & $\Delta$ (points)\\
\midrule
2e-5 & Cosine to 10\% & 35.15 & 39.58 & +4.44\\
2e-5 & Linear to zero & 39.31 & 39.48 & +0.17\\
2e-6 & Cosine to 10\% & 52.11 & 52.19 & +0.08\\
\bottomrule\end{tabular}\end{table*}
\paragraph{Multi-pass progression under slow teacher momentum.}
Under slow teacher updates ($\mathrm{EMA}=0.9999$, constant encoder LR $2\times10^{-5}$, predictor LR $10^{-4}$), rotated test mIoU rises steadily from $51.37$ after one pass to $52.06$, $52.74$, and $52.95$ after two, five, and ten passes—a $+1.58$-point gain from one to ten passes, outperforming $\mathrm{EMA}=0.996$ by $+20.43$ points at ten passes under identical single-seed budgets.

\section{Continuation from Task-Distilled Panoramic Encoders}\label{sec:mtpano-continuation}
To test whether ray-aligned latent prediction complements—rather than merely competes with—supervised multi-task specialist distillation, we initialize both the student and EMA teacher from the publicly released \textbf{MTPano-140k} and \textbf{MTPano-408k} DINOv3-L/16 checkpoints \citep{mtpano} and run a single unlabeled pass of continuous cross-frame prediction (\textbf{360°-JEPA-C}) over our 85k mixed panorama manifest. We also isolate how encoder learning rate and teacher momentum govern outdoor street-scene retention over one- and ten-pass schedules.

\subsection{Shared Continuation Protocol on MTPano-140k and MTPano-408k}
\paragraph{Adaptation configuration and compute.}
Both continuation runs use the continuous cross-frame objective (adaptation seed 42, mask seed 420, rotation seed 1234) over the identical ordered 85k manifest ($2{,}656$ updates, $84{,}992$ presentations; the final eight images do not fill a batch of 32). On each step, a uniform axis on $\mathbb{S}^2$ and angle in $[0^\circ,90^\circ]$ rotate the $256\times512$ student ERP, with one $8\times8$ block masked per quadrant ($256$ of $512$ patch tokens visible). The EMA teacher (constant momentum $0.996$) encodes the complete upright $384\times768$ view ($24\times48$ grid, width $1{,}024$), applying layer normalization before and after seam-wrapped bilinear ray interpolation (Eq.~\ref{eq:bilinear-target}). A 12-layer, 12-head, width-384 predictor (initialized from size-compatible V-JEPA predictor weights) predicts masked and visible targets under solid-angle-weighted $L_1$ losses combined with weights $1.0$ and $0.5$. To preserve upstream task-distilled priors while adapting spherical geometry, AdamW uses a conservative constant encoder learning rate of $2\times10^{-6}$ (predictor learning rate $10^{-4}$, weight decay $0.04$) in BF16 at global batch size 32 (microbatches of four across $2\times$ RTX PRO 6000 GPUs for MTPano-140k, and across $6\times$ RTX PRO 6000 GPUs for MTPano-408k, where the full $2{,}656$-step loop completes in $23\,\mathrm{min}\;43\,\mathrm{s}$, or $2.37$ GPU-hours).

\paragraph{Frozen readouts and model selection.}
All downstream evaluations freeze the encoder and follow the exact 14-track 360RepBench protocols in Appendix~\ref{app:repbench} (1,000/40/373 Stanford2D3D splits; epoch-eight linear probes for semantics, depth, normals over $141{,}488{,}254$ valid pixels, and room classification; parameter-free feature diagnostics for $16$-rotation dense correspondence, $90^\circ$-band $72$-heading recovery, and $369$-query tilted room retrieval; closed-form ridge pose over $403$ visible test joints; three independent 4,000-update feature-only restoration decoders from blocks 6, 12, 18, and 24 using per-epoch crop seed $42+e$ and excluding a 10-pixel crop border during $L_1$ fitting; and the uniform 40-epoch, $5{,}000$-update longitude-periodic ViTDet Mask R-CNN protocol on upright $768\times1536$ ERPs with checkpoint selection by validation mask AP in Table~\ref{tab:repbench-ap}).

\subsection{Paired Results on MTPano-140k}
Tables~\ref{tab:mtpass-dense} and~\ref{tab:mtpass-other} report paired before-and-after measurements from identical local evaluation pipelines on MTPano-140k (paired changes are computed prior to rounding). One unlabeled pass lifts rotated mIoU by $+5.77$ points (cutting relative rotation drop from $12.59\%$ to $2.57\%$) and polar mIoU by $+25.51$ points ($15.00\to40.51$), while reducing median directional correspondence error by $13.44^\circ$ and boosting tilted cross-camera room R@1 by $+13.62$ points ($26.56\to40.18$). Crucially, enforcing global ray consistency also improves canonical upright 3D perception: upright mIoU rises by $+0.51$ ($52.68\to53.19$), linear depth $\delta_1$ jumps by $+3.80$ points ($80.29\to84.09$, with RMSE dropping from $0.2772$ to $0.2617\,\mathrm{m}$), and all six surface-normal metrics improve ($<11.25^\circ$ accuracy $+1.05$ points). Periodic Mask AP remains essentially unchanged ($15.23\to15.20$, with AP75 rising $+0.56$ to $14.57$), Box AP shifts by $-0.30$, and feature-only luminance WS-SSIM edges upward across all three degradations alongside minor WS-PSNR decreases on rain and noise.

\begin{table*}[tbp]\footnotesize
\begin{minipage}[t]{0.485\textwidth}\centering
\centering\footnotesize
\caption{\textbf{Scene perception on MTPano-140k before and after one pass of 360°-JEPA-C.} Accuracies, mIoU, and relative drop are percentages; paired changes are computed before rounding.}\label{tab:mtpass-dense}
\setlength{\tabcolsep}{2.5pt}\begin{tabular}{lrrr}\toprule
Metric & MTPano-140k & +1 pass & Change\\
\midrule
Upright mIoU & 52.68 & 53.19 & +0.51\\
Rotated mIoU & 46.05 & 51.82 & +5.77\\
Relative rotation drop & 12.59 & 2.57 & -10.02\\
Depth $\delta_1$ & 80.29 & 84.09 & +3.80\\
Depth $\delta_2$ & 95.32 & 95.95 & +0.63\\
Depth $\delta_3$ & 98.33 & 98.50 & +0.16\\
Depth RMSE (m) & 0.2772 & 0.2617 & -0.0154\\
Depth MAE (m) & 0.1537 & 0.1391 & -0.0145\\
Depth AbsRel & 0.1485 & 0.1379 & -0.0106\\
Normal mean error (deg) & 25.00 & 24.76 & -0.23\\
Normal median error (deg) & 17.24 & 16.68 & -0.55\\
Normal angular RMSE (deg) & 33.58 & 33.49 & -0.09\\
Normal accuracy within $11.25^\circ$ & 35.37 & 36.42 & +1.05\\
Normal accuracy within $22.5^\circ$ & 59.30 & 60.19 & +0.90\\
Normal accuracy within $30^\circ$ & 69.23 & 69.77 & +0.54\\
Room Top-1 & 87.13 & 86.86 & -0.27\\
\bottomrule\end{tabular}
\end{minipage}\hfill
\begin{minipage}[t]{0.485\textwidth}\centering
\centering\footnotesize
\caption{\textbf{Instance, spherical, and feature-only restoration readouts on MTPano-140k before and after one pass of 360°-JEPA-C.} AP, PCK, polar mIoU, and R@1 use a 0--100 scale; Y denotes luminance.}\label{tab:mtpass-other}
\setlength{\tabcolsep}{2.5pt}\begin{tabular}{lrrr}\toprule
Metric & MTPano-140k & +1 pass & Change\\
\midrule
Box AP & 19.10 & 18.80 & -0.30\\
Box AP50 & 35.94 & 34.89 & -1.05\\
Box AP75 & 18.11 & 18.05 & -0.06\\
Mask AP & 15.23 & 15.20 & -0.03\\
Mask AP50 & 28.89 & 28.31 & -0.58\\
Mask AP75 & 14.01 & 14.57 & +0.56\\
Pose PCK05 & 52.61 & 51.86 & -0.74\\
Pose PCK10 & 79.40 & 79.16 & -0.25\\
Polar mIoU & 15.00 & 40.51 & +25.51\\
Median correspondence error (deg) & 42.01 & 28.57 & -13.44\\
Mean heading error (deg) & 3.38 & 3.34 & -0.04\\
Cross-camera room R@1 & 26.56 & 40.18 & +13.62\\
Deraining, PSNR (dB) & 21.414 & 21.254 & -0.160\\
Deraining, WS-PSNR (dB) & 21.222 & 21.115 & -0.107\\
Deraining, SSIM (Y) & 0.70451 & 0.70458 & +0.00006\\
Deraining, WS-SSIM (Y) & 0.66478 & 0.66528 & +0.00049\\
Dehazing, PSNR (dB) & 20.341 & 20.286 & -0.055\\
Dehazing, WS-PSNR (dB) & 20.060 & 20.057 & -0.003\\
Dehazing, SSIM (Y) & 0.69386 & 0.69444 & +0.00058\\
Dehazing, WS-SSIM (Y) & 0.65358 & 0.65413 & +0.00055\\
Denoising, PSNR (dB) & 21.731 & 21.645 & -0.086\\
Denoising, WS-PSNR (dB) & 21.548 & 21.483 & -0.065\\
Denoising, SSIM (Y) & 0.70966 & 0.71009 & +0.00043\\
Denoising, WS-SSIM (Y) & 0.67043 & 0.67094 & +0.00050\\
\bottomrule\end{tabular}
\end{minipage}
\end{table*}

\subsection{Street-Scene Retention Across Learning-Rate and Teacher Schedules}
To examine outdoor transfer when adapting on our indoor-heavy 85k pool, we fit a 13-class $1\times1$ linear classifier on 5,700 labeled SynPASS ERPs ($256\times512$ ImageNet-normalized inputs, BF16-cached $16\times32$ final-layer features read in FP32, bilinearly upsampled logits, pixel cross-entropy ignoring label 255, AdamW for eight epochs at constant LR $10^{-3}$, weight decay $0.01$, batch eight) and evaluate that single head on 690 SynPASS test images and 100 zero-shot DensePASS images by pooling pixel confusion matrices across each split (Table~\ref{tab:street-final10}).

On MTPano-140k at $\mathrm{LR}=2\times10^{-6}$, one pass shifts SynPASS and DensePASS by only $-0.15$ points ($36.93\to36.78$ and $40.65\to40.50$). Extending plain DINOv3-L adaptation to ten passes ($26{,}560$ updates; Appendix~\ref{sec:lr-ema-tenpass}) reveals why aggressive updates affect zero-shot outdoor transfer: the default configuration ($\mathrm{LR}=2\times10^{-5}$, $\mathrm{EMA}=0.996$) loses $9.76$ DensePASS points relative to the locally re-evaluated initialization ($38.75\to28.99$), whereas either lowering the encoder learning rate to $2\times10^{-6}$ or raising teacher momentum to $0.9999$ shrinks that ten-pass DensePASS shift to $0.63$ and $0.79$ points ($38.12$ and $37.96$) while slightly \emph{improving} SynPASS ($36.34\to36.57$ and $36.78$). Thus, outdoor degradation stems from fast indoor-corpus drift rather than the ray-aligned predictive objective itself.

\begin{table*}[tbp]\centering\footnotesize
\caption{\textbf{Street-scene segmentation mIoU (\%) across one- and ten-pass adaptation schedules.} Passes count unlabeled 85k passes from the indicated initialization; each row evaluates one SynPASS-trained linear head on both test sets.}\label{tab:street-final10}
\begin{tabular}{lrrrrr}\toprule
Encoder & Passes & Encoder LR & Teacher EMA & SynPASS & DensePASS\\
\midrule
MTPano-140k & 0 & -- & -- & 36.93 & 40.65\\
MTPano-140k + 360°-JEPA-C & 1 & $2\times10^{-6}$ & 0.996 & 36.78 & 40.50\\
DINOv3-L & 0 & -- & -- & 36.34 & 38.75\\
DINOv3-L + 360°-JEPA-C (default) & 10 & $2\times10^{-5}$ & 0.996 & 32.48 & 28.99\\
DINOv3-L + 360°-JEPA-C (low LR) & 10 & $2\times10^{-6}$ & 0.996 & 36.57 & 38.12\\
DINOv3-L + 360°-JEPA-C (slow EMA) & 10 & $2\times10^{-5}$ & 0.9999 & 36.78 & 37.96\\
\bottomrule\end{tabular}\end{table*}

\subsection{Paired Results on MTPano-408k and Unified Comparison}
We first benchmark released MTPano-408k on the three feature-only PanoEnhance-10K tracks alongside DINOv3-L \textbf{360°-JEPA-C} (Table~\ref{tab:g4-mt408-rest}) and on the outdoor street protocol ($37.09\%$ SynPASS and $40.07\%$ DensePASS mIoU vs.\ $35.72\%$ and $36.41\%$ for DINOv3-L \textbf{360°-JEPA-C}). On feature-only restoration, annotation-free \textbf{360°-JEPA-C} achieves higher PSNR and WS-PSNR than MTPano-408k across all three degradations ($+0.19\,\mathrm{dB}$ WS-PSNR and $+0.0024$ WS-SSIM on dehazing), while MTPano-408k holds slightly higher WS-SSIM on rain and camera noise.

\begin{table*}[tbp]\centering\footnotesize\setlength{\tabcolsep}{4pt}
\caption{\textbf{Feature-only PanoEnhance-10K restoration comparing annotation-free DINOv3-L + 360°-JEPA-C and MTPano-408k host before/after 360°-JEPA-C.} PSNR and WS-PSNR are in dB.}\label{tab:g4-mt408-rest}
\begin{tabular}{llrrrr}\toprule
Task & Encoder & PSNR & SSIM & WS-PSNR & WS-SSIM\\\midrule
Rain & DINOv3-L + 360°-JEPA-C & \textbf{21.48} & 0.7046 & \textbf{21.32} & 0.6656\\
 & MTPano-408k (host) & 21.46 & \textbf{0.7064} & 21.28 & \textbf{0.6669}\\
 & \quad + \textbf{360°-JEPA-C} & 21.31 & 0.7052 & 21.14 & 0.6660\\\midrule
Fog & DINOv3-L + 360°-JEPA-C & \textbf{20.41} & \textbf{0.6957} & \textbf{20.18} & \textbf{0.6558}\\
 & MTPano-408k (host) & 20.26 & 0.6933 & 19.99 & 0.6534\\
 & \quad + \textbf{360°-JEPA-C} & 20.38 & 0.6954 & 20.15 & 0.6553\\\midrule
Noise & DINOv3-L + 360°-JEPA-C & \textbf{21.81} & 0.7098 & \textbf{21.63} & 0.6704\\
 & MTPano-408k (host) & 21.68 & 0.7101 & 21.50 & 0.6708\\
 & \quad + \textbf{360°-JEPA-C} & 21.69 & \textbf{0.7102} & 21.54 & \textbf{0.6714}\\
\bottomrule\end{tabular}\end{table*}

\begin{table*}[tbp]\footnotesize
\begin{minipage}[t]{0.64\textwidth}\centering
\caption{\textbf{Unified comparison across all 14 360RepBench tracks and two street-scene datasets.} \textbf{JEPA-P} (\textbf{360°-JEPA-P}) and \textbf{JEPA-C} (\textbf{360°-JEPA-C}) adapt plain DINOv3-L for one 85k pass; \texttt{+JEPA} applies one unlabeled 85k pass of \textbf{360°-JEPA-C} (LR $2\times10^{-6}$) to released MTPano-140k and MTPano-408k hosts.}\label{tab:mt408-full}
\setlength{\tabcolsep}{2.8pt}\begin{tabular}{lrrrrrr}\toprule
Metric & JEPA-P & JEPA-C & 140k & 140k +JEPA & 408k & 408k +JEPA\\
\midrule
Upright mIoU & 52.12 & 51.80 & 52.68 & \textbf{53.19} & 52.86 & 53.08\\
Rotated mIoU & 50.95 & 50.07 & 46.05 & \textbf{51.82} & 44.83 & 50.92\\
Depth $\delta_1$ & 75.86 & 78.09 & 80.29 & \textbf{84.09} & 80.64 & 81.05\\
Depth RMSE (m) & 0.3029 & 0.3043 & 0.2772 & \textbf{0.2617} & 0.2739 & 0.2647\\
Depth AbsRel & 0.1755 & 0.1730 & 0.1485 & \textbf{0.1379} & 0.1456 & 0.1453\\
Normal mean error (deg) & 27.73 & 26.83 & 25.00 & 24.76 & 25.32 & \textbf{24.61}\\
Room Top-1 & 86.33 & 85.79 & \textbf{87.13} & 86.86 & 86.33 & 85.79\\
Deraining WS-PSNR & 21.27 & \textbf{21.32} & 21.22 & 21.11 & 21.28 & 21.14\\
Deraining WS-SSIM & 0.6651 & 0.6656 & 0.6648 & 0.6653 & \textbf{0.6669} & 0.6660\\
Dehazing WS-PSNR & 20.12 & \textbf{20.18} & 20.06 & 20.06 & 19.99 & 20.15\\
Dehazing WS-SSIM & 0.6553 & \textbf{0.6558} & 0.6536 & 0.6541 & 0.6534 & 0.6553\\
Denoising WS-PSNR & \textbf{21.63} & \textbf{21.63} & 21.55 & 21.48 & 21.50 & 21.54\\
Denoising WS-SSIM & 0.6705 & 0.6704 & 0.6704 & 0.6709 & 0.6708 & \textbf{0.6714}\\
Box AP & 17.01 & 17.29 & 19.10 & 18.80 & \textbf{19.31} & 18.93\\
Box AP50 & 32.14 & 32.39 & 35.94 & 34.89 & \textbf{36.26} & 35.53\\
Box AP75 & 16.38 & 16.48 & 18.11 & 18.05 & \textbf{18.34} & 17.60\\
Mask AP & 13.50 & 13.71 & 15.23 & 15.20 & 15.37 & \textbf{15.65}\\
Mask AP50 & 25.46 & 25.56 & 28.89 & 28.31 & 29.07 & \textbf{29.25}\\
Mask AP75 & 12.69 & 12.85 & 14.01 & \textbf{14.57} & 14.30 & 14.56\\
Pose PCK@0.10 & 76.92 & 75.19 & \textbf{79.40} & 79.16 & 78.41 & 78.66\\
Polar mIoU & \textbf{46.78} & 45.36 & 15.00 & 40.51 & 13.25 & 39.34\\
Matching median (deg) & 29.76 & \textbf{26.99} & 42.01 & 28.57 & 46.10 & 29.34\\
Heading mean (deg) & 2.93 & 3.17 & 3.38 & 3.34 & \textbf{2.89} & 2.92\\
Room retrieval R@1 & 44.44 & \textbf{45.87} & 26.56 & 40.18 & 22.36 & 38.89\\
SynPASS mIoU & 36.11 & 35.72 & 36.93 & 36.78 & 37.09 & \textbf{37.15}\\
DensePASS mIoU & 37.65 & 36.41 & \textbf{40.65} & 40.50 & 40.07 & 40.62\\
\bottomrule\end{tabular}
\end{minipage}\hfill
\begin{minipage}[t]{0.33\textwidth}\centering
\caption{\textbf{Additional endpoint metrics from the frozen MTPano-408k + 360°-JEPA-C readouts.}}\label{tab:mt408-more}
\setlength{\tabcolsep}{2.4pt}\begin{tabular}{lr}\toprule
Metric & 408k +JEPA\\
\midrule
Rel.\ rotation drop (\%) & 4.07\\
Depth $\delta_2$ / $\delta_3$ (\%) & 95.56 / 98.41\\
Depth MAE (m) & 0.1456\\
Normal med / RMSE ($^\circ$) & 16.60 / 33.07\\
Normal $<\!11.25^\circ\!/22.5^\circ\!/30^\circ$ & 35.93 / 60.52 / 70.27\\
Pose PCK@0.05 (\%) & 51.36\\
Derain PSNR / SSIM & 21.3106 / .7052\\
Dehaze PSNR / SSIM & 20.3802 / .6954\\
Denoise PSNR / SSIM & 21.6851 / .7102\\
\bottomrule\end{tabular}
\end{minipage}
\end{table*}

Tables~\ref{tab:mt408-full} and~\ref{tab:mt408-more} synthesize all 14 360RepBench tracks plus SynPASS and DensePASS across annotation-free DINOv3-L adaptations (\textbf{360°-JEPA-P}, \textbf{360°-JEPA-C}) and both MTPano host initializations before and after one unlabeled 85k pass of \textbf{360°-JEPA-C}. On MTPano-408k, continuation improves rotated mIoU by $+6.09$ points ($44.83\to50.92$, $4.07\%$ relative drop), polar mIoU by $+26.09$ ($13.25\to39.34$), directional matching by $-16.76^\circ$ ($46.10^\circ\to29.34^\circ$), and tilted room retrieval by $+16.53$ ($22.36\to38.89$). Simultaneously, it lowers mean surface-normal error from $25.32^\circ$ to $24.61^\circ$ (the lowest normal error of any ViT checkpoint in our study), raises upright mIoU ($52.86\to53.08$), depth $\delta_1$ ($80.64\to81.05$), periodic Mask AP ($15.37\to15.65$), pose PCK@0.10 ($78.41\to78.66$), dehazing and denoising WS-PSNR ($19.99\to20.15$ and $21.50\to21.54\,\mathrm{dB}$), \emph{and} both outdoor street benchmarks (SynPASS $37.09\to37.15$, DensePASS $40.07\to40.62$, $+0.55$). Comparing across initializations reveals a clean division of labor: pure planar-initialized \textbf{360°-JEPA-P} and \textbf{360°-JEPA-C} deliver the strongest spherical equivariance ($46.78$ polar mIoU, $26.99^\circ$ matching, $45.87\%$ retrieval) at $1.5$ GPU-hours without external specialists, whereas one pass of 360°-JEPA on specialist-distilled hosts combines near-51--52 rotated mIoU with top upright depth ($84.09\%$ on 140k) and surface normals ($24.61^\circ$ on 408k).
\end{document}